%% file: main_arxiv.tex
\documentclass[lettersize,journal]{IEEEtran}
\usepackage{xr}

\usepackage{amsmath,amsfonts}

\usepackage{algorithmic}
 \usepackage{algorithm}

\usepackage{array}
\usepackage[caption=false,font=normalsize,labelfont=sf,textfont=sf]{subfig}
\usepackage{textcomp}
\usepackage{stfloats}
\usepackage{url}
\usepackage{verbatim}
\usepackage{cuted}
\usepackage{graphicx}
\usepackage{hyperref}
\usepackage{slashbox}

\usepackage{cite}
\usepackage{nicefrac}       
\usepackage{mathrsfs}  
\usepackage{amsmath,amsfonts,amssymb,amsthm,booktabs,color,epsfig}
\usepackage{enumitem}
\usepackage{cleveref}
\usepackage{tikz}
\usepackage{pgfplots}
\usepgfplotslibrary{fillbetween}
\usepackage{comment}
\pgfplotsset{compat=newest}
\usepackage{subfig}
\usepackage{cancel}
\usepackage{bbm}

\usepackage{xcolor}
\newtheorem{proposition}{Proposition}
\newtheorem{lemma}{Lemma}
\newtheorem{corollary}{Corollary}

\theoremstyle{definition}
\newtheorem{remark}{Remark}

\newtheorem{assump}{}
\newenvironment{myassump}[2][]
{\renewcommand\theassump{#2}\begin{assump}[#1]}
  {\end{assump}}

\newcommand*{\VEC}[1]  {\ensuremath{\boldsymbol{#1}}}
\newcommand*{\MAT}[1]  {\ensuremath{\boldsymbol{#1}}}

\definecolor{myblue}{RGB}{14,135,201}
\definecolor{myorange}{RGB}{243,115,32}
\definecolor{mDarkBrown}{RGB}{198,103,29}
\definecolor{mDarkTeal}{HTML}{23373b}
\definecolor{mLightTeal}{HTML}{23373b}
\definecolor{mLightBlue}{HTML}{23373b}
\definecolor{mLightBrown}{HTML}{EB811B}
\definecolor{mLightGreen}{HTML}{14B03D}
\definecolor{B1}{RGB}{49,62,72} 
\definecolor{C1}{RGB}{124,135,143}
\definecolor{D1}{RGB}{213,218,223}
\definecolor{A2}{RGB}{198,11,70}
\definecolor{B2}{RGB}{237,20,91}
\definecolor{C2}{RGB}{238,52,35}
\definecolor{D2}{RGB}{243,115,32}
\definecolor{A3}{RGB}{124,42,144}
\definecolor{B3}{RGB}{125,106,175}
\definecolor{C3}{RGB}{198,103,29}
\definecolor{D3}{RGB}{254,188,24}
\definecolor{A4}{RGB}{0,78,125}
\definecolor{B4}{RGB}{14,135,201}
\definecolor{C4}{RGB}{0,148,181}
\definecolor{D4}{RGB}{70,195,210}
\definecolor{A5}{RGB}{0,128,122}
\definecolor{B5}{RGB}{64,183,105}
\definecolor{C5}{RGB}{140,198,62}
\definecolor{D5}{RGB}{213,223,61}

\DeclareMathOperator{\D}{D}
\DeclareMathOperator{\tr}{tr}
\DeclareMathOperator{\vvec}{vec}

\DeclareMathOperator{\var}{var}

\newcommand{\argmin}{\operatornamewithlimits{argmin}}

\newcommand{\diag}{\operatornamewithlimits{diag}}

\usepackage{mathabx}
\newcommand{\circleqed}{%
  \begingroup
  \renewcommand{\qedsymbol}{\ensuremath{\ovoid}}%
  \qed
  \endgroup
}

\usepackage{url}        
\usepackage{nicematrix}

\usepackage{float}
\usepackage{comment}

\begin{document}

\title{Impact of the shape parameter on the maximum likelihood estimator of the covariance matrix for the $t$- distributions}

\author{Imen Ayadi,
Florent Bouchard,
Fréderic Pascal
 \thanks{I. Ayadi is with Univ. Lille, Inria, CNRS- CRIStAL, Centrale Lille. F.Bouchard and F.Pascal are with Université Paris-Saclay, CNRS, CentraleSupélec, laboratoire des signaux et systèmes, 3 rue Joliot-Curie, Gif-sur-Yvette, France.}
\thanks{This work is supported by the French National Research Agency (ANR) through the program UDOPIA (ANR-20-THIA-0013-01) and by France 2030 funding managed by the ANR as part of IA CLUSTER program, reference ANR-23-IACL-0003 -- DATAIA CLUSTER.}
}

\markboth{IEEE TRANSACTIONS ON SIGNAL PROCESSING}%
{Shell \MakeLowercase{\textit{et al.}}: A Sample Article Using IEEEtran.cls for IEEE Journals}


\maketitle

\begin{abstract}
This paper investigates the maximum likelihood estimation (MLE) of the covariance matrix for the matrix-variate centered $t$-distribution over $\mathbb{R}^{p\times n}$, an elliptical model with a shape parameter controlling the heaviness of its tails.
The central contribution deals with the scenario where the shape parameter is unknown.
Instead of performing joint estimation of the covariance matrix and the shape parameter, we propose a plug-in strategy.
To justify this strategy, we study the behavior of the covariance MLE as a function of an arbitrary input shape parameter. 
The asymptotic estimation error incurred by using a misspecified shape parameter is explicitly characterized using the Fisher Information Metric distance, and an upper bound is derived. 
As a second contribution, we design three efficient methods to estimate the shape parameter, including two iterative algorithms, for which we provide theoretical guarantees of convergence and strong consistency.
Numerical experiments on both simulated data and real electroencephalographic (EEG) recordings illustrate the theoretical findings and the benefits of accounting for the shape parameter in a brain–computer interface (BCI) classification task.
\end{abstract}


\section{Introduction}
Many signal processing and machine learning pipelines represent an observation as a matrix $\MAT X\in\mathbb{R}^{p\times n}$, where $p$ is the number of features (\emph{e.g.,} sensors, channels, electrodes) and $n$ indexes a second dimension such as time, snapshots, or pulses. 
In various applications, the information of interest is largely carried by the  second-order statistics, \emph{i.e.,} the covariance matrix, which lies on the manifold of symmetric positive definite (SPD) matrices. Covariance-based representations are central to radar and image processing ~\cite{tuzel2008pedestrian, beattie2014multivariate,pascal2013parameter,mian2022overview} and to biomedical signal analysis \cite{barachant2011multiclass,chevallier2021review}, and they underpin the classification and clustering methods that exploit the Riemannian geometry of the SPD manifold~\cite{lee1999unsupervised,said2017riemannian,hajri2016riemannian}.

Modeling $\MAT X$ with a matrix-variate Gaussian distribution is convenient but fragile: in the presence of noise, outliers, or impulsive phenomena, as commonly encountered in radar~\cite{sangston1994coherent}, the data exhibit a heavy-tailed behavior, and the Gaussian model yields poor and non-robust covariance estimates. Matrix-variate elliptical distributions~\cite{fang1990statistical}, the matrix counterpart of the multivariate elliptical family~\cite{ollila2012complex}, offer a flexible and robust alternative with well-understood main statistical properties~\cite{fang1990statistical,gupta2012elliptically,gupta1994moments}. Among them, the matrix-variate $t$-distribution is especially attractive: the heaviness of its tails is controlled by a single scalar shape parameter (also called the degree of freedom), it interpolates between the Gaussian limit ($\nu\to\infty$) and strongly heavy-tailed regimes, and it is well suited for multichannel noisy signals such as electroencephalographic (EEG) recordings~\cite{ayadi2024elliptical}. We focus on the centered matrix-variate $t$-distribution, which already covers a broad range of signal processing applications where the signal matrices are zero-mean.

For a known shape parameter, maximum likelihood estimation of the covariance matrix is well-posed: the estimator (MLE) solves a fixed-point equation for which existence, uniqueness, and asymptotic behavior have recently been established for arbitrary dimensions $(n,p)$ \cite{spl}. In practice, however, the shape parameter is unknown and must be handled together with the covariance matrix. Joint maximum likelihood estimation of $(\MAT\Sigma,\nu)$ is natural but numerically delicate — the coupled fixed-point system is known to be unstable \cite{liu1995ml} — and its dependence on the shape parameter has not been analyzed. A simpler, modular alternative is the plug-in strategy: first estimate the shape parameter and then inject it into the known-$\nu$ covariance MLE. Adopting it, however, raises two open questions: (i) How sensitive is the covariance MLE to the value of the shape parameter supplied to it — that is, what is the cost of a misspecified $\nu$; and (ii) Can one design shape-parameter estimators with provable convergence and consistency, so that the resulting plug-in covariance estimator is itself consistent? Existing shape-parameter estimators, developed for the multivariate case \cite{pascal2021improved,ollila2020shrinking}, perform well empirically but lack such guarantees.

This paper answers both questions, which constitute its two contributions. 
First, we justify the plug-in strategy by studying the covariance MLE as a function of an arbitrary input shape parameter, \emph{i.e.} the mapping $\rho_K:\nu\mapsto\widehat{\MAT\Sigma}_{K,\nu}$. We establish its limit and its differentiability, and we show that it converges almost surely to $g(\nu)\MAT\Sigma$, thereby extending the strong consistency and asymptotic normality — known only for the correctly specified estimator — to an arbitrary, possibly misspecified, $\nu$. We then quantify the induced asymptotic estimation error and derive an explicit closed-form upper bound on it. 
Second, we design three computationally efficient shape-parameter estimators, including two iterative algorithms, for which we prove convergence and strong consistency; plugging any of them into the covariance MLE produces a strongly consistent covariance estimator. All results hold for arbitrary integers $n$ and $p$, and, to the best of our knowledge, were not available even in the multivariate case.

The paper is organized as follows. Section \ref{sec:background} reviews the matrix-variate centered $t$- distribution, in particular, it gives the MLE of the covariance matrix when the shape parameter is known, and recalls the condition of existence and uniqueness as well as the asymptotic behavior of this estimator. 
Then, Section~\ref{sec:regul} extends the question of estimation when the shape parameter is unknown, by studying the behavior of the covariance MLE as a function of the used shape parameter in the estimation process. 
Section~\ref{sec:tW} suggests iterative algorithms to efficiently estimate the shape parameter so that a strongly consistent covariance matrix estimator can be derived with a simple plug-in. 
Furthermore, numerical experiments on simulated and real data are presented in Section~\ref{sec:exps}. Finally, concluding remarks and perspectives are drawn in Section~\ref{sec:conclusion}.
Due to space limitations, all the lemmas, theorems, and propositions whose proofs are not provided in the main article are proved in the Supplementary Materials.

\section{Background : the covariance matrix for centered matrix-variate \texorpdfstring{$t$}{t}- distributions with known shape parameter}
\label{sec:background}

This section reviews the maximum likelihood estimation of the covariance matrix for a centered matrix-variate $t$-distribution when the shape parameter is known, for arbitrary integers $n$ and $p$. The existence, uniqueness, and asymptotic results summarized here are established in the companion letter \cite{spl} (which unifies the vector case $n=1$ \cite{maronna1976robust,kent1991redescending} and the case $n\ge p$ \cite{ayadi2024ellipticalw}); we state them without proof and use them as a starting point for the analysis of an unknown shape parameter in Section \ref{sec:regul}.
Let $\MAT X\in\mathbb{R}^{p\times n}$ drawn from a centered matrix-variate $t$-distribution with spatial covariance matrix $\MAT\Sigma\in\mathcal{S}_p^{++}$, identity temporal covariance, and shape parameter $\nu_0>0$, denoted as $X\sim t_{p\times n}(0,\MAT\Sigma,\nu_0)$. Its probability density function is
\begin{multline}
    \label{eq:t_pdf}
f(\MAT X\mid\MAT\Sigma,\nu_0)=|\MAT{\Sigma}|^{-\frac{n}{2}} h(\nu_0,\tr(\MAT{\Sigma}^{-1}\MAT{X}\MAT{X}^\top)) \ ; \\h(\nu, t)=(\pi\nu)^{-np/2} \frac{\Gamma(\frac{\nu+np}{2})}{\Gamma(\frac{\nu}{2})}  
   \left(1+\frac{t}{\nu}\right)^{-\frac{\nu+np}{2}},
\end{multline}
    where $|\cdot|$ and $\tr(\cdot)$ denote the determinant and trace operators, and
   $\Gamma(\cdot)$ is the Gamma function.
It is well defined for all $n,p$ provided $\MAT \Sigma\succ0$. The rank of $\MAT X$ is $\min(n,p)$ almost surely.
Random matrices drawn from a $t$- distribution admit a stochastic representation~\cite{ayadi2024elliptical}.
\begin{equation}
    \MAT X \overset{\text{(d)}}{=} \sqrt{\mathcal{Q}_0} \, \MAT\Sigma^{1/2}\MAT{U},
    \label{eq:stoch_rep}
\end{equation}
where $\mathcal{Q}_0$ and $\MAT{U}$ are two independent random variables. The variable 
$\MAT{U}$ is uniformly distributed on the unit sphere $\mathcal{C}_{p,n}=\{\MAT{U}\in\mathbb{R}^{p\times n}: \|\MAT{U}\|_2=1\}$, where $\|\cdot\|_2$ is the Frobenuis norm. The variable 
$\mathcal{Q}_0$ is a non-negative random scalar drawn from $np\times\mathcal{F}(np,\nu_0)$, the $F$-distribution of degrees of freedom $np$ and $\nu_0$~\cite{patnaik1949non}.
Given $\{\MAT X_k\}_{k=1}^K$ IID samples drawn from $t_{p\times n}(\MAT 0,\MAT\Sigma, \nu_0)$ with a known shape parameter $\nu_0$, our goal is to estimate their covariance matrix $\MAT\Sigma$, assumed to be non-singular (\textit{i.e.,} $\MAT\Sigma \in\mathcal{S}_p^{++}$). Its maximum likelihood estimator (MLE), denoted by $\widehat{\MAT\Sigma}_{K,\nu_0}$, is a solution to the optimization problem 
\begin{equation}
    \widehat{\MAT\Sigma}_{K,\nu_0} = \underset{\MAT W \in \mathcal{S}_p^{++}}{\argmin} \ L_{\nu_0}(\MAT W).
    \label{eq:optim}
\end{equation} 
Here, $L_{\nu_0}$ is the corresponding negative log-likelihood, which is given by (up to an additive constant):
\begin{equation}
    L_{\nu_0}(\MAT W) = \frac{nK}{2} \log|\MAT W| - \sum_{k=1}^K \log(h(\nu_0,\tr(\MAT W^{-1}\MAT S_k)),
\label{eq:eW_loglikelihood}
\end{equation}
where $$\MAT S_k = \MAT X_k \MAT X_k^\top \in\mathcal{S}_p^+,$$
denotes the sample covariance matrix (SCM) of $\MAT X_k$ up to a scale.  
In the case where the samples are drawn from the centered matrix-variate Gaussian distribution (\textit{i.e.,} $\nu_0=+\infty$), the covariance MLE is known in a closed form and is also called the Wishart estimator:
\begin{equation}
    \label{eq:mleW}
\widehat{\MAT\Sigma}_K^\mathcal{N} = \frac{1}{nK}\sum_{k=1}^K \MAT S_k.
\end{equation}

In general, the covariance MLE $\widehat{\MAT\Sigma}_{K,\nu_0}$ satisfies  the fixed-point equation:
\begin{equation}
    \widehat{\MAT\Sigma}_{K,\nu_0} = F(\nu_0, \widehat{\MAT\Sigma}_{K,\nu_0}),
    \label{eq:fixed_true}
\end{equation}
\begin{multline*}
    \mbox{with} \quad F:(\nu,\MAT W) \mapsto \frac{1}{nK}\sum_{k=1}^K u(\nu,\tr(\MAT W^{-1} \MAT S_k)) \MAT S_k \ ;\\ 
    \mbox{and}\quad u(\nu,t) = \frac{\nu+np}{\nu+t} \qquad\qquad\qquad.
\end{multline*}
For any integers $n$ and $p$, Equation \eqref{eq:fixed_true} has a unique solution in $\mathcal{S}_p^{++}$ under the following assumption \cite{spl}:
 \begin{myassump}{(I)}
    \label{ass:a1}
    For any subspace $\mathcal{V}$ of $\mathbb{R}^{p\times n}$ of dimension $\leq n(p-1)$,
    \begin{equation}
        \frac{1}{K}\sum_{k=1}^K\mathbf{1}(\MAT X_k \in \mathcal{V}) < 1 - \frac{np-\text{dim}(\mathcal{V})}{np+\nu_0} \ \ \ \mbox{a.s.}
    \end{equation}
    \end{myassump}
Since no closed form exists, an iterative algorithm is required. The most intuitive way is to transform Equation~\eqref{eq:fixed_true} to a simple fixed-point algorithm, which has been proven to converge (from any starting SPD matrix) to the covariance MLE for all $n$ and $p$ \cite{ayadi2024ellipticalw,spl}.

The asymptotic behavior of this estimator was extensively analyzed in \cite{spl} for all $n,p\in \mathbb{N}^*$.
The covariance MLE is strongly consistent.
Furthermore, it has been proven to be asymptotically normal\footnote{$\vvec$ denotes the vectorization operator and $\overset{(d)}{\underset{K\to \infty}{\longrightarrow}}$ stands for the convergence in distribution.}:
   \begin{equation}
    \sqrt{K} \vvec\left( \widehat{\MAT\Sigma}_{K,\nu_0} - \MAT\Sigma\right) \overset{(d)}{\underset{K\to \infty}{\longrightarrow}} \mathcal{N}_{p^2}(\VEC 0, \MAT \Delta_{\nu_0}),
    \label{eq:normal_true}
\end{equation}
\begin{equation}
\label{eq:asymp_true}
    \MAT\Delta_{\nu_0} = \sigma_{1}^{\infty} (\MAT I_{p^2}+\MAT K_{pp})(\MAT \Sigma \otimes \MAT\Sigma) + \sigma_{2}^{\infty} \vvec(\MAT \Sigma) \vvec(\MAT \Sigma)^\top,
\end{equation}
$\sigma_{1}^{\infty}=\frac{1}{n}\left(1+\frac{2}{\nu_0+np}\right)$, and $\sigma_{2}^{\infty}=\frac{2}{\nu_0}\left(1+\frac{2}{\nu_0+np}\right)$. Consequently, $\widehat{\MAT\Sigma}_{K,\nu_0}$ is intrinsically-Fisher consistent \emph{i.e.}
\begin{equation}
K\times E[\delta_{\nu_0}^2(\widehat{\MAT\Sigma}_{K,\nu_0},\MAT\Sigma)] \underset{K\to \infty}{\longrightarrow} \frac{p(p+1)}{2},
\label{eq:cramer_true}
    \end{equation}  
    where $\delta_{\nu_0}$ is the distance induced by the Fisher Information Metric (FIM) for $t$- distributions of shape parameter $\nu_0$\cite{ayadi2023elliptical}, which is given by:
\begin{multline}
    \delta^2_\nu(\MAT \Sigma,\tilde{\MAT \Sigma}) =  \frac{n}{2}\frac{\nu+np}{\nu+np+2}\|\log(\MAT{\Sigma}^{-1/2}\widetilde{\MAT{{\Sigma}}}\MAT \Sigma^{-1/2})\|_2^2\\
- \frac{n^2}{2(\nu+np+2)}\left(\log|\MAT{\Sigma}^{-1}\widetilde{\MAT{{\Sigma}}}|\right)^2,\quad \forall\MAT \Sigma,\tilde{\MAT \Sigma} \in \mathcal{S}_p^{++}.
\label{eq:fim_dist}
\end{multline}

\section{Estimation of the covariance matrix for an unknown shape parameter}
\label{sec:regul}
In practical applications, we do not have access to the true values of parameters $\nu_0$. 
The purpose of this section is to deal with the covariance estimation in such situations and to generalize the results of Section~\ref{sec:background}. First, we formalize the estimation problem for unknown parameters \emph{i.e.,} deriving the covariance MLE computed using $\nu$ as shape parameter; this leads to an estimator that depends on $\nu$, denoted as $\widehat{\MAT\Sigma}_{K,\nu}$. Then, we study the impact of the shape parameter of a $t$- distribution on the associated covariance MLE. We investigate the regularity of the mapping $$\rho_K: \nu \mapsto \widehat{\MAT\Sigma}_{K,\nu}.$$
In fact, we derive its limit when $\nu\to+\infty$ in Proposition \ref{prop:continu}, and we establish its differentiability in Proposition~\ref{prop:deriv1}. Furthermore, we shed light on the asymptotic behavior of the covariance MLE for the setting of unknown parameters. More specifically, Propositions \ref{prop:limit_ew} and \ref{prop:normal_} generalize the strong consistency and the asymptotic normality established when the shape parameter is known \cite{spl}. Moreover, we demonstrate in Proposition~\ref{prop:plug-in} the consistency of the covariance estimator obtained by plugging a consistent estimator of parameters $\nu$ into the covariance MLE. We point out that none of these results has been derived even in the multivariate case; ours cover all integers $n,p$, in particular, the multivariate case.\\

We consider the following optimization problem:
$$\widehat{\MAT\Sigma}_{K,\nu} = \underset{\MAT W \in \mathcal{S}_p^{++}}{\argmin} \ L_\nu(\MAT W),$$
for a given $\nu \in [\nu_{\textup{min}},+\infty[$, where $\nu_{\textup{min}}>0$.  
In this case, the covariance MLE satisfies: 
\begin{equation}
\label{eq:fixedtheta}
    \widehat{\MAT\Sigma}_{K,\nu}= F(\nu,\widehat{\MAT\Sigma}_{K,\nu}).
\end{equation}
Note that when we know the true shape parameter $\nu_0$, the covariance MLE computed with $\nu_0$, given by Equation~\eqref{eq:fixed_true}, is $\widehat{\MAT\Sigma}_K=\widehat{\MAT\Sigma}_{K,\nu_0}$.
We point out that Assumption~\ref{ass:a1}, which is needed for the existence of the solution of the fixed-point equation~\eqref{eq:fixedtheta} as the MLE, must hold for each $\nu \geq \nu_\textup{min}$, namely we need the following condition:
\begin{myassump}{(II)}
    \label{ass:a}
    For any subspace $\mathcal{V}$ of $\mathbb{R}^{p\times n}$ of dimension $\leq n(p-1)$,
    \begin{equation*}
        \frac{1}{K}\sum_{k=1}^K\mathbf{1}(\MAT X_k \in \mathcal{V}) < 1 - \frac{np-\text{dim}(\mathcal{V})}{np+\nu_{\textup{min}}} \ \ \ \mbox{a.s.}
    \end{equation*}
    \end{myassump}
As mentioned in Section \ref{sec:background}, we can use the fixed-point algorithm to compute iteratively the estimator $\widehat{\MAT\Sigma}_{K,\nu}$. It is described in Algorithm~\ref{alg:rcg}. Its convergence to $\widehat{\MAT\Sigma}_{K,\nu}$ can be established under Assumption~\ref{ass:a}, as shown in Proposition 5 of \cite{ayadi2024ellipticalw}.
\begin{algorithm}[h!]
   \caption{Fixed-point Algorithm for covariance learning}
   \label{alg:rcg}
   \footnotesize
\begin{algorithmic}
   \STATE{\bf Input:} Matrices $\{\MAT X_k\}_{k=1}^K$, parameter $\nu$ 
   \STATE{\bf Initialisation:} $\widehat{\MAT \Sigma}_0 = \frac{1}{nK}\sum_{k=1}^K\MAT X_k\MAT X_k^\top$.
   \WHILE{Convergence not reached}
   \STATE Update the covariance estimator using $\widehat{\MAT \Sigma}_{t+1} = F(\nu, \widehat{\MAT \Sigma}_{t})$
   \ENDWHILE
   \STATE{\bf Output:} covariance MLE $\widehat{\MAT\Sigma}_{K,\nu}$
\end{algorithmic}
\end{algorithm}

 
\subsection{Preliminaries}
\label{subsec:preliminaries}

This section presents to some lemmas required for the rest of the paper.
 Lemma \ref{lem:bound_inv_bis} establishes a bound for the smallest eigenvalue of the covariance MLE.  
On one hand, Lemma \ref{lem:continuity1} demonstrates the uniform boundedness of the largest eigenvalue of the covariance MLE w.r.t $\nu$ for a given sample size. 
Therefore, the bounds provided in Lemmas \ref{lem:continuity1} and \ref{lem:bound_inv_bis} ensure that the estimator stays in a compact set of $\mathcal{S}_p^{++}$ whenever $\nu \in [\nu_\textup{min}, +\infty[$, which is in particular useful for the study of the regularity of $\nu \mapsto \widehat{\MAT\Sigma}_{K,\nu}$ for a given sample size $K$. 
 On the other hand, Lemma \ref{lem:bound_norm}, proved in \cite{spl}, establishes the boundedness of the largest and smallest eigenvalues of the covariance MLE w.r.t the sample size $K$ (when it is sufficiently large) for a given $\nu$. 
 Thus, the bounds provided in Lemmas \ref{lem:bound_norm} and \ref{lem:bound_inv_bis} guarantee that $\widehat{\MAT\Sigma}_{K,\nu}$ remains confined in a compact set when $K$ is sufficiently large. This result is useful to investigate the asymptotic behavior of the covariance MLE.
We point out that the concentration inequality established in Lemma~\ref{lem:bound_proba}, which is already proved in \cite{spl}, is essential to demonstrate Lemma~\ref{lem:bound_inv_bis}.
\begin{lemma}[\cite{spl}]
    \label{lem:bound_proba}
    Let $\MAT X \sim t_{p\times n}(\MAT 0,\MAT \Sigma,\nu_0)$. Then, $\forall a\in]0,1[$, $\exists b>0$, 
    \begin{equation*}
        \sup_{\|\VEC z\|_2=1} P(\|\MAT X^\top \VEC z \|_2^2\leq b) \leq 1- a .
    \end{equation*}
\end{lemma}

\begin{lemma}
\label{lem:bound_inv_bis} 
   There exists $B>0$ (independent of both $K$ and $\nu$) such that $\forall K \in \mathbb{N}^*,\ \forall \nu\in [\nu_\textup{min},+\infty[,\quad\|\widehat{\MAT\Sigma}_{K,\nu}^{-1}\| \leq B$ a.s..
\end{lemma}

\begin{lemma}
   For any $K\in \mathbb{N}^*$, there exists $r_K>0$ such that $\forall \nu \in [\nu_{\textup{min}},+\infty[$, $\|\widehat{\MAT\Sigma}_{K,\nu}\|\leq r_K$.
    \label{lem:continuity1}
\end{lemma}

 \begin{lemma}[\cite{spl}]
    \label{lem:bound_norm} 
    Let $\nu >0$. There exists $A_\nu>0$ (independent of $K$) such that, $\underset{K\to+\infty}{\lim \sup} \quad\|\widehat{\MAT\Sigma}_{K,\nu}\| \leq A_\nu$ a.s..
\end{lemma} 

\subsection{Regularity of the Covariance MLE}

Let us fix a sample size $K \in \mathbb{R}^*$. The first aspect of the regularity to address is the limit of the mapping $\rho_K:\nu \mapsto \widehat{\MAT\Sigma}_{K,\nu}$
 when $\nu \to +\infty$ (for a given sample size $K$):

\begin{proposition}[Infinite shape parameter]
\label{prop:continu}
For any sample size $K \in \mathbb{N}^*$,
    \begin{equation}
\label{eq:limit_nu_infty}
        \underset{\nu\to \infty}{\lim } \widehat{\MAT\Sigma}_{K,\nu} = \widehat{\MAT\Sigma}_K^\mathcal{N},
    \end{equation}
    where $ \widehat{\MAT\Sigma}_K^\mathcal{N}$ is the Wishart estimator defined in Equation~\eqref{eq:mleW}.
\end{proposition}
\begin{proof}
    Let $(\nu_t)_{t \in \mathbb{N}}$ be a sequence in $[\nu_\textup{min},+\infty[$ such that $\underset{t\to+\infty}{\lim}\nu_t=+\infty$. Our goal is to prove that $\underset{t\to+\infty}{\lim} \widehat{\MAT\Sigma}_{K,\nu_t} =\widehat{\MAT\Sigma}_{K}^\mathcal{N}$. From Lemmas \ref{lem:continuity1} and \ref{lem:bound_inv_bis}, $\widehat{\MAT\Sigma}_{K,\nu_t}$ belongs to the compact $\mathcal{C} :=\{ \MAT A \in \mathcal{S}_p^{++}| \quad \|\MAT A\|\leq r_1,\quad \|\MAT A^{-1}\|\leq r_2\}$. Thus, there exists a convergent subsequence $(\widehat{\MAT\Sigma}_{K,\nu_{t_\ell}})_{\ell \in \mathbb{N}}$ of $(\widehat{\MAT\Sigma}_{K,\nu_t})_{t \in \mathbb{N}}$. That is, $\exists \MAT W \in \mathcal{C}$ such that 
\begin{equation}
\label{eq:continu}
    \MAT W = \underset{\ell\to+\infty}{\lim} \widehat{\MAT\Sigma}_{K,\nu_{t_\ell}}= \underset{\ell\to+\infty}{\lim} F(\nu_{t_\ell},\widehat{\MAT\Sigma}_{K,\nu_{t_\ell}}) = \underset{\nu\to+\infty}{\lim} F(\nu,\MAT W),
\end{equation}
where the last equality results from the continuity of $F$ over $[\nu_\textup{min},+\infty[\times \mathcal{S}_p^{++}$. Recall that $\underset{\nu\to+\infty}{\lim} F(\nu,\MAT W)=\frac{1}{nK}\sum_{k=1}^K\MAT S_k=\widehat{\MAT\Sigma}_{K}^\mathcal{N}$. By the uniqueness of the fixed point, we must have $\MAT W = \widehat{\MAT\Sigma}_{K}^\mathcal{N}$. This concludes the proof.
\end{proof}

Using a proof similar to that in Proposition \ref{prop:continu}, it is possible to demonstrate the continuity of the mapping $\rho_K$ over $[\nu_\textup{min},+\infty[$. However, we can directly prove its differentiability, which implies its continuity.
The following proposition shows that the mapping $\rho_K$ is differentiable (for any given sample size $K$) and provides an explicit formula for its derivative:
\begin{proposition}[Differentiability] 
  The function $\rho_K:\nu \mapsto  \widehat{\MAT\Sigma}_{K,\nu}$ is differentiable over $[\nu_\textup{min},+\infty[$ and its derivative satisfies the following fixed-point equation:
    \begin{equation*}
      \vvec(\rho_K'(\nu)) 
= 
-
\frac{1}{nK} \sum_{k=1}^K \eta_{k}(\nu)\left(\MAT I_{p^2}+\MAT \Gamma_{K,\nu}\right)^{-1}\vvec(\MAT S_k),
    \end{equation*}
where $\MAT\Gamma_{K,\nu}= \frac{1}{nK} \sum_{k=1}^K \eta_{k}(\nu)\vvec(\MAT S_k)(\widehat{\MAT\Sigma}_{K,\nu}^{-1}\otimes\widehat{\MAT\Sigma}_{K,\nu}^{-1})\vvec(\MAT S_k )^\top $, and $\eta_{k}(\nu)=-\frac{\nu+np}{(\nu+\tr(\widehat{\MAT\Sigma}_{K,\nu}^{-1}\MAT S_k))^2}$.
    \label{prop:deriv1}
\end{proposition}
\begin{proof}
    The proof relies on  the Implicit Function
Theorem \cite[Theorem 1B.1]{dontchev2009implicit}. The details are provided in the Supplementary Materials.
\end{proof}
 Note that differentiability does not require large samples. Moreover, we point out that it is not only theoretically important but also useful for establishing the convergence of iterative fixed-point estimation algorithms. In particular, we leverage differentiability in Section~\ref{subsec:conv_pop} for shape parameter estimation.

\subsection{Asymptotic behavior of the covariance MLE}
\label{subsec:asympt_regularity}
In this section, we investigate the asymptotic behavior of the covariance MLE when the parameters are unknown. In other words, we deal with the asymptotic statistical properties of $\widehat{\MAT\Sigma}_{K,\nu}$ for some $\nu\in [\nu_\textup{min},+\infty[$ when $K$ tends to $+\infty$. This involves studying first the almost sure pointwise convergence of the sequence $(\rho_K)_K$ in Proposition~\ref{prop:limit_ew}, thus extending the consistency of $\widehat{\MAT\Sigma}_{K,\nu_0}$. Moreover, under additional assumptions, the convergence of $(\rho_K)_K$ becomes almost surely uniform over each compact subset of $\nu$, as established in Proposition~\ref{prop:uniform_conv}. 
We also prove in Proposition~\ref{prop:plug-in} that the plug-in covariance MLE $\widehat{\MAT\Sigma}_{K,\widehat{\nu}_K}$ is strongly consistent when $\widehat{\nu}_K$ is a strongly consistent estimator of $\nu$. Finally, we generalize the asymptotic normality of $\widehat{\MAT\Sigma}_{K,\nu_0}$ to $\widehat{\MAT\Sigma}_{K,\nu}$ in Proposition~\ref{prop:normal_}.\\
\begin{proposition}[Pointwise almost convergence]  Let $\nu >0$. 
Then, there exists a unique mapping $g:\nu\mapsto g(\nu)$ such that
    \begin{equation*}
    \widehat{\MAT\Sigma}_{K,\nu} \overset{\textup{a.s.}}{\underset{K\to+\infty}{\longrightarrow}} g(\nu)\MAT\Sigma,
    \end{equation*}
    where 
    \begin{equation}
        E\left[\frac{\mathcal{Q}_0}{\nu g(\nu)+\mathcal{Q}_0}\right] = \frac{np}{\nu+np}.
        \label{eq:gfix}
    \end{equation}
    \label{prop:limit_ew}
\end{proposition}
\begin{proof}
    The proof follows the proof of the consistency of the covariance MLE $\widehat{\MAT\Sigma}_{K,\nu_0}$ (computed with the true parameters $\nu_0$), established in \cite{ayadi2024ellipticalw}. The basic idea is the existence of a compact wherein $\widehat{\MAT\Sigma}_{K,\nu}$ stays almost surely in this compact for large $K$ (which is provided by Lemmas \ref{lem:bound_norm} and \ref{lem:bound_inv_bis}). Then, we can use \cite[Theorem 2]{huber1967behavior} after verifying its required conditions; these conditions enable the characterization of $ g(\nu)$. 
    The detailed proof is provided in the Supplementary Materials.
\end{proof}
\begin{remark}
Notice that $g({\nu_0})=1$, which tallies with the consistency of $\widehat{\MAT\Sigma}_{K,\nu_0}$, the covariance MLE computed with the true parameter $\nu_0$, mentioned in Section \ref{sec:background}.
    \circleqed
\end{remark}

\begin{remark}
    From Equation~\eqref{eq:gfix} and knowing that $\mathcal{Q}_0\sim np\times \mathcal{F}(np,\nu_0)$, one can deduce that the function $g$ depends on the product $d:=np$ and on the true shape parameter $\nu_0$. \circleqed
\end{remark}

%
Proposition~\ref{prop:limit_ew} enables us to assess the performance of $\widehat{\MAT\Sigma}_{K,\nu}$ when $K$ tends to $+\infty$, as a function of $\nu$. Its performance can be evaluated via the square distance, $\delta_{\nu_0}^2$, induced by the Fisher Information Metric for the covariance matrix  parameter of $t_{p\times n}(\MAT 0,\MAT\Sigma,\nu_0)$ (given by Equation~\eqref{eq:fim_dist}), as stated in the following corollary:
\begin{corollary}[Convergence of the estimation error] 
\label{cor:error}
Under the assumptions of Proposition~\ref{prop:limit_ew}
    \begin{equation*}
\delta_{\nu_0}^2(\widehat{\MAT\Sigma}_{K,\nu} ,\MAT\Sigma)\overset{\textup{a.s.}}{\underset{K\to+\infty}{\longrightarrow}} 
\frac{np\nu_0}{2(\nu_0+np+2)}
\log( g(\nu))^2,
\end{equation*}
Consequently, 
\begin{equation}
    \label{eq:asymptotic_error_bis}
E[\delta_{\nu_0}^2(\widehat{\MAT\Sigma}_{K,\nu} ,\MAT\Sigma)]\underset{K\to+\infty}{\longrightarrow} \frac{np\nu_0}{2(\nu_0+np+2)}
\log( g(\nu))^2.
\end{equation}
\end{corollary}
\begin{proof}
    The almost sure convergence of $\delta_{\nu_0}^2(\widehat{\MAT\Sigma}_{K,\nu} ,\MAT\Sigma)$ stems directly from Proposition~\ref{prop:limit_ew} and the application of the continuous mapping theorem since $\MAT W\mapsto \delta_{\nu_0}^2(\MAT W,\MAT\Sigma)$ is continuous. The convergence in mean (Equation~\eqref{eq:asymptotic_error_bis}) is deduced thanks to Proposition~\ref{lem:bound_norm} and the dominated convergence theorem. In fact,
$\delta_{\nu_0}^2(\widehat{\MAT\Sigma}_{K,\nu},\MAT\Sigma)\leq n(\log|\widehat{\MAT\Sigma}_{K,\nu}|^2+\log|\MAT\Sigma|^2)$,
and $\underset{K \to +\infty}{\lim\sup} \log|\widehat{\MAT\Sigma}_{K,\nu}|^2\leq \max\left(\log(A_\nu)^2,\log(B_\nu)^2\right)$ with probability one where $A_\nu$ and $B_\nu$ are the constants derived in Lemmas \ref{lem:bound_norm} and \ref{lem:bound_inv_bis}, respectively.
\end{proof}


The point-wise convergence remains a weak convergence mode. For instance, it is insufficient to conclude the strong consistency of the plug-in covariance estimator. That is why we need a more powerful result that somehow describes how the sequence $(\rho_K)_K$ converges to the function $$\rho : \nu \mapsto g(\nu)\MAT\Sigma$$ uniformly. For this purpose, Lemma~\ref{lem:equicontinu} is introduced. This will enable us to prove first the strong consistency of the plug-in covariance estimator in Proposition~\ref{prop:plug-in} and second the uniform almost sure convergence of $\rho_K$ to $\rho$ over any compact of $\nu$ in Proposition~\ref{prop:uniform_conv}.
\begin{lemma}
    Let $\widetilde{\nu} >0$. 
For any sequence of random variables\footnote{The lemma remains true for deterministic sequences.} $(\nu_K)_K$ that converges almost surely to $\widetilde{\nu}$, \begin{equation*}\rho_K(\nu_K)\overset{\textup{a.s.}}{\underset{K\to +\infty}{\longrightarrow}} \rho(\widetilde{\nu}).
\end{equation*}
    \label{lem:equicontinu}
\end{lemma}
\begin{proof}
    See Supplementary Materials.
\end{proof}

\begin{proposition}[Consistency of the plug-in covariance estimator]
\label{prop:plug-in}
   If $\widehat{\nu}_K$ is a strong consistent estimator of $\nu_0$, then, $\widehat{\MAT\Sigma}_{K,\widehat{\nu}_K}$ is a strongly consistent estimator of $\MAT\Sigma$.
\end{proposition}
\begin{proof}
    This is a direct consequence of Lemma~\ref{lem:equicontinu} as it suffices to take  $\widetilde{\nu}=\nu_0$.
\end{proof}
\begin{proposition}[Uniform almost sure convergence] 
   $\rho_K$ converges to $\rho$ uniformly almost surely on each compact of $]0,+\infty[$ \emph{i.e.} $\forall 0 <a\leq b$, $$\underset{\nu \in [a,b]}{\sup}\|\rho_K(\nu)-\rho(\nu)\| \overset{\textup{a.s.}}{\underset{K\to+\infty}{\longrightarrow}} 0.$$
   \label{prop:uniform_conv}
\end{proposition}

\begin{proof}
 To deduce the uniform convergence on a given compact $[a,b]$, suppose by absurd that $ \underset{\nu \in [a,b]}{\sup} \|\rho_K(\nu)-\rho(\nu)\|$ does not converge to $0$ almost surely. This means the existence of an event $\mathcal{A}$ such that $P(\mathcal{A})>0$ and under $\mathcal{A}$, $\exists \epsilon>0$ verifying $\forall K\in \mathbb{N}$, $\exists \nu_K \in [a,b]$, $\|\rho_K(\nu_K)-\rho(\nu_K)\|>\epsilon$. The obtained sequence $(\nu_K)_K$ belongs to the compact $[a,b]$. Thus, it has a convergent subsequence $(\nu_{K_j})_j$. We denote $\widetilde{\nu}$ its limit. From Lemma~\ref{lem:equicontinu}, $\rho_{K_j}(\nu_{K_j})\underset{j\to \infty}{\longrightarrow}{\rho(\widetilde{\nu})}$ almost surely, in particular under $\mathcal{A}$ . However, under $\mathcal{A}$, we have
 $\epsilon <\|\rho_{K_j}(\nu_{K_j})-\rho(\nu_{K_j})\|\leq \|\rho_{K_j}(\nu_{K_j})-\rho(\widetilde{\nu})\|+\|\rho(\nu_{K_j})-\rho(\widetilde{\nu})\|$. By tending $K$ to $+\infty$, we get $\epsilon<0$, which is impossible and then $P(\mathcal{A})=0$. This leads to a contradiction and hence, concludes the proof.
\end{proof}

The following proposition extends the asymptotic normality of the covariance MLE with the true parameter, given in Equation~\eqref{eq:normal_true}, to $\widehat{\MAT\Sigma}_{K,\nu}$:
\begin{proposition}[Asymptotic normality] 
\label{prop:normal_}
 Let $\nu >0$. 
 Then,
\begin{equation}
    \sqrt{K} \vvec\left( \widehat{\MAT\Sigma}_{K,\nu} -  g(\nu)\MAT\Sigma\right) \overset{(d)}{\underset{K\to \infty}{\longrightarrow}} \mathcal{N}_{p^2}(\VEC 0, \MAT \Delta_\nu),
\end{equation}
where 
\begin{equation*}
    \MAT\Delta_\nu = \sigma_{1,\nu}^\infty (\MAT I_{p^2}+\MAT K_{pp})(\MAT\Sigma \otimes \MAT\Sigma) + \sigma_{2,\nu}^\infty \vvec(\MAT\Sigma) \vvec(\MAT\Sigma)^\top,
\end{equation*}
$\sigma_{1,\nu}^{\infty}= p g(\nu)^2\frac{(np+ 2)(np+\nu)^2\zeta_\nu}{\left(np(np+2) -2(np+\nu)\zeta_\nu\right)^2}$ and,  $2\sigma_{1,\nu}^{\infty}+p\sigma_{2,\nu}^{\infty}= p g(\nu)^2  \frac{(np+\nu)^2\zeta_\nu- (np)^2}{\left((np +\nu)\zeta_\nu-np\right)^2}$ with $\zeta_\nu=E\left[\frac{\mathcal{Q}_0^2}{(\nu g(\nu)+\mathcal{Q}_0)^2}\right]$. 
\end{proposition}
\begin{proof}
     The proof follows exactly the lines of the proof of the asymptotic normality of $\widehat{\MAT\Sigma}_{K,\nu_0}$, provided in \cite{ayadi2024ellipticalw}. Details are given in Supplementary Materials.
\end{proof}

\begin{remark}
  We can describe the asymptotic distribution of the estimation error in terms of the FIM distance thanks to Proposition~\ref{prop:normal_}. In particular, using the same mathematical tools, it is possible to prove that $E[\delta_{\nu_0}^2(\widehat{\MAT\Sigma}_{K,\nu}, g(\nu)\MAT\Sigma)]\underset{K\to+\infty}{\sim} \frac{\mathcal{A}}{K}$ where
  $\mathcal{A} = \frac{n}{2(\nu_0+np+2)} 
        \left[(p(p+1)-2) (\nu_0+np)\frac{\sigma_{1,\nu}^{\infty}}{ g(\nu)^2} + n\nu_0\frac{2\sigma_{1,\nu}^{\infty}+p \sigma_{2,\nu}^{\infty}}{ g(\nu)^2}\right].$
    Obviously, when $\nu=\nu_0$, we get $g({\nu_0})=1$, and we can verify that $\sigma_{1,\nu_0}^\infty=\frac{1}{n}\left(1+\frac{2}{\nu_0+np}\right)$ and $\sigma_{2,\nu}^{\infty} = \frac{2}{\nu_0}\left(1+\frac{2}{\nu_0+np}\right)$. This leads again to the intrinsic Fisher efficiency of $\widehat{\MAT\Sigma}_{K,\nu_0}$ given in Equation~\eqref{eq:cramer_true}.
\circleqed\end{remark}
To end this section, we demonstrate in Proposition \ref{prop:equadiff} the almost sure uniform convergence of the sequence $(\rho_K')_K$ and we characterize a differential equation satisfied by $g$. This paves the way in particular to study some aspects of the behavior of $g$ in Corollary \ref{cor:behavior}. Moreover, Proposition \ref{prop:equadiff} will enable us to prove that for large sample sizes, $\rho_K$ is strictly increasing and will be useful when considering some fixed-point estimators of the shape parameter in Section \ref{sec:regul}.
\begin{proposition}\label{prop:equadiff}
    $(\rho'_K)_K$ converges to $\rho':\nu\mapsto g'(\nu)\MAT\Sigma$ uniformly almost surely on each compact of $]0,+\infty[$ \emph{i.e.} $\forall 0 <a\leq b$, $$\underset{\nu \in [a,b]}{\sup}\|\rho'_K(\nu)-\rho'(\nu)\| \overset{\textup{a.s.}}{\underset{K\to+\infty}{\longrightarrow}} 0.$$ 
    In addition,
   $ g$ satisfies the differential equation:
   \begin{equation}
\label{eq:eqdiff}
g'(\nu)= \frac{1}{\nu}  \left(\frac{ \frac{np}{(\nu+np)^2}}{E\left[\frac{\mathcal{Q}_0}{(\nu g(\nu)+\mathcal{Q}_0)^2}\right]} - g(\nu)\right).
\end{equation}
\end{proposition}
\begin{proof}
    Here is a sketch of the proof. We first leverage the strong version of the uniform large number law\cite{newey1994large} to demonstrate the uniform almost sure convergence of the sequence $(\rho'_K)_K$ over closed intervals to some function. Then, using the theorem of differentiation of function sequences, we conclude the limit of $(\rho'_K)_K$ and derive Equation~\eqref{eq:eqdiff}. For more details, see Supplementary Materials.
\end{proof}

\begin{corollary}[Behavior of $g$]
\label{cor:behavior}
\hfill
\begin{itemize}
    \item $\nu \mapsto  g(\nu)$ is strictly increasing over $]0,+\infty[$. 
    \item $\underset{\nu\to\infty}{\lim} g(\nu)= \frac{\nu_0}{\nu_0-2}$.
\end{itemize}
\end{corollary}
\begin{proof}
    See Supplementary Materials.
\end{proof}

Thanks to Corollary~\ref{cor:error} and Corollary~\ref{cor:behavior}, one can deduce an upper bound of the asymptotic estimation error of the covariance estimator $\widehat{\MAT\Sigma}_{K,\nu}$. In fact, we consider the function that maps $\nu$ to the almost sure limit of $\delta_{\nu_0}^2(\widehat{\MAT\Sigma}_{K,\nu} ,\MAT\Sigma)$ when $K\to+\infty$. For simplicity, we denote it $e:\nu\mapsto \delta_{\nu_0}^2(\widehat{\MAT\Sigma}_{\infty,\nu} ,\MAT\Sigma)=\frac{np\nu_0}{2(\nu_0+np+2)}
\log(g(\nu))^2$. Using the behavior of $g$, we deduce that, starting from some shape parameter $\nu$, the asymptotic estimation error is bounded by 
\begin{equation}
    \label{eq:bound}
   \mathcal{B}:= \frac{np\nu_0}{2(\nu_0+np+2)}
\log\left(\frac{\nu_0}{\nu_0-2}\right)^2.
\end{equation}
In particular, the closer the data is to Gaussianity, the smaller this bound becomes. In this case, if we are only interested in the estimation of the covariance matrix, the choice of $\nu$ used to compute $\widehat{\MAT\Sigma}_{K,\nu}$ is not of utmost importance. Furthermore, as $g'(\nu_0)=\frac{2}{\nu_0(\nu_0+np)}$, one can evaluate the second derivative of the asymptotic error at $\nu_0$: $e"(\nu_0)=\frac{4np}{\nu_0(\nu_0+np+2)(\nu_0+np)^2}$. This quantity tells us how curved the error is in the neighborhood of $\nu_0$. Obviously, the curvature of the error decreases when the real shape parameter $\nu_0$ gets larger. Furthermore, the larger the model's dimension $np$ is, the flatter the error becomes around $\nu_0$. All these aspects will be somehow verified in Section~\ref{sec:exps}.

\begin{remark}
    A part of the results derived in this section is evoked in the study of the center matrix estimation for $t$- Wishart distributions ($n>p$) for an unknown shape parameter, established in Chapter 5 of \cite{ayadi2025robust}. Moreover, in that chapter, the study is extended to other Elliptical Wishart distributions (always under the hypothesis of $n>p$).
    \circleqed
\end{remark}
\section{Estimation of the shape parameter}
\label{sec:tW}
Here, we propose estimators for $\nu_0$ in  $t_{p\times n}(\MAT 0,\MAT\Sigma,\nu_0)$ with an unknown covariance $\MAT\Sigma \in \mathcal{S}_p^{++}$ using various data-driven algorithms inspired by the estimation methods developed for the multivariate case~\cite{pascal2021improved,ollila2019optimal,ollila2020shrinking}. The resulting shape parameter estimators are strongly consistent. This enables us to get a strongly consistent estimator for the unknown true covariance, as stated in Proposition~\ref{prop:plug-in}. 

Let $\{\MAT X_k\}_{k=1}^K$ be IID samples drawn from $t_{p\times n}(\MAT 0,\MAT\Sigma,\nu_0)$, and let $\MAT S_k = \MAT X_k\MAT X_k^\top$. The covariance matrix $\MAT\Sigma$ and the shape parameter $\nu_0$ are unknown. We recall that the natural way to jointly estimate the covariance matrix and the shape parameter is to derive the MLE, which is defined as:
\begin{equation*}
(\widehat{\MAT\Sigma},\widehat{\nu}) = \argmin_{(\MAT\Sigma,\nu)\in \mathcal{S}_p^{++}\times ]0,+\infty[} L(\MAT\Sigma,\nu),
\end{equation*}
where 
   $L(\MAT\Sigma,\nu) = \frac{nK}{2} \log|\MAT\Sigma| - \frac{npK}{2}\log(\nu) + K \log\left[\frac{\Gamma(\frac{\nu+np}2)}{\Gamma(\frac{\nu}{2})}\right]\\
    -\frac{\nu+np}{2} \sum_{k=1}^K \log\left(1+\frac{\tr(\MAT\Sigma^{-1}\MAT S_k)}{\nu}\right)$.
The differentiation leads to a system of two fixed-point equations for deriving the critical point $(\widehat{\MAT\Sigma},\widehat{\nu})$:
\begin{equation*}
     \left\{\begin{array}{@{}l@{}}
    \widehat{\MAT\Sigma} = \frac{1}{nK} \sum_{k=1}^K \frac{\widehat{\nu}+np}{\widehat{\nu}+\tr(\widehat{\MAT\Sigma}^{-1}\MAT S_k)} \MAT S_k\\
    \frac{1}{K}\sum_{k=1}^K \log\left(1+\frac{\tr(\widehat{\MAT\Sigma}^{-1}\MAT S_k)}{\widehat{\nu}}\right) = \psi\left(\frac{\widehat{\nu}+np}{2}\right)- \psi\left(\frac{\widehat{\nu}}{2}\right)
  \end{array}\right.\,,
\end{equation*}
where $\psi$ is the Digamma function. The main drawback of this method is proving of the existence of such a double critical point. Moreover, this kind of approach is known to be numerically unstable \cite{liu1995ml} when using the fixed-point system. 
To overcome the challenges of joint estimation, we propose to derive a consistent estimator, $\widehat{\nu}$, of the true parameter $\nu_0$, and then plug it in Algorithm \ref{alg:rcg} to get a strongly consistent estimator of the true covariance matrix, as established in Proposition~\ref{prop:plug-in}. 

Now, let us focus on constructing our consistent estimator of the shape parameter $\nu_0$ when the true covariance matrix is unknown. We are inspired by the techniques in the multivariate $t$- distribution \cite{pascal2021improved,ollila2019optimal,ollila2020shrinking}. 
A simple way to obtain such an estimator is to use the elliptical kurtosis \cite{ollila2019optimal}:\footnote{We suppose in this case that $\nu_0$ is greater than $4$}
\begin{equation}
    \widehat{\nu}^{\textup{kurtosis}}_K = \frac{2}{\max(\widehat{\kappa},0)}+4,
    \label{eq:kurtosis}
\end{equation}
where $\widehat{\kappa} = \frac{1}{np(np+2)K}\sum_{k=1}^{K} \tr(\widehat{\MAT\Sigma}_K^{\mathcal{N}-1}\MAT S_k)^2-1$, and $\widehat{\MAT\Sigma}_K^{\mathcal{N}}$ is given by Equation \eqref{eq:mleW}.
More interestingly, we next develop three automatic, data-adaptive methods for computing the shape parameter, which are similar to the estimators introduced by \cite{ollila2020shrinking} and \cite{pascal2021improved}. 
\subsection{Shape Parameter Estimation Algorithms}
\label{subsec:algo_pop}
Let $\tau_0 = \frac{\nu_0}{\nu_0-2}$; $\nu_0$ is assumed to be larger than $2$. When $\MAT X\sim t_{p\times n}(\MAT 0,\MAT\Sigma,\nu_0)$, it follows from \cite{gupta1994moments} that 
\begin{equation}
\label{eq:expec_t}
E[\MAT X\MAT X^\top]= n \tau_0 \MAT\Sigma.
\end{equation}
Based on Equation \eqref{eq:expec_t}, we deduce that for a given $\widehat{\MAT\Gamma}_K$ estimator of $\MAT\Sigma$ derived from $\{\MAT X_k\}_{k=1}^K$, $\tau_0$ can be estimated as~\cite{ollila2020shrinking}: 
\begin{equation*}
    \widehat{\tau}_K^{(1)} = \frac{1}{p} \tr(\widehat{\MAT \Gamma}_K^{-1}\widehat{\MAT\Sigma}_K^{\mathcal{N}}).
    \label{eq:df_estim2}
\end{equation*}
It is clear that if $\widehat{\MAT\Gamma}_K$ is strongly consistent, then 
$\widehat{\tau}_{K}^{(1)}$ converges almost surely to $\tau_0$ when $K$ tends to $+\infty$, and thus 
$\widehat{\nu}_K^{(1)}$ is a strongly consistent estimators of $\nu_0$ (as $\widehat{\nu}_K = \frac{2\widehat{\tau}_K}{\widehat{\tau}_K-1}$). This estimator leads to an iterative algorithm in which we opt for the covariance MLE as the estimator of the covariance matrix. At iteration $t+1$, we have:
\begin{equation*}
    \widehat{\tau}_{K,t+1}^{(1)} = \frac{1}{p}\tr(\widehat{\MAT\Sigma}_{K,\widehat{\nu}_{K,t}^{(1)}}^{-1}\widehat{\MAT\Sigma}_K^\mathcal{N})),
\end{equation*}
where $\widehat{\nu}_{K,t}^{(1)} =\frac{2\widehat{\tau}_{K,t}^{(1)}}{\widehat{\tau}_{K,t}^{(1)}-1}$ and $\widehat{\MAT\Sigma}_{K,\widehat{\nu}_{K,t}^{(1)}}$ is the covariance MLE computed using $\widehat{\nu}_{K,t}^{(1)}$
, it is the solution to the fixed-point equation:
\begin{equation*}
    \MAT W = \frac{1}{nK}\sum_{k=1}^K \frac{\widehat{\nu}_{K,t}^{(1)}+ np}{\widehat{\nu}_{K,t}^{(1)}+\tr(\MAT W^{-1}\MAT S_k)} \MAT S_k.
\end{equation*}

In \cite{pascal2021improved}, the authors proposed a more sophisticated version of $\widehat{\nu}_{K}^{(1)}$; its matrix-variate adaptation can be written as:
\begin{equation}
     \widehat{\tau}_K^{(2)}=\frac{1}{npK}\sum_{k=1}^K\tr(\widehat{\MAT\Gamma}_{[k]}^{-1}\MAT S_k) ,
     \label{eq:df_estim3}
\end{equation}
where $\widehat{\MAT\Gamma}_{[k]}$ is an estimator of $\MAT\Sigma$ derived from $\{\MAT X_l\}_{l\neq k}$ (all samples except the $k$-th observation). Based on Equation~\eqref{eq:df_estim3}, we can develop an recursive algorithm for estimating $\tau_0$ where the update is given by:
\begin{equation*}
    \widehat{\tau}_{K,t+1}^{(2)} = \frac{1}{npK}\sum_{k=1}^K\tr\left(\widehat{\MAT\Sigma}_{[k],\widehat{\nu}_{K,t}^{(2)}}^{-1}\MAT S_k\right),
\end{equation*}
where $\widehat{\MAT\Sigma}_{[k],\widehat{\nu}_{K,t}^{(2)}}$ is the covariance MLE computed using the shape parameter $\widehat{\nu}_{K,t}^{(2)}$ and derived from $\{\MAT S_l\}_{l\neq k}$ (all samples except the $k$-th observation) \emph{i.e.,}, it is the solution to the fixed-point equation:
\begin{equation*}
    \MAT W = \frac{1}{n(K-1)}\sum_{l\neq k} \frac{\widehat{\nu}_{K,t}^{(2)}+ np}{\widehat{\nu}_{K,t}^{(2)}+\tr(\MAT W^{-1}\MAT S_l)} \MAT S_l.
\end{equation*}
To conclude, the two proposed estimators can be written as the solutions to the fixed-point equation :
\begin{equation}
    \widehat{\tau}_K^{(i)}= G_K^{(i)}\left( \widehat{\tau}_K^{(i)}\right),\qquad i\in \{1,2\},
    \label{eq:fixed_tau}
\end{equation}
such that for $\tau>1$
\begin{equation}
\label{eq:fixed_fct}
    \begin{split}
        G_K^{(1)}(\tau) &= \frac{1}{p}\tr\left(\widetilde{\rho}_K(\tau)^{-1}\widehat{\MAT\Sigma}_K^\mathcal{N}\right), \quad \mbox{and}\\
G_K^{(2)}(\tau) &= \frac{1}{npK}\sum_{k=1}^K\tr\left(\widetilde{\rho}_{[k]}(\tau)^{-1}\MAT S_k\right),    \end{split}
\end{equation}
where $$\widetilde{\rho}_K:\tau \in ]1,+\infty[\mapsto \rho_K\left(\frac{2\tau}{\tau-1}\right)$$ with $\rho_K:\nu \in ]2,+\infty[\mapsto \widehat{\MAT\Sigma}_{K,\nu}$ the covariance  MLE computed with $\nu$ and derived from the samples $\{\MAT X_k\}_{k=1}^K$ and similarly, $$\widetilde{\rho}_{[k]}:\tau\in ]1,+\infty[ \mapsto \rho_{[k]}\left(\frac{2\tau}{\tau-1}\right)$$ with $\rho_{[k]}:\nu\in ]2,+\infty[\mapsto \widehat{\MAT\Sigma}_{[k],\nu}$ the covariance MLE computed with $\nu$ and derived from the samples $\{\MAT X_l\}_{l\neq k}$.
 The estimators $\widehat{\nu}_K^{(1)}$
 and $\widehat{\nu}_K^{(2)}$ are computed recursively by Algorithms~\ref{alg:estim1} and \ref{alg:estim3}, respectively. We choose the kurtosis estimation, given by \eqref{eq:kurtosis},  for the initialization. We point out that neither the convergence of these algorithms nor the consistency of the derived estimators is demonstrated for now. This is the purpose of the next sections.

\begin{algorithm}[h!]
   \caption{$1^\textup{st}$ method of $t$-Wishart estimator for $\nu_0$}
   \label{alg:estim1}
   \footnotesize
\begin{algorithmic}
   \STATE{\bf Input:}  Samples  $\{\MAT X_k\}_{k=1}^K$ IID drawn from $t_{p\times n}(\MAT 0,\MAT\Sigma,\nu_0)$ such that $\MAT\Sigma \in \mathcal{S}_p^{++}$ and $\nu_0>4$ are unknown. 
   \STATE{\bf Initialize:} $\widehat{\nu}_{0} =\widehat{\nu}^{\textup{kurtosis}}_K $ (Equation \eqref{eq:kurtosis}). 
   \FOR{$t \in \{0,\dots,T_{\max}\}$}
       \STATE 1) Compute the covariance MLE of all samples with $\widehat{\nu}_{t}$, denoted by $\widehat{\MAT{\Sigma}}_{K,\widehat{\nu}_{t}}$ (using Algorithm \ref{alg:rcg}). 
       \STATE 2) Update : $\widehat{\tau}_{t+1} = G_K^{(1)}(\widehat{\tau}_{t})$.
       \STATE 3) Update : $\widehat{\nu}_{t+1} = \frac{2 \widehat{\tau}_{t}}{\widehat{\tau}_{t}-1}$
       \IF{ $| \widehat{\nu}_{t+1}-\widehat{\nu}_{t}| < 0.05\,\widehat{\nu}_{t}$}  \STATE break
       \ENDIF
       \ENDFOR
   \STATE {\bf Output:} $\widehat{\nu}_K^{(1)} = \widehat{\nu}_{t+1}$
\end{algorithmic}
\end{algorithm}
\begin{algorithm}[h!]
   \caption{$2^\textup{nd}$ method of the $t$-Wishart estimator for $\nu_0$}
   \label{alg:estim3}
   \footnotesize
\begin{algorithmic}
   \STATE{\bf Input:} Samples  $\{\MAT X_k\}_{k=1}^K$ IID drawn from $t_{p\times n}(\MAT 0,\MAT\Sigma,\nu_0)$ such that $\MAT\Sigma\in \mathcal{S}_p^{++}$ and $\nu_0>4$ are unknown.
   \STATE{\bf Initialize:} $\widehat{\nu}_{0} = \widehat{\nu}^{\textup{kurtosis}}_K $ (Equation \eqref{eq:kurtosis}). 
   \FOR{$t \in \{0,\dots,T_{\max}\}$}
       \STATE 1) For each $k \in [\![1,K]\!]$, compute the covariance MLE of all samples except from the $k$th sample with $\widehat{\nu}_{t}$, denoted by $\widehat{\MAT{\Sigma}}_{[k],\widehat{\nu}_{t}}$ (using Algorithm \ref{alg:rcg}). 
       \STATE 2) Update : $\widehat{\tau}_{t+1}=G_K^{(2)}(\widehat{\tau}_{t})$. 
       \STATE 3) Update : $\widehat{\nu}_{t+1} = \frac{2 \widehat{\tau}_{t+1}}{\widehat{\tau}_{t+1}-1}$
        \IF{ $| \widehat{\nu}_{t+1}-\widehat{\nu}_{t}| < 0.05\,\widehat{\nu}_{t}$}  \STATE break
       \ENDIF
   \ENDFOR
   \STATE {\bf Output:} $\widehat{\nu}_K^{(2)} = \widehat{\nu}_{t+1}$
\end{algorithmic}
\end{algorithm}

\begin{remark}
    We point out that it is possible to take into account the multiplicative term $1-\frac{p}{K}$ in the expression of the derived recursive estimators (\emph{i.e.}, $\widehat{\tau}^{(i)}=\Tilde{G}^{(i)}_K(\widehat{\tau}_K^{(i)})$ with $\Tilde{G}^{(i)}_K : \tau \mapsto \left(1-\frac{p}{K}\right)G^{(i)}_K(\tau)$ for  $i\in \{1,2\}$). Such a correction term would make the estimation strategy well-suited to the case of high-dimensional settings, namely when $p,K\to +\infty$ such that $\frac{p}{K} \to c\in ]0,1[$. The theoretical proof of the impact of this correction is beyond the scope of this paper.
\circleqed\end{remark}

\subsection{Convergence Analysis of the Shape Estimation Algorithms}
\label{subsec:conv_pop}
In this section, we examine the convergence of the proposed estimation algorithms, which implies the existence and uniqueness of the solution to the fixed-point equation given in \eqref{eq:fixed_tau}. We note that none of the proposed algorithms in \cite{ollila2020shrinking,pascal2021improved} for the multivariate case provided theoretical guarantees of convergence. 
Given the samples $\{\MAT X_k\}_{k=1}^K$ and the initialization $\widehat{\nu}^{(i)}_{K,0}$, we denote by $(\widehat{\tau}_{K,t}^{(i)})_{t \in \mathbb{N}}$ the sequence recursively constructed using the $i$-th estimation method \emph{i.e.},
\begin{equation}
    \widehat{\tau}_{K,t+1}^{(i)} = G_K^{(i)}(\widehat{\tau}_{K,t}^{(i)}),
    \label{eq:recursion}
\end{equation}
where $G_K^{(i)}$ is defined in Equation~\eqref{eq:fixed_fct}. Our first objective is to prove the existence of a solution to the fixed-point equation given in \eqref{eq:fixed_tau}. Second, we prove that, under an additional assumption on the sample size $K$, the sequence defined by \eqref{eq:recursion} converges. The main idea is to demonstrate that for a sufficiently large sample-size $K$, the functions $\nu \mapsto \rho_K(\nu)$ and $\nu\mapsto \rho_{[k]}(\nu)$ are almost surely strictly increasing over each closed interval, as established in Proposition~\ref{prop:deriv2}, which allows us to conclude that the considered sequences are strictly increasing. This leads to the convergence proof in Proposition~\ref{prop:convergence}. We point out that each time we provide generic proofs that work for the two introduced estimation methods. 

\begin{proposition}[Existence of estimators as fixed points]
    For $i\in \{1,2\}$, the fixed-point equation given by~\eqref{eq:fixed_tau} admits a solution.
    \label{prop:existence_estim}
\end{proposition}
\begin{proof}
    From Proposition~\ref{prop:continu}, $\rho_K$ and $\rho_{[k]}$ are continuous over $]2,+\infty[$. 
    Then, $\widetilde{\rho}_K:\tau\mapsto\rho_K( \frac{2\tau}{\tau-1})$ and $\widetilde{\rho}_{[k]}:\tau\mapsto\rho_{[k]}( \frac{2\tau}{\tau-1})$ are continuous over $]1,+\infty[$. Consequently, $\tau \mapsto G_K^{(i)}(\tau)$ is continuous over $]1,+\infty[$. Besides, using Equation~\eqref{eq:continu}, $\lim_{1^{-}}G_K^{(i)} \leq 1$ (more precisely, it is equal to $1$), and $\lim_{+\infty} G_K^{(i)}$ is finite (since $\underset{\tau\to+\infty}{\lim}\widetilde{\rho}_K(\tau)=\rho_K(2)$ and $\underset{\tau\to+\infty}{\lim}\widetilde{\rho}_{[k]}(\tau)=\rho_{[k]}(2)$). Therefore, $G_K^{(i)}$ is bounded. Thus, the sequence $(\widehat{\tau}_{K,t}^{(i)})_{t\in \mathbb{N}}$  defined in Equation~\eqref{eq:recursion} is bounded. Thus, it admits a convergent subsequence  $(\widehat{\tau}_{K,t_\ell}^{(i)})_{\ell \in \mathbb{N}}$. We denote $\widehat{\tau}_K^{(i)}$ its limit. Thus, one gets $\widehat{\tau}_K^{(i)} = \underset{\ell\to+\infty}{\lim} G_K^{(i)}(\widehat{\tau}_{K,t_\ell}^{(i)}) = G_K^{(i)}(\widehat{\tau}_K^{(i)})$, where the last equality stems from the continuity of $G_K^{(i)}$. This is enough to conclude.
\end{proof}


\begin{proposition}\label{prop:deriv2}
   Let $b>a>0$. There exists $K_0\in \mathbb{N}$ such that $\forall K\geq K_0$, $\forall \nu \in[a,b]$, $\rho'_K(\nu) \succ \MAT 0$ and $\rho'_{[k]}(\nu) \succ \MAT 0$ almost surely \emph{i.e.}, the functions $\rho_K:\nu\mapsto \widehat{\MAT\Sigma}_{[k],\nu}$ and $\rho_K:\nu\mapsto \widehat{\MAT\Sigma}_{[k],\nu}$ are almost surely strictly increasing\footnote{in the sense of the order on $\mathcal{S}_p^{++}$} over $[a,b]$. 
\end{proposition}
\begin{proof}
    From Corollary~\ref{cor:behavior}, $\nu\mapsto  g(\nu)$ is strictly increasing. 
In other words, $\rho'\succ \MAT 0$ over $[a,b]$ and thus $\forall \nu>0$.
From Proposition~\ref{prop:equadiff}, $$\underset{\nu\in[a,b]}{\sup}\|\rho'_K(\nu)-\rho'(\nu)\| \overset{\textup{a.s.}}{\underset{K\to+ \infty}{\longrightarrow}}0.$$  Consequently, we deduce that the functions $\nu \mapsto \rho_K(\nu)$ are almost surely strictly increasing over each closed interval for a sufficiently large sample size $K$. Similar arguments enable us to prove the same thing for the functions $\nu \mapsto \rho_{[k]}(\nu)$. 
\end{proof}
\begin{proposition}
\label{prop:convergence}
    For a sufficient sample-size $K$, the sequences $(\widehat{\nu}_{K,t}^{(i)})_{t\in \mathbb{N}}$ converge (when $t \to+\infty$) for each $i\in \{1,2\}$. Moreover, $\tau^{(i)}_K$ is unique.
\end{proposition}
\begin{proof}
    See Supplementary Materials.
\end{proof}

\subsection{Consistency of the shape parameter's estimators}
\label{subsec:consistency_pop}
The following proposition establishes at once the strong consistency of $\widehat{\nu}_{K}^{(1)}$
and $\widehat{\nu}_{K}^{(2)}$, derived by Algorithms~\ref{alg:estim1} and~\ref{alg:estim3}:
\begin{proposition}
    Suppose that $\nu_0>4$. For $i\in \{1,2\}$, $\widehat{\nu}_{K}^{(i)}$ is a strongly consistent estimator of $\nu_0$.
    \label{prop:consist}
\end{proposition}
\begin{proof}
    See Supplementary Materials.
\end{proof}

At the end of this section, we deduce strongly consistent estimators for the covariance matrix $\MAT\Sigma$ of the $t$- distribution $t_{p\times n}(\MAT 0,\MAT\Sigma,\nu_0)$ when $\nu_0$ is unknown: first, we compute one of the $\widehat{\tau}_K^{(i)}$ for $i\in\{1,2\}$ using the proposed algorithms and then, $\widehat{\nu}_K^{(i)}=2\widehat{\tau}_K^{(i)}/(\widehat{\tau}_K^{(i)}-1)$, which is a strongly consistent estimator of $\nu_0$. Finally, we use the obtained $\widehat{\tau}_K^{(i)}$ as an input in Algorithm~\ref{alg:rcg}, leading to the covariance estimator $\widehat{\MAT\Sigma}_{K,\widehat{\tau}_K^{(i)}}$. Thanks to Proposition~\ref{prop:plug-in}, this is a strongly consistent estimator of the covariance matrix $\MAT\Sigma$.

\section{Numerical experiments}
\label{sec:exps}

\subsection{Simulated data}
The purpose of the experiments on simulated data is to evaluate the performance of the proposed estimators, namely the maximum likelihood estimator of the covariance matrix and the different estimators for the shape parameter suggested in Section~\ref{subsec:algo_pop}. 
To generate synthetic data, we start by generating a covariance matrix $\MAT\Sigma\in\mathcal{S}_p^{++}$.
To do so, we set $\MAT\Sigma=\MAT{H}\MAT{\Lambda}\MAT{H}^\top$, where $\MAT{H}\in\mathbb{R}^{p\times p}$ is uniformly distributed on the orthogonal group and $\MAT{\Lambda}\in\mathbb{R}^{p\times p}$ is a positive definite diagonal matrix such that the smallest and largest diagonal values are $1/\sqrt{c}$ and $\sqrt{c}$ (with $c$ is the condition number with respect to inversion of $\MAT{\Lambda}$), and its other elements are uniformly distributed in between. In all the experiments, we choose $c=\sqrt{10 p}$ as the conditioning number.
Then, random matrices $\{\MAT X_k\}_{k=1}^K$ are drawn from $t_{p\times n}(\MAT 0,\MAT\Sigma,\nu_0)$. When $n<p$, we generate random vectors $\{\VEC z_k\}_{k=1}^K$ from the multivariate $t$- distribution $t_{np}(\VEC 0,  \MAT I_{np},\nu_0)$. We derive each $\MAT Z_k \in \mathbb{R}^{p\times n}$ such that $\vvec(\MAT Z_k)=\VEC z_k$. We would mention that $\MAT Z_k \overset{\text{IID}}{\sim} t_{p\times n}(\MAT 0, \MAT I_p,\nu_0)$. Then, $\MAT X_k =\MAT H \MAT \Lambda^{\frac{1}{2}}\MAT Z_k$. Finally, we compute the associated SCM $\MAT S_k=\MAT X_k \MAT X_k^\top$, as the considered covariance estimators only depend on the $\MAT S_k$'s. When $n\geq p$, it is possible to proceed as above. Nonetheless, as the degree of freedom $n$ increases, the computational burden of this process grows rapidly since it implies generating $np$-dimensional vectors. In such a case, the method described above is really
not satisfying. To ensure computational efficiency, we rather generate directly random SPD matrices $\{\MAT S_k\}_{k=1}^K$ from the $t$-Wishart distribution $t\mathcal{W}(n,\MAT\Sigma,\nu_0)$ using the efficient generation algorithm suggested in \cite{ayadi2024elliptical}.
\subsubsection{Performance of shape parameter estimation algorithms}
\begin{figure*}
    \centering
     \scalebox{0.9}{\input{new_figures/compare_dfs}}  

    \vspace*{-8pt}
    \caption{Error measure $\log(|\widehat{\nu}_K-\nu_0|/\nu_0)$.
    Shape parameters for simulated $t$-Wishart random matrices $\{\MAT S_k\}_{k=1}^K$ are $\nu_0=10$ (top) and $\nu_0=100$ 
    (bottom). The displayed estimators are $\widehat{\nu}_K^\textup{kurtosis}$, the kurtosis estimator computed with Equation~\eqref{eq:kurtosis} along with $\widehat{\nu}_K^{(1)}$ and $\widehat{\nu}_K^{(2)}$, computed with Algorithms~\ref{alg:estim1}  and \ref{alg:estim3}, respectively. 
    Means and standard deviations are computed over $20$ Monte Carlo repetitions.}
    \label{fig:compare_df_estims_n}
\end{figure*}
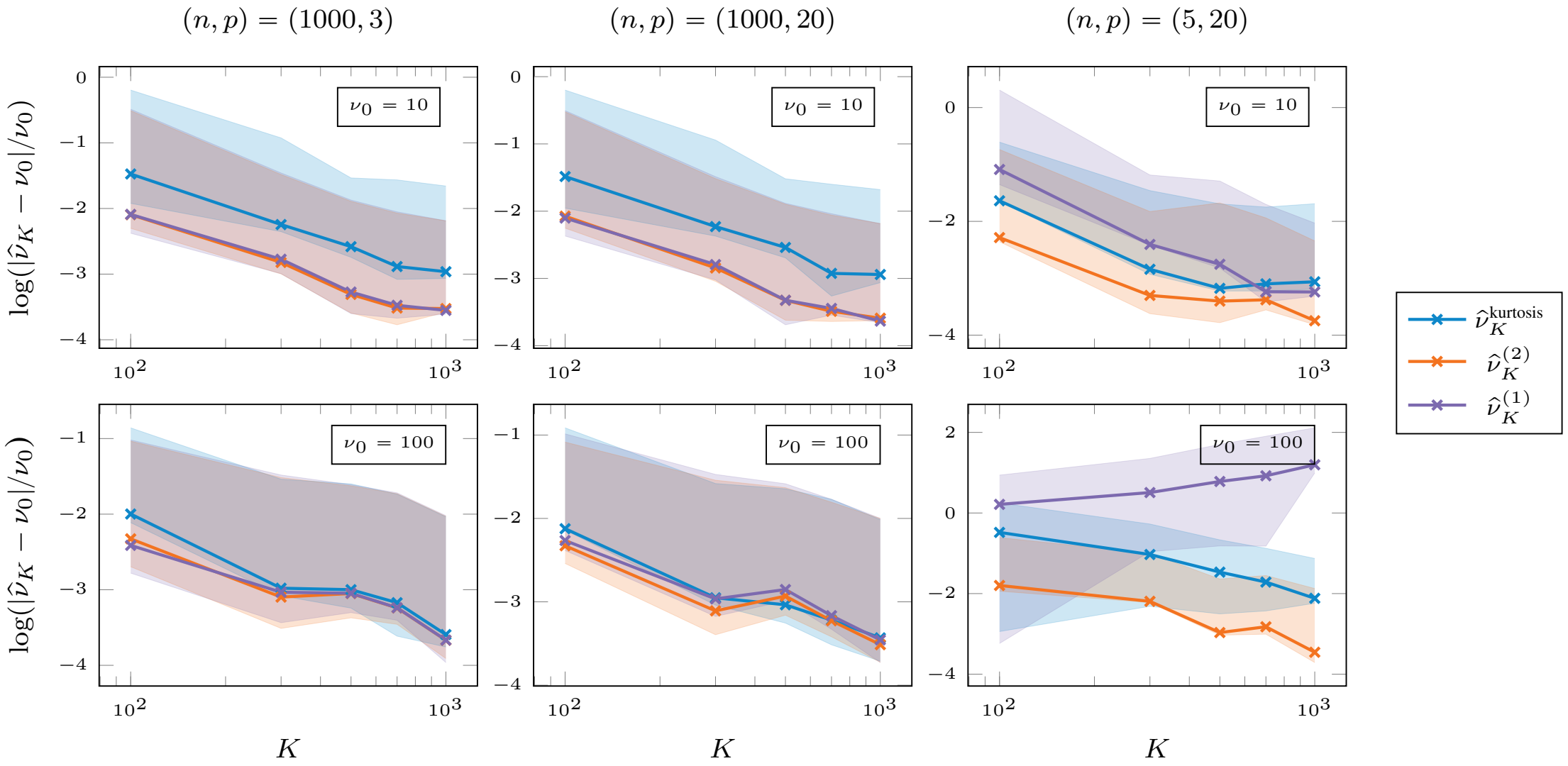

The purpose now is to assess the accuracy of the estimators proposed in Section~\ref{sec:tW} to estimate the true shape parameter $\nu_0$. To do so, we look at the performance of estimators $\widehat{\nu}_K^\textup{kurtosis}$ (derived with Equation~\eqref{eq:kurtosis} to which we integrate the correction term \footnote{We replace $\widehat{\kappa}$ by $\widehat{\kappa}_\textup{corr} = \frac{\widehat{\kappa}+1}{1-\frac{p}{K}}-1$}  $1-\frac{p}{K}$ in Equation~\eqref{eq:kurtosis}),  $\widehat{\nu}_K^{(1)}$ 
and $\widehat{\nu}_K^{(2)}$ (derived thanks to algorithms~\ref{alg:estim1} and \ref{alg:estim3}) on the generated data for different settings ($n,p,\nu_0$). We observe their error measures as a function of the number of random matrices $K$. The obtained results are displayed in Figure~\ref{fig:compare_df_estims_n}.
%

The general observation is that error measures tend to $0$ when $K$ gets larger (except for $\widehat{\nu}_K^{(1)}$ for $(n,p,\nu_0)=(5,20,100)$ due to some SPD numerical issues; that's the $n<p$, near-Gaussian regime where $\tau\to1$ and the inversion $\nu=2\tau/(\tau-1)$ is ill-conditioned).
For the heavy-tailed scenarios ($\nu_0=10$), the kurtosis estimator $\widehat{\nu}_K^\textup{kurtosis}$ yields the worst performance when $n\geq p$. Meanwhile, the other estimators have close error measures, but $\widehat{\nu}_K^{(2)}$ remains the best one. When $n<p$,  the best estimator is $\widehat{\nu}_K^{(2)}$.
When we get closer to Gaussianity with $\nu_0=100$ with $n\geq p$, the performance of the kurtosis estimator improves. 
When $K$ gets larger, all the estimators yield similar performances. This does not hold when $n<p$, as $\widehat{\nu}_K^{(2)}$ becomes again significantly the best estimator.
In conclusion, $\widehat{\nu}_K^{(2)}$ has the best performance for almost all settings, in particular for a small sample size $K$. However, we point out that the corresponding algorithm~\ref{alg:estim3} suffers from a significantly high computational time, especially for large $K$ and large $p$: in each iteration, one has to run $K$ times Algorithm~\ref{alg:rcg} to compute the $t$-Wishart MLE of all samples except a single observation. Thus, we may opt for $\widehat{\nu}_K^{(2)}$ for small $K$ and small $p$. For the other cases, when dealing with a heavy-tailed scenario, we prefer $\widehat{\nu}_K^{(1)}$. However, for Gaussian-close scenarios, the kurtosis estimator is preferred.

\subsubsection{Performance of the plug-in covariance estimator}
\begin{figure*}
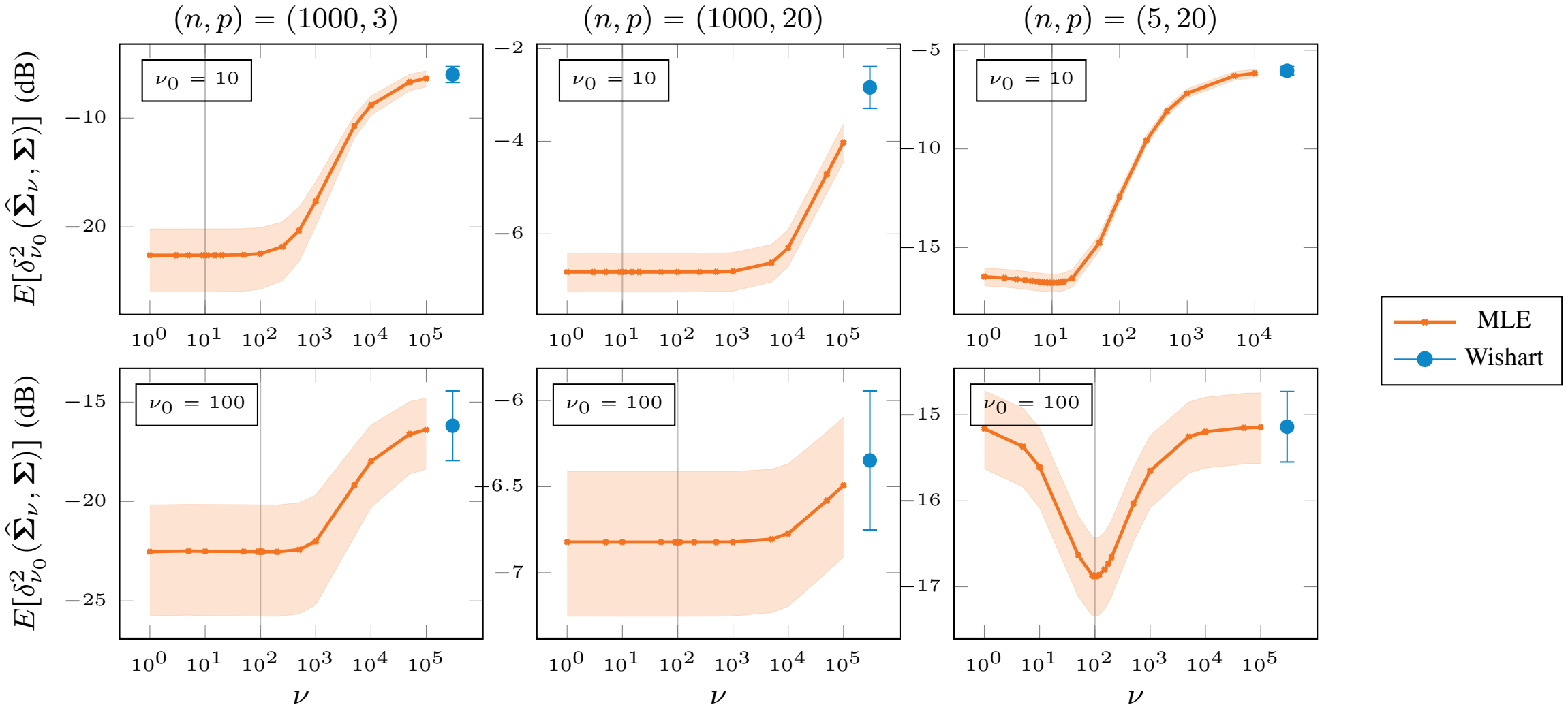

    \centering
\include{new_figures/perf_vs_df}
    \vspace*{-33pt}
    \caption{Error measure $\delta_{\nu_0}^2(\widehat{\MAT\Sigma}_\nu,\MAT\Sigma)$ as a function of $\nu$.
    The fixed parameter is 
    $K=1000$.
    Shape parameters for simulated $t$-Wishart matrices $\{\MAT S_k\}_{k=1}^K$ are $\nu_0=10$ (top) and $\nu_0=100$
    (bottom).
    Means and standard deviations are computed over $50$ Monte Carlo repetitions.}
    \label{fig:perf_vs_df_n}
\end{figure*}

Now, we are interested in the performance of the plug-in estimator obtained by the $t$-Wishart covariance MLE computed with the estimated shape parameter $\widehat{\nu}$. To achieve this, we focus on the impact of the shape parameter used for the covariance estimation on the error measures of the corresponding covariance MLE. Thus, we consider $\widehat{\MAT\Sigma}_{\nu}$, the $t$-Wishart covariance MLE computed with some $\nu$ on $t$-Wishart generated data with the true parameter $\nu_0$. We investigate the evolution of the error measures of $\widehat{\MAT\Sigma}_{\nu}$ as a function of $\nu$. Several combinations of $(n,p,\nu_0)$ are considered with a fixed sample size at $K=1000$.
The obtained results are displayed in Figures~\ref{fig:perf_vs_df_n}.
%
When $n\geq p$, we observe that the error measure of the covariance MLE features three regimes: a first plateau for small shape parameters, a second plateau for large shape parameters, and in between, an increase (sharp for $\nu_0=10$ and softer for $\nu_0=100$). The maximum error is attained when $\nu$ tends to infinity, \emph{i.e.}, when the estimator gets closer to the Wishart estimator.
 Even if the error seems to be constant from small values of $\nu$ to a neighborhood of the true parameter $\nu_0$, the minimum error is actually attained at $\nu_0$. This is not visible in our figure. Meanwhile, when $n<p$, the minimum error is obviously reached at $\nu_0$.
 Finally, we point out that the behavior of the error can be partially \footnote{The theoretical explanation holds for $K\to+\infty$. In experiments, we choose $K=1000$, which does not always enable us to attain the required threshold to be close to the asymptotic error. This threshold is expected to get larger when $\nu_0$ gets smaller or $n$ or $p$ gets larger. In other words, for small $n$ and $p$ (for instance $(n,p)=(5,20)$), we are "close" to the asymptotic error with $K=1000$} explained by Equation~\eqref{eq:asymptotic_error_bis} and the upper bound established in Equation~\eqref{eq:bound} and discussed at the end of Section~\ref{sec:regul}. 
 In summary, using an arbitrarily small $\nu$ for the estimation of the covariance seems to be efficient for both heavy-tailed and Gaussian-close scenarios, especially for large $p$. Such a strategy ensures that the performance of the estimator does not deteriorate too much, and thus becomes satisfactory when we are only interested in estimating the covariance parameter without the computational burden of estimating the shape parameter.

\subsection{Classification of real EEG data}
We consider the classification of electroencephalographic (EEG) data. EEG is a non-invasive modality that involves recording the electrical potentials coming from a subject's brain via a set of electrodes placed on the scalp.
EEG is extensively exploited in brain-computer interfaces (BCI). The decoding task of BCI boils down to a classification problem where the main challenges are a high level of noise and outliers, along with the variability in recordings between subjects. One of the well-known BCI paradigms is the Motor Imagery (MI) paradigm.
MI is a mental process where the subject mentally visualizes a physical action such as moving their left or right hand, feet, tongue~\cite{pfurtscheller2001motor}, \textit{etc}.
Each action corresponds to a class, and the goal is to identify them from raw signals. We focus on the MI paradigm in this paper.

The training dataset consists of labeled EEG signal matrices  $\{\MAT X_k\}_{k=1}^K$ in $\mathbb{R}^{p\times n}$, where $p$ is the number of electrodes placed on the scalp and $n$ is the number of time samples. Obviously, $n>p$. We point out that the SPD samples $\{\MAT S_k\}_{k=1}^K$ in $\mathcal{S}_p^{++}$ are derived as SCMs from the EEG signals: $\MAT S_k=\MAT X_k\MAT X_k^\top$.
We are interested in $6$ datasets of the MI paradigm: 
BNCI2014-001 ($n=1000$, $p=22$, 9 subjects, 4 classes), 
BNCI2014-002 ($n=2560$, $p=15$,  14 subjects, 2 classes), 
BNCI2014-004 ($n=1125$, $p=3$, 9 subjects, 2 classes),
BNCI2015-001 ($n=1280$, $p=13$, 12 subjects, 2 classes),
Weibo2014 ($n=800$, $p=60$, 10 subjects, 7 classes), and
Zhou2016 ($n=2500$, $p=14$, 4 subjects, 3 classes).
 A \textbf{cross-subject} classification is run with the Benchopt's BCI benchmark\cite{benchopt}\footnote{\url{https://github.com/benchopt/benchmark_bci.git}}: one uses all the trials from different subjects to train the classifier and evaluate the trials from a subject that was not included in the training data. 
 The scoring metric is the testing balanced accuracy. For MI, we compare the baseline method, the Riemannian Minimum-Distance-to-Mean (RMDM) classifier~\cite{barachant2010riemannian} with covariance matrices the Oracle Approximating Shrinkage (OAS) estimator~\cite{chen2010shrinkage} instead of SCM, to the different versions of $t$-Wishart-based discriminative classifier, $t\mathcal{W}$DA, described in \cite{ayadi2024ellipticalw}.
 More specifically, we consider the original $t\mathcal{W}$DA, where the shape parameter is taken as a hyperparameter common to all classes. A first classifier is obtained with $\nu=10$ and a second one with $\nu=+\infty$, which corresponds to the Wishart-based classifier, denoted by $\mathcal{W}$DA. Additionally, we consider $t\mathcal{W}$DA(kurt),  $t\mathcal{W}$DA(1) and 
 $t\mathcal{W}$DA(2), wherein the shape parameter of each class is rather estimated using the kurtosis method~\eqref{eq:kurtosis},  Algorithm~\ref{alg:estim1} and, Algorithm~\ref{alg:estim3}, respectively. Results are reported in Table~\ref{tab:classif_mi}.
 \begin{table}
\centering
\footnotesize
\begin{tabular}{l|c|c|c|c|c|c|}
&
 RMDM &
  $\mathcal{W}$DA &
  \begin{tabular}[c]{@{}c@{}}$t\mathcal{W}$DA\\$\nu=10$\end{tabular} &
  \begin{tabular}[c]{@{}c@{}}$t\mathcal{W}$DA\\(kurt)\end{tabular} &
  \begin{tabular}[c]{@{}c@{}}$t\mathcal{W}$DA\\(1)\end{tabular} &
  \begin{tabular}[c]{@{}c@{}}$t\mathcal{W}$DA\\(2)\end{tabular} 
  \\ \hline
 \begin{tabular}[c]{@{}c@{}}BNCI\\2014-001\end{tabular} 
 &\begin{tabular}[c]{@{}c@{}}29.28\\±4.38\end{tabular} 
 &\begin{tabular}[c]{@{}c@{}}28.19\\±5.82\end{tabular} 
 &\begin{tabular}[c]{@{}c@{}}31.75\\±6.71\end{tabular} 
 &\begin{tabular}[c]{@{}c@{}}31.41\\±5.42\end{tabular} 
 &\begin{tabular}[c]{@{}c@{}}\textbf{32.49}\\\textbf{±5.39}\end{tabular} 
 &\begin{tabular}[c]{@{}c@{}}28.83\\± 2.08\end{tabular} 
\\ 
\hline
\begin{tabular}[c]{@{}c@{}}BNCI\\2014-002\end{tabular} 
&\begin{tabular}[c]{@{}c@{}}52.91\\±3.06\end{tabular}
&\begin{tabular}[c]{@{}c@{}}50.15\\±0.31 \end{tabular} 
&\begin{tabular}[c]{@{}c@{}}54.38\\±4.6 \end{tabular}
&\begin{tabular}[c]{@{}c@{}}\textbf{56.98}\\\textbf{±7.82}\end{tabular} 
&\begin{tabular}[c]{@{}c@{}}54.54\\±4.49\end{tabular} 
&\begin{tabular}[c]{@{}c@{}}\textbf{55.58}\\\textbf{±3.81}\end{tabular} 
\\ \hline
\begin{tabular}[c]{@{}c@{}}BNCI\\2014-004\end{tabular}
&\begin{tabular}[c]{@{}c@{}}65.51\\±2.61\end{tabular}
&\begin{tabular}[c]{@{}c@{}}63.26\\±4.97\end{tabular} 
&\begin{tabular}[c]{@{}c@{}}63.89\\±4.68 \end{tabular}
&\begin{tabular}[c]{@{}c@{}}64.51\\±4.13\end{tabular} 
&\begin{tabular}[c]{@{}c@{}}65.49\\±2.74\end{tabular} 
&\begin{tabular}[c]{@{}c@{}}\textbf{67.11}\\\textbf{±2.99}\end{tabular} 
\\ \hline
\begin{tabular}[c]{@{}c@{}}BNCI\\2015-001\end{tabular} 
&\begin{tabular}[c]{@{}c@{}}56.3\\±4.03\end{tabular} 
&\begin{tabular}[c]{@{}c@{}}50.07\\±0.22\end{tabular} 
&\begin{tabular}[c]{@{}c@{}}55.73\\±2.59\end{tabular}
&\begin{tabular}[c]{@{}c@{}}56.85\\±2.96\end{tabular}
&\begin{tabular}[c]{@{}c@{}}\textbf{57.2}\\\textbf{±2.96}\end{tabular}
&\begin{tabular}[c]{@{}c@{}}56.59\\±2.54\end{tabular}
 \\ \hline
\begin{tabular}[c]{@{}c@{}}Weibo\\2014\end{tabular} 
&\begin{tabular}[c]{@{}c@{}}37.33\\±2.74\end{tabular} 
&\begin{tabular}[c]{@{}c@{}}35.06\\±1.97\end{tabular} 
&\begin{tabular}[c]{@{}c@{}}35.75\\±2.57\end{tabular}
&\begin{tabular}[c]{@{}c@{}}37.6\\±2.98\end{tabular}
&\begin{tabular}[c]{@{}c@{}}37.09\\±3.26\end{tabular}
&\begin{tabular}[c]{@{}c@{}}\textbf{39.56}\\ \textbf{±4.34}\end{tabular} 
\\ \hline
\begin{tabular}[c]{@{}c@{}}Zhou\\2016\end{tabular} 
&\begin{tabular}[c]{@{}c@{}}51.93\\±7.13\end{tabular} 
&\begin{tabular}[c]{@{}c@{}}37.26\\±4.21\end{tabular} 
&\begin{tabular}[c]{@{}c@{}}58.35\\±9.79\end{tabular}
&\begin{tabular}[c]{@{}c@{}}59.76\\±9.56\end{tabular}
&\begin{tabular}[c]{@{}c@{}}\textbf{62.08}\\\textbf{±10.41}\end{tabular}
&\begin{tabular}[c]{@{}c@{}}61.53\\±10.01\end{tabular}
\\ \hline
\end{tabular}
\vspace{0.1cm}
\caption{Means and standard deviations of testing balanced accuracies for the cross-subject classification over $10$ runs.}
\label{tab:classif_mi}
\end{table}

We can observe that the $\mathcal{W}DA$ always yields the worst performance. Simple sign tests confirm that each version of $t\mathcal{W}$DA outperforms significantly the state-of-the-art method. The gap of performance is particularly obvious for the Zhou2016 dataset. However, it is hard to decide which version of $t\mathcal{W}$DA with shape parameter estimation is the best on the considered datasets.
Notice that the estimation method of shape parameters impacts the score of the $t\mathcal{W}$DA classifier. While we mentioned above that using close shape parameters yields close covariance centers, we should keep in mind that the estimated shape parameter also intervenes in the decision rule of the classifier, which can explain the difference in performances in the different versions of $t\mathcal{W}$DA.
\section{Conclusion \& perspectives}
\label{sec:conclusion}
In this paper, we studied several properties of the covariance MLE where the parameters $\nu_0$ and the covariance matrix $\MAT\Sigma$ of the $t$- distribution of the observed samples are unknown. We studied the regularity of $\widehat{\MAT\Sigma}_{K,\nu}$ w.r.t to $\nu$. 
We developed data-driven estimation algorithms that yield strongly consistent estimators, $\widehat{\nu}_K$, for $\nu_0$
Therefore, the plug-in estimator $\widehat{\MAT\Sigma}_{K,\widehat{\nu}_K}$ is a strongly consistent estimator for the covariance matrix.
In the future, we plan to extend our results to the high-dimensional setting. We also believe that a simple adaptation of the presented assumptions and proofs can yield a similar study of the impact of parameters on the covariance MLE for other matrix-variate elliptical distributions, such as generalized Gaussian distributions.


\bibliographystyle{IEEEtran}
\bibliography{ref}




\newpage
\hfill
\newpage
\begin{strip}
\begin{center}
     \Large\bfseries
     Supplementary Materials for ``Impact of the shape parameter on the maximum likelihood estimator of the covariance matrix for the $t$- distributions"
 \end{center}
\end{strip}

\input{supplementary_arxiv}

\end{document}

%% file: new_figures/compare_dfs.tex
\pgfplotsset{every tick label/.append style={font=\tiny}}
\pgfplotsset{select coords between index/.style 2 args={
    x filter/.code={
        \ifnum\coordindex<#1\def\pgfmathresult{}\fi
        \ifnum\coordindex>#2\def\pgfmathresult{}\fi
    }
}}
\begin{tikzpicture}

\begin{axis}[
xmode=log,
    height  =4.5cm,
    width =5.5cm,
    at     ={(-6cm,0)},
    ylabel = {\footnotesize $\log(|\widehat{\nu}_K-{\nu_0}|/\nu_0)$},
    title = {\footnotesize$(n,p)=(1000,3)$},
]
    \addplot[color=myblue,opacity=0.2,line width=0.1pt, forget plot, name path=A] table [x=k,y expr=ln((1/10)* (\thisrow{kurtosis_median}+\thisrow{kurtosis_qmax})),col sep=comma] {./new_figures/compare_estims/dfEstim_n1000_p3_df10_MC_20_cond5_rmt=True.txt};
    \addplot[color=myblue,opacity=0.2,line width=0.1pt, forget plot, name path=B] table [x=k,y expr=ln((1/10)* (\thisrow{kurtosis_median}-\thisrow{kurtosis_qmin})),col sep=comma] {./new_figures/compare_estims/dfEstim_n1000_p3_df10_MC_20_cond5_rmt=True.txt};
    \addplot[color=myblue,opacity=0.2, forget plot] fill between[of=A and B];

    \addplot[color=myorange,opacity=0.2,line width=0.1pt, forget plot, name path=A] table [x=k,y expr=ln((1/10)* (\thisrow{pop_median}+\thisrow{pop_qmax})),col sep=comma] {./new_figures/compare_estims/dfEstim_n1000_p3_df10_MC_20_cond5_rmt=True.txt};
    
    \addplot[color=myorange,opacity=0.2,line width=0.1pt, forget plot, name path=B] table [x=k,y expr=ln((1/10)* (\thisrow{pop_median}-\thisrow{pop_qmin})),col sep=comma] {./new_figures/compare_estims/dfEstim_n1000_p3_df10_MC_20_cond5_rmt=True.txt};
    \addplot[color=myorange,opacity=0.2, forget plot] fill between[of=A and B];

    \addplot[color=B3,opacity=0.2,line width=0.1pt, forget plot, name path=A] table [x=k,y expr=ln((1/10)* (\thisrow{nopop_median}+\thisrow{nopop_qmax})),col sep=comma] {./new_figures/compare_estims/dfEstim_n1000_p3_df10_MC_20_cond5_rmt=True.txt};
    \addplot[color=B3,opacity=0.2,line width=0.1pt, forget plot, name path=B] table [x=k,y expr=ln((1/10)* (\thisrow{nopop_median}-\thisrow{nopop_qmin})),col sep=comma] {./new_figures/compare_estims/dfEstim_n1000_p3_df10_MC_20_cond5_rmt=True.txt};
    
    \addplot[color=B3,opacity=0.2, forget plot] fill between[of=A and B];

    

    \addplot[color=myblue,line width=0.9pt,mark=x,mark size=2pt] table [x=k,y expr=ln((1/10)* (\thisrow{kurtosis_median})),col sep=comma] {./new_figures/compare_estims/dfEstim_n1000_p3_df10_MC_20_cond5_rmt=True.txt};

\addplot[color=myorange,line width=0.9pt,mark=x,mark size=2pt] table [x=k,y expr=ln((1/10)* (\thisrow{pop_median})),col sep=comma] {./new_figures/compare_estims/dfEstim_n1000_p3_df10_MC_20_cond5_rmt=True.txt};

\addplot[color=B3,line width=0.9pt,mark=x,mark size=2pt] table [x=k,y expr=ln((1/10)* (\thisrow{nopop_median})),col sep=comma] {./new_figures/compare_estims/dfEstim_n1000_p3_df10_MC_20_cond5_rmt=True.txt};


\end{axis}

 \node[draw]  at  (-3cm,2.5cm)
     {\tiny $\nu_0=10$};

\begin{axis}[
xmode=log,
    height  =4.5cm,
    width =5.5cm,
    at     ={(-1.5cm,0)},
    title = {\footnotesize$(n,p)=(1000,20)$},
]
     \addplot[color=myblue,opacity=0.2,line width=0.1pt, forget plot, name path=A] table [x=k,y expr=ln((1/10)* (\thisrow{kurtosis_median}+\thisrow{kurtosis_qmax})),col sep=comma] {./new_figures/compare_estims/dfEstim_n1000_p20_df10_MC_20_cond14_rmt=True.txt};
    \addplot[color=myblue,opacity=0.2,line width=0.1pt, forget plot, name path=B] table [x=k,y expr=ln((1/10)* (\thisrow{kurtosis_median}-\thisrow{kurtosis_qmin})),col sep=comma] {./new_figures/compare_estims/dfEstim_n1000_p20_df10_MC_20_cond14_rmt=True.txt};
    \addplot[color=myblue,opacity=0.2, forget plot] fill between[of=A and B];

    \addplot[color=myorange,opacity=0.2,line width=0.1pt, forget plot, name path=A] table [x=k,y expr=ln((1/10)* (\thisrow{pop_median}+\thisrow{pop_qmax})),col sep=comma] {./new_figures/compare_estims/dfEstim_n1000_p20_df10_MC_20_cond14_rmt=True.txt};
    
    \addplot[color=myorange,opacity=0.2,line width=0.1pt, forget plot, name path=B] table [x=k,y expr=ln((1/10)* (\thisrow{pop_median}-\thisrow{pop_qmin})),col sep=comma] {./new_figures/compare_estims/dfEstim_n1000_p20_df10_MC_20_cond14_rmt=True.txt};
    \addplot[color=myorange,opacity=0.2, forget plot] fill between[of=A and B];

    \addplot[color=B3,opacity=0.2,line width=0.1pt, forget plot, name path=A] table [x=k,y expr=ln((1/10)* (\thisrow{nopop_median}+\thisrow{nopop_qmax})),col sep=comma] {./new_figures/compare_estims/dfEstim_n1000_p20_df10_MC_20_cond14_rmt=True.txt};
    \addplot[color=B3,opacity=0.2,line width=0.1pt, forget plot, name path=B] table [x=k,y expr=ln((1/10)* (\thisrow{nopop_median}-\thisrow{nopop_qmin})),col sep=comma] {./new_figures/compare_estims/dfEstim_n1000_p20_df10_MC_20_cond14_rmt=True.txt};
    
    \addplot[color=B3,opacity=0.2, forget plot] fill between[of=A and B];

    

    \addplot[color=myblue,line width=0.9pt,mark=x,mark size=2pt] table [x=k,y expr=ln((1/10)* (\thisrow{kurtosis_median})),col sep=comma] {./new_figures/compare_estims/dfEstim_n1000_p20_df10_MC_20_cond14_rmt=True.txt};

\addplot[color=myorange,line width=0.9pt,mark=x,mark size=2pt] table [x=k,y expr=ln((1/10)* (\thisrow{pop_median})),col sep=comma] {./new_figures/compare_estims/dfEstim_n1000_p20_df10_MC_20_cond14_rmt=True.txt};

\addplot[color=B3,line width=0.9pt,mark=x,mark size=2pt] table [x=k,y expr=ln((1/10)* (\thisrow{nopop_median})),col sep=comma] {./new_figures/compare_estims/dfEstim_n1000_p20_df10_MC_20_cond14_rmt=True.txt};

\end{axis}

 \node[draw]  at  (1.5cm,2.5cm)
     {\tiny $\nu_0=10$};
\begin{axis}[
xmode=log,
    height  =4.5cm,
    width =5.5cm,
    at     ={(3cm,0)},
    title = {\footnotesize$(n,p)=(5,20)$},
]
     \addplot[color=myblue,opacity=0.2,line width=0.1pt, forget plot, name path=A] table [x=k,y expr=ln((1/10)* (\thisrow{kurtosis_median}+\thisrow{kurtosis_qmax})),col sep=comma] {./new_figures/compare_estims/dfEstim_n5_p20_df10_MC_20_cond14_rmt=True.txt};
    \addplot[color=myblue,opacity=0.2,line width=0.1pt, forget plot, name path=B] table [x=k,y expr=ln((1/10)* (\thisrow{kurtosis_median}-\thisrow{kurtosis_qmin})),col sep=comma] {./new_figures/compare_estims/dfEstim_n5_p20_df10_MC_20_cond14_rmt=True.txt};
    \addplot[color=myblue,opacity=0.2, forget plot] fill between[of=A and B];

    \addplot[color=myorange,opacity=0.2,line width=0.1pt, forget plot, name path=A] table [x=k,y expr=ln((1/10)* (\thisrow{pop_median}+\thisrow{pop_qmax})),col sep=comma] {./new_figures/compare_estims/dfEstim_n5_p20_df10_MC_20_cond14_rmt=True.txt};
    
    \addplot[color=myorange,opacity=0.2,line width=0.1pt, forget plot, name path=B] table [x=k,y expr=ln((1/10)* (\thisrow{pop_median}-\thisrow{pop_qmin})),col sep=comma] {./new_figures/compare_estims/dfEstim_n5_p20_df10_MC_20_cond14_rmt=True.txt};
    \addplot[color=myorange,opacity=0.2, forget plot] fill between[of=A and B];

    \addplot[color=B3,opacity=0.2,line width=0.1pt, forget plot, name path=A] table [x=k,y expr=ln((1/10)* (\thisrow{nopop_median}+\thisrow{nopop_qmax})),col sep=comma] {./new_figures/compare_estims/dfEstim_n5_p20_df10_MC_20_cond14_rmt=True.txt};
    \addplot[color=B3,opacity=0.2,line width=0.1pt, forget plot, name path=B] table [x=k,y expr=ln((1/10)* (\thisrow{nopop_median}-\thisrow{nopop_qmin})),col sep=comma] {./new_figures/compare_estims/dfEstim_n5_p20_df10_MC_20_cond14_rmt=True.txt};
    
    \addplot[color=B3,opacity=0.2, forget plot] fill between[of=A and B];

    

    \addplot[color=myblue,line width=0.9pt,mark=x,mark size=2pt] table [x=k,y expr=ln((1/10)* (\thisrow{kurtosis_median})),col sep=comma] {./new_figures/compare_estims/dfEstim_n5_p20_df10_MC_20_cond14_rmt=True.txt};

\addplot[color=myorange,line width=0.9pt,mark=x,mark size=2pt] table [x=k,y expr=ln((1/10)* (\thisrow{pop_median})),col sep=comma] {./new_figures/compare_estims/dfEstim_n5_p20_df10_MC_20_cond14_rmt=True.txt};

\addplot[color=B3,line width=0.9pt,mark=x,mark size=2pt] table [x=k,y expr=ln((1/10)* (\thisrow{nopop_median})),col sep=comma] {./new_figures/compare_estims/dfEstim_n5_p20_df10_MC_20_cond14_rmt=True.txt};

\end{axis}

 \node[draw]  at  (6cm,2.5cm)
     {\tiny $\nu_0=10$};


\begin{axis}[
xmode=log,
    height  =4.5cm,
    width =5.5cm,
    at     ={(-6cm,-3.5cm)},
    xlabel = {\footnotesize $K$},
    ylabel = {\footnotesize $\log(|\widehat{\nu}_K-{\nu_0}|/\nu_0$}),
]
\addplot[color=myblue,opacity=0.2,line width=0.1pt, forget plot, name path=A] table [x=k,y expr=ln((1/100)* (\thisrow{kurtosis_median}+\thisrow{kurtosis_qmax})),col sep=comma] {./new_figures/compare_estims/dfEstim_n1000_p3_df100_MC_20_cond5_rmt=True.txt};
    \addplot[color=myblue,opacity=0.2,line width=0.1pt, forget plot, name path=B] table [x=k,y expr=ln((1/100)* (\thisrow{kurtosis_median}-\thisrow{kurtosis_qmin})),col sep=comma] {./new_figures/compare_estims/dfEstim_n1000_p3_df100_MC_20_cond5_rmt=True.txt};
    \addplot[color=myblue,opacity=0.2, forget plot] fill between[of=A and B];

    \addplot[color=myorange,opacity=0.2,line width=0.1pt, forget plot, name path=A] table [x=k,y expr=ln((1/100)* (\thisrow{pop_median}+\thisrow{pop_qmax})),col sep=comma] {./new_figures/compare_estims/dfEstim_n1000_p3_df100_MC_20_cond5_rmt=True.txt};
    
    \addplot[color=myorange,opacity=0.2,line width=0.1pt, forget plot, name path=B] table [x=k,y expr=ln((1/100)* (\thisrow{pop_median}-\thisrow{pop_qmin})),col sep=comma] {./new_figures/compare_estims/dfEstim_n1000_p3_df100_MC_20_cond5_rmt=True.txt};
    \addplot[color=myorange,opacity=0.2, forget plot] fill between[of=A and B];

    \addplot[color=B3,opacity=0.2,line width=0.1pt, forget plot, name path=A] table [x=k,y expr=ln((1/100)* (\thisrow{nopop_median}+\thisrow{nopop_qmax})),col sep=comma] {./new_figures/compare_estims/dfEstim_n1000_p3_df100_MC_20_cond5_rmt=True.txt};
    \addplot[color=B3,opacity=0.2,line width=0.1pt, forget plot, name path=B] table [x=k,y expr=ln((1/100)* (\thisrow{nopop_median}-\thisrow{nopop_qmin})),col sep=comma] {./new_figures/compare_estims/dfEstim_n1000_p3_df100_MC_20_cond5_rmt=True.txt};
    
    \addplot[color=B3,opacity=0.2, forget plot] fill between[of=A and B];

    

    \addplot[color=myblue,line width=0.9pt,mark=x,mark size=2pt] table [x=k,y expr=ln((1/100)* (\thisrow{kurtosis_median})),col sep=comma] {./new_figures/compare_estims/dfEstim_n1000_p3_df100_MC_20_cond5_rmt=True.txt};

\addplot[color=myorange,line width=0.9pt,mark=x,mark size=2pt] table [x=k,y expr=ln((1/100)* (\thisrow{pop_median})),col sep=comma] {./new_figures/compare_estims/dfEstim_n1000_p3_df100_MC_20_cond5_rmt=True.txt};

\addplot[color=B3,line width=0.9pt,mark=x,mark size=2pt] table [x=k,y expr=ln((1/100)* (\thisrow{nopop_median})),col sep=comma] {./new_figures/compare_estims/dfEstim_n1000_p3_df100_MC_20_cond5_rmt=True.txt};


\end{axis}

  \node[draw] at (1.5cm,-1cm)
      {\tiny $\nu_0=100$};

\begin{axis}[
xmode=log,
    height  =4.5cm,
    width =5.5cm,
    at     ={(-1.5cm,-3.5cm)},
    xlabel = {\footnotesize $K$},
   legend style={
    at={(2.5,1.4)},
     font=\scriptsize,
                     anchor=north,
                    legend columns=1},
]
    \addplot[color=myblue,opacity=0.2,line width=0.1pt, forget plot, name path=A] table [x=k,y expr=ln((1/100)* (\thisrow{kurtosis_median}+\thisrow{kurtosis_qmax})),col sep=comma] {./new_figures/compare_estims/dfEstim_n1000_p20_df100_MC_20_cond14_rmt=True.txt};
    \addplot[color=myblue,opacity=0.2,line width=0.1pt, forget plot, name path=B] table [x=k,y expr=ln((1/100)* (\thisrow{kurtosis_median}-\thisrow{kurtosis_qmin})),col sep=comma] {./new_figures/compare_estims/dfEstim_n1000_p20_df100_MC_20_cond14_rmt=True.txt};
    \addplot[color=myblue,opacity=0.2, forget plot] fill between[of=A and B];

    \addplot[color=myorange,opacity=0.2,line width=0.1pt, forget plot, name path=A] table [x=k,y expr=ln((1/100)* (\thisrow{pop_median}+\thisrow{pop_qmax})),col sep=comma] {./new_figures/compare_estims/dfEstim_n1000_p20_df100_MC_20_cond14_rmt=True.txt};
    
    \addplot[color=myorange,opacity=0.2,line width=0.1pt, forget plot, name path=B] table [x=k,y expr=ln((1/100)* (\thisrow{pop_median}-\thisrow{pop_qmin})),col sep=comma] {./new_figures/compare_estims/dfEstim_n1000_p20_df100_MC_20_cond14_rmt=True.txt};
    \addplot[color=myorange,opacity=0.2, forget plot] fill between[of=A and B];

    \addplot[color=B3,opacity=0.2,line width=0.1pt, forget plot, name path=A] table [x=k,y expr=ln((1/100)* (\thisrow{nopop_median}+\thisrow{nopop_qmax})),col sep=comma] {./new_figures/compare_estims/dfEstim_n1000_p20_df100_MC_20_cond14_rmt=True.txt};
    \addplot[color=B3,opacity=0.2,line width=0.1pt, forget plot, name path=B] table [x=k,y expr=ln((1/100)* (\thisrow{nopop_median}-\thisrow{nopop_qmin})),col sep=comma] {./new_figures/compare_estims/dfEstim_n1000_p20_df100_MC_20_cond14_rmt=True.txt};
    
    \addplot[color=B3,opacity=0.2, forget plot] fill between[of=A and B];

    

    \addplot[color=myblue,line width=0.9pt,mark=x,mark size=2pt] table [x=k,y expr=ln((1/100)* (\thisrow{kurtosis_median})),col sep=comma] {./new_figures/compare_estims/dfEstim_n1000_p20_df100_MC_20_cond14_rmt=True.txt};
    \addlegendentry{$\widehat{\nu}_K^{\textup{kurtosis}}$};

\addplot[color=myorange,line width=0.9pt,mark=x,mark size=2pt] table [x=k,y expr=ln((1/100)* (\thisrow{pop_median})),col sep=comma] {./new_figures/compare_estims/dfEstim_n1000_p20_df100_MC_20_cond14_rmt=True.txt};
\addlegendentry{$\widehat{\nu}_K^{(2)}$};

\addplot[color=B3,line width=0.9pt,mark=x,mark size=2pt] table [x=k,y expr=ln((1/100)* (\thisrow{nopop_median})),col sep=comma] {./new_figures/compare_estims/dfEstim_n1000_p20_df100_MC_20_cond14_rmt=True.txt};
\addlegendentry{$\widehat{\nu}_K^{(1)}$};

\end{axis}

 \node[draw]  at  (-3cm,-1cm)
     {\tiny $\nu_0=100$};

 %
 \begin{axis}[
xmode=log,
    height  =4.5cm,
    width =5.5cm,
    at     ={(3cm,-3.5cm)},
    xlabel = {\footnotesize $K$},
]
    \addplot[color=myblue,opacity=0.2,line width=0.1pt, forget plot, name path=A] table [x=k,y expr=ln((1/100)* (\thisrow{kurtosis_median}+\thisrow{kurtosis_qmax})),col sep=comma] {./new_figures/compare_estims/dfEstim_n5_p20_df100_MC_20_cond14_rmt=True.txt};
    \addplot[color=myblue,opacity=0.2,line width=0.1pt, forget plot, name path=B] table [x=k,y expr=ln((1/100)* (\thisrow{kurtosis_median}-\thisrow{kurtosis_qmin})),col sep=comma] {./new_figures/compare_estims/dfEstim_n5_p20_df100_MC_20_cond14_rmt=True.txt};
    \addplot[color=myblue,opacity=0.2, forget plot] fill between[of=A and B];

    \addplot[color=myorange,opacity=0.2,line width=0.1pt, forget plot, name path=A] table [x=k,y expr=ln((1/100)* (\thisrow{pop_median}+\thisrow{pop_qmax})),col sep=comma] {./new_figures/compare_estims/dfEstim_n5_p20_df100_MC_20_cond14_rmt=True.txt};
    
    \addplot[color=myorange,opacity=0.2,line width=0.1pt, forget plot, name path=B] table [x=k,y expr=ln((1/100)* (\thisrow{pop_median}-\thisrow{pop_qmin})),col sep=comma] {./new_figures/compare_estims/dfEstim_n5_p20_df100_MC_20_cond14_rmt=True.txt};
    \addplot[color=myorange,opacity=0.2, forget plot] fill between[of=A and B];

    \addplot[color=B3,opacity=0.2,line width=0.1pt, forget plot, name path=A] table [x=k,y expr=ln((1/100)* (\thisrow{nopop_median}+\thisrow{nopop_qmax})),col sep=comma] {./new_figures/compare_estims/dfEstim_n5_p20_df100_MC_20_cond14_rmt=True.txt};
    \addplot[color=B3,opacity=0.2,line width=0.1pt, forget plot, name path=B] table [x=k,y expr=ln((1/100)* (\thisrow{nopop_median}-\thisrow{nopop_qmin})),col sep=comma] {./new_figures/compare_estims/dfEstim_n5_p20_df100_MC_20_cond14_rmt=True.txt};
    
    \addplot[color=B3,opacity=0.2, forget plot] fill between[of=A and B];

    

    \addplot[color=myblue,line width=0.9pt,mark=x,mark size=2pt] table [x=k,y expr=ln((1/100)* (\thisrow{kurtosis_median})),col sep=comma] {./new_figures/compare_estims/dfEstim_n5_p20_df100_MC_20_cond14_rmt=True.txt};

\addplot[color=myorange,line width=0.9pt,mark=x,mark size=2pt] table [x=k,y expr=ln((1/100)* (\thisrow{pop_median})),col sep=comma] {./new_figures/compare_estims/dfEstim_n5_p20_df100_MC_20_cond14_rmt=True.txt};

\addplot[color=B3,line width=0.9pt,mark=x,mark size=2pt] table [x=k,y expr=ln((1/100)* (\thisrow{nopop_median})),col sep=comma] {./new_figures/compare_estims/dfEstim_n5_p20_df100_MC_20_cond14_rmt=True.txt};

\end{axis}

 \node[draw]  at  (6cm,-1cm)
     {\tiny $\nu_0=100$};

\end{tikzpicture}

%% file: new_figures/perf_vs_df.tex
\pgfplotsset{every tick label/.append style={font=\tiny}}
\pgfplotsset{select coords between index/.style 2 args={
    x filter/.code={
        \ifnum\coordindex<#1\def\pgfmathresult{}\fi
        \ifnum\coordindex>#2\def\pgfmathresult{}\fi
    }
}}
\begin{tikzpicture}[scale=0.9]

\begin{axis}[
xmode=log,
    height  =4.5cm,
    width =5.5cm,
    at     ={(-6cm,0)},
    %
    xtickten={0,1,...,5},
    ylabel = {\footnotesize $E[\delta_{\nu_0}^2(\widehat{\MAT\Sigma}_{\nu},\MAT\Sigma)]$ (dB)},
     minor xtick={10},
     grid=minor,
    %
    title = {\footnotesize$(n,p)=(1000,3)$},
]
\addplot[color=myorange,opacity=0.2,line width=0.1pt, forget plot, name path=A] table [x=df,y expr=20*log10(\thisrow{error_mean}+\thisrow{error_std}),col sep=comma,select coords between index={0}{16}] {./new_figures/perf/perf_n=1000_p=3_cond=5_K=1000_df=10_MC=100.txt};

\addplot[color=myorange,opacity=0.2,line width=0.1pt, forget plot, name path=B] table [x=df,y expr=20*log10(\thisrow{error_mean}-\thisrow{error_std}),col sep=comma,select coords between index={0}{16}] {./new_figures/perf/perf_n=1000_p=3_cond=5_K=1000_df=10_MC=100.txt};

\addplot[color=myorange,opacity=0.2, forget plot] fill between[of=A and B];

\addplot[color=myorange,line width=0.9pt,mark=x,mark size=1pt] table [x=df,y expr=20*log10(\thisrow{error_mean}),col sep=comma,select coords between index={0}{16}] {./new_figures/perf/perf_n=1000_p=3_cond=5_K=1000_df=10_MC=100.txt};

 
\addplot[color=myblue,mark=*,mark size=2pt,error bars/.cd, y explicit,y dir=both] table [x expr =3*\thisrow{df},y expr =20*log10(\thisrow{error_mean}),y error expr=10*log10(\thisrow{error_mean}+\thisrow{error_std})-10*log10(\thisrow{error_mean}-\thisrow{error_std}),col sep=comma,select coords between index={17}{17}]
{./new_figures/perf/perf_n=1000_p=3_cond=5_K=1000_df=10_MC=100.txt};



\end{axis}

 \node[draw]  at  (-5.2cm,2.5cm)
     {\tiny $\nu_0=10$};

\begin{axis}[
xmode=log,
    height  =4.5cm,
    width =5.5cm,
     at     ={(-1.5cm,0)},
    %
     xtickten={0,1,...,5},
     minor xtick={10},
     grid=minor,
    %
    title = {\footnotesize$(n,p)=(1000,20)$},
]
\addplot[color=myorange,opacity=0.2,line width=0.1pt, forget plot, name path=A] table [x=df,y expr=20*log10(\thisrow{error_mean}+\thisrow{error_std}),col sep=comma,select coords between index={0}{16}] {./new_figures/perf/perf_n=1000_p=20_cond=14_K=1000_df=10_MC=100.txt};

\addplot[color=myorange,opacity=0.2,line width=0.1pt, forget plot, name path=B] table [x=df,y expr=20*log10(\thisrow{error_mean}-\thisrow{error_std}),col sep=comma,select coords between index={0}{16}] {./new_figures/perf/perf_n=1000_p=20_cond=14_K=1000_df=10_MC=100.txt};

\addplot[color=myorange,opacity=0.2, forget plot] fill between[of=A and B];

\addplot[color=myorange,line width=0.9pt,mark=x,mark size=1pt] table [x=df,y expr=20*log10(\thisrow{error_mean}),col sep=comma,select coords between index={0}{16}] {./new_figures/perf/perf_n=1000_p=20_cond=14_K=1000_df=10_MC=100.txt};



\addplot[color=myblue,mark=*,mark size=2pt,error bars/.cd, y explicit,y dir=both] table [x expr =3*\thisrow{df},y expr =20*log10(\thisrow{error_mean}),y error expr=10*log10(\thisrow{error_mean}+\thisrow{error_std})-10*log10(\thisrow{error_mean}-\thisrow{error_std}),col sep=comma,select coords between index={17}{17}]
{./new_figures/perf/perf_n=1000_p=20_cond=14_K=1000_df=10_MC=100.txt};



\end{axis}
  
 \node[draw]  at  (-0.7cm,2.5cm)
     {\tiny $\nu_0=10$};

\begin{axis}[
xmode=log,
    height  =4.5cm,
    width =5.5cm,
     at     ={(3cm,0)},
    %
     xtickten={0,1,...,5},
     minor xtick={10},
     grid=minor,
    %
    title = {\footnotesize$(n,p)=(5,20)$},
]
\addplot[color=myorange,opacity=0.2,line width=0.1pt, forget plot, name path=A] table [x=df,y expr=20*log10(\thisrow{error_mean}+\thisrow{error_std}),col sep=comma,select coords between index={0}{22}] {./new_figures/perf/perf_n=5_p=20_cond=14_K=10000_df=10_MC=100.txt};

\addplot[color=myorange,opacity=0.2,line width=0.1pt, forget plot, name path=B] table [x=df,y expr=20*log10(\thisrow{error_mean}-\thisrow{error_std}),col sep=comma,select coords between index={0}{22}] {./new_figures/perf/perf_n=5_p=20_cond=14_K=10000_df=10_MC=100.txt};

\addplot[color=myorange,opacity=0.2, forget plot] fill between[of=A and B];

\addplot[color=myorange,line width=0.9pt,mark=x,mark size=1pt] table [x=df,y expr=20*log10(\thisrow{error_mean}),col sep=comma,select coords between index={0}{22}] {./new_figures/perf/perf_n=5_p=20_cond=14_K=10000_df=10_MC=100.txt};



\addplot[color=myblue,mark=*,mark size=2pt,error bars/.cd, y explicit,y dir=both] table [x expr =3*\thisrow{df},y expr =20*log10(\thisrow{error_mean}),y error expr=10*log10(\thisrow{error_mean}+\thisrow{error_std})-10*log10(\thisrow{error_mean}-\thisrow{error_std}),col sep=comma,select coords between index={23}{23}]
{./new_figures/perf/perf_n=5_p=20_cond=14_K=10000_df=10_MC=100.txt};



\end{axis}
  
 \node[draw]  at  (3.8cm,2.5cm)
     {\tiny $\nu_0=10$};


\begin{axis}[
xmode=log,
    height  =4.5cm,
    width =5.5cm,
   at     ={(-6cm,-3.5cm)},
    xlabel = {\footnotesize $\nu$},
      xtickten={0,1,...,5},
    ylabel = {\footnotesize $E[\delta_{\nu_0}^2(\widehat{\MAT\Sigma}_{\nu},\MAT\Sigma)]$ (dB)},
     minor xtick={100},
     grid=minor,
    %
]

\addplot[color=myorange,opacity=0.2,line width=0.1pt, forget plot, name path=A] table [x=df,y expr=20*log10(\thisrow{error_mean}+\thisrow{error_std}),col sep=comma,select coords between index={0}{15}] {./new_figures/perf/perf_n=1000_p=3_cond=5_K=1000_df=100_MC=100.txt};

\addplot[color=myorange,opacity=0.2,line width=0.1pt, forget plot, name path=B] table [x=df,y expr=20*log10(\thisrow{error_mean}-\thisrow{error_std}),col sep=comma,select coords between index={0}{15}] {./new_figures/perf/perf_n=1000_p=3_cond=5_K=1000_df=100_MC=100.txt};

\addplot[color=myorange,opacity=0.2, forget plot] fill between[of=A and B];

\addplot[color=myorange,line width=0.9pt,mark=x,mark size=1pt] table [x=df,y expr=20*log10(\thisrow{error_mean}),col sep=comma,select coords between index={0}{15}] {./new_figures/perf/perf_n=1000_p=3_cond=5_K=1000_df=100_MC=100.txt};


\addplot[color=myblue,mark=*,mark size=2pt,error bars/.cd, y explicit,y dir=both] table [x expr =3*\thisrow{df},y expr =20*log10(\thisrow{error_mean}),y error expr=10*log10(\thisrow{error_mean}+\thisrow{error_std})-10*log10(\thisrow{error_mean}-\thisrow{error_std}),col sep=comma,select coords between index={16}{16}]
{./new_figures/perf/perf_n=1000_p=3_cond=5_K=1000_df=100_MC=100.txt};


\end{axis}

  \node[draw] at (-0.7cm,-1cm)
      {\tiny $\nu_0=100$};

\begin{axis}[
xmode=log,
    height  =4.5cm,
    width =5.5cm,
    at     ={(-1.5cm,-3.5cm)},
xlabel = {\footnotesize $\nu$},
     xtickten={0,1,...,5},
     minor xtick={100},
     grid=minor,
    %
    legend style={
    at={(2.85,1.4)},
     font=\scriptsize,
                     anchor=north,
                    legend columns=1},
]
\addplot[color=myorange,opacity=0.2,line width=0.1pt, forget plot, name path=A] table [x=df,y expr=20*log10(\thisrow{error_mean}+\thisrow{error_std}),col sep=comma,select coords between index={0}{15}] {./new_figures/perf/perf_n=1000_p=20_cond=14_K=1000_df=100_MC=100.txt};

\addplot[color=myorange,opacity=0.2,line width=0.1pt, forget plot, name path=B] table [x=df,y expr=20*log10(\thisrow{error_mean}-\thisrow{error_std}),col sep=comma,select coords between index={0}{15}] {./new_figures/perf/perf_n=1000_p=20_cond=14_K=1000_df=100_MC=100.txt};

\addplot[color=myorange,opacity=0.2, forget plot] fill between[of=A and B];

\addplot[color=myorange,line width=0.9pt,mark=x,mark size=1pt] table [x=df,y expr=20*log10(\thisrow{error_mean}),col sep=comma,select coords between index={0}{15}] {./new_figures/perf/perf_n=1000_p=20_cond=14_K=1000_df=100_MC=100.txt};
\addlegendentry{MLE}


\addplot[color=myblue,mark=*,mark size=2pt,error bars/.cd, y explicit,y dir=both] table [x expr =3*\thisrow{df},y expr =20*log10(\thisrow{error_mean}),y error expr=10*log10(\thisrow{error_mean}+\thisrow{error_std})-10*log10(\thisrow{error_mean}-\thisrow{error_std}),col sep=comma,select coords between index={16}{16}]
{./new_figures/perf/perf_n=1000_p=20_cond=14_K=1000_df=100_MC=100.txt};
\addlegendentry{Wishart}


\end{axis}
   \node[draw] at (-5.2cm,-1cm)
      {\tiny $\nu_0=100$};
 
     
\begin{axis}[
xmode=log,
    height  =4.5cm,
    width =5.5cm,
    at     ={(3cm,-3.5cm)},
xlabel = {\footnotesize $\nu$},
     xtickten={0,1,...,5},
     minor xtick={100},
     grid=minor,
    %
]
\addplot[color=myorange,opacity=0.2,line width=0.1pt, forget plot, name path=A] table [x=df,y expr=20*log10(\thisrow{error_mean}+\thisrow{error_std}),col sep=comma,select coords between index={0}{18}] {./new_figures/perf/perf_n=5_p=20_cond=14_K=10000_df=100_MC=100.txt};

\addplot[color=myorange,opacity=0.2,line width=0.1pt, forget plot, name path=B] table [x=df,y expr=20*log10(\thisrow{error_mean}-\thisrow{error_std}),col sep=comma,select coords between index={0}{18}] {./new_figures/perf/perf_n=5_p=20_cond=14_K=10000_df=100_MC=100.txt};

\addplot[color=myorange,opacity=0.2, forget plot] fill between[of=A and B];

\addplot[color=myorange,line width=0.9pt,mark=x,mark size=1pt] table [x=df,y expr=20*log10(\thisrow{error_mean}),col sep=comma,select coords between index={0}{18}] {./new_figures/perf/perf_n=5_p=20_cond=14_K=10000_df=100_MC=100.txt};



\addplot[color=myblue,mark=*,mark size=2pt,error bars/.cd, y explicit,y dir=both] table [x expr =3*\thisrow{df},y expr =20*log10(\thisrow{error_mean}),y error expr=10*log10(\thisrow{error_mean}+\thisrow{error_std})-10*log10(\thisrow{error_mean}-\thisrow{error_std}),col sep=comma,select coords between index={19}{19}]
{./new_figures/perf/perf_n=5_p=20_cond=14_K=10000_df=100_MC=100.txt};



\end{axis}
   \node[draw] at (3.8cm,-1cm)
      {\tiny $\nu_0=100$};

\end{tikzpicture}

%% file: supplementary_arxiv.tex



%

\section*{Notations} We recall the following notations:
\begin{itemize}
    \item $\{\MAT X_k\}_{k=1}^K$ IID samples drawn from $t_{p\times n}(\MAT 0,\MAT\Sigma,\nu_0)$. 
    \item $\MAT S_k=\MAT X_k\MAT X_k^\top$.
    \item $u(\nu,t) = \frac{\nu+np}{\nu+t}\qquad;\qquad \Psi(\nu,t) = t \ u(\nu,t)$.
    \item $F(\nu,\MAT W) = \frac{1}{nK}\sum_{k=1}^K u(\nu,\tr(\MAT W^{-1}\MAT S_k))\MAT S_k$.
\end{itemize}
In addition, we denote $(\MAT E_{ij})_{1\leq i,j\leq p}$ the canonical basis of $\mathbb{R}^{p\times p}$ and for $\VEC z\in \mathbb{R}^p$, $\diag(\VEC z)$ the diagonal matrix whose diagonal is $\VEC z$.

\begin{proof}[\textbf{Proof of Lemma~\ref{lem:bound_inv_bis}}]
Let $a = \frac{\nu_\textup{min}+2np}{2(\nu_\textup{min}+np)}$. Then, $\forall \nu \geq \nu_\textup{min},\quad \Psi(\nu, 2np)a >np$. Using Lemma~\ref{lem:bound_proba}, there exists $b$ such that $\forall \|\VEC z\|_2=1,\quad P(\|\MAT X_1^\top \VEC z\|_2^2>b)\geq a$. Notice that $b$ does not depend on $\nu$. We  introduce $B = \frac{2np}{b}$, which does not depends neither on $\nu$ nor on $K$. So, 
\begin{equation}
    \forall \nu\geq \nu_\textup{min},\ \forall \|\VEC z\|_2=1, \ \Psi(\nu,bB)P(\|\MAT X_1^\top \VEC z\|_2^2>b) >np.
    \label{eq:contradict}
\end{equation}
    Now, we suppose absurdly that there exists $\nu^*$ and $K$ such that $\|\widehat{\MAT\Sigma}^{-1}_{K,\nu^*}\|>B$. 
We denote $\lambda^*_{K}$ the smallest eigenvalue of $\widehat{\MAT\Sigma}_{K,\nu^*}$ and $\VEC z^*_{K}$ a corresponding eigenvector of norm $1$. Thus, $\|\widehat{\MAT\Sigma}_{K,\nu^*}^{-1}\| = \frac{1}{\lambda^*_{K}}$. Moreover, $\widehat{\MAT\Sigma}_{K,\nu^*}^{-1}-\frac{1}{\lambda^*_K}\VEC z^*_K {\VEC z^*_K}^\top \succeq 0$ as its eigenvalues are $0$ and the inverses of the eigenvalues of $\widehat{\MAT \Sigma}_{K,\nu^*}$ except $\lambda^*_K$. As a consequence, for each $k$, we have $\tr(\widehat{\MAT\Sigma}_{K,\nu^*}^{-1}\MAT S_k)  \geq \frac{1}{\lambda^*_K} {\VEC z^*_K}^\top \MAT S_k \VEC z^*_K \geq B {\VEC z^*_K}^\top \MAT S_k \VEC z^*_K$. As $\Psi(\nu^*,\cdot)$ is non-decreasing, we have $\Psi(\nu^*,\tr(\widehat{\MAT\Sigma}_{K,\nu^*}^{-1}\MAT S_k))  \geq \Psi\left(\nu^*,B {\VEC z^*_K}^\top \MAT S_k \VEC z^*_K\right)$.\\
From the fixed-point equation \eqref{eq:fixedtheta}, we have $$n\MAT I_p= \frac{1}{K} \sum_{k=1}^K u(\nu^*,\tr(\widehat{\MAT\Sigma}_{K,\nu^*}^{-1}\MAT S_k))\widehat{\MAT\Sigma}_{K,\nu^*}^{-1}\MAT S_k.$$ By applying the trace operator, we get $np = \frac{1}{K} \sum_{k=1}^K\Psi\big(\nu^*,\tr(\widehat{\MAT\Sigma}_{K,\nu^*}^{-1}\MAT S_k)\big) \geq \frac{1}{K} \sum_{k=1}^K \Psi\big(\nu^*,B{\VEC z^*_K}^\top \MAT S_k \VEC z^*_K\big)$.
Furthermore, the application of the expectation yields:
\begin{equation}
\begin{split}
    np  &\geq E\left[\Psi\left(\nu^*,B {\VEC z^*_K}^\top \MAT S_1 \VEC z^*_K\right)\right]\\
    &\geq E\left[\Psi\left(\nu^*,B{\VEC z^*_K}^\top \MAT S_1 \VEC z^*_K\right) \mathbbm{1}({z^*_K}^\top \MAT S_1 \VEC z^*_K >b)\right]\\
    &\stackrel{(i)}{\geq} \Psi(\nu^*,Bb) P\left({\VEC z^*_K}^\top \MAT S_1 \VEC z^*_K >b\right) \\
    &= \Psi(\nu^*,Bb) P\left(\|\MAT X_1^\top  \VEC z^*_K \|_2^2>b\right),
\end{split}
\label{eq:bound_inv2}
\end{equation}
where the inequality (i) is the result of the fact that $\Psi(\nu^*,\cdot)$ is non-decreasing. The inequality \eqref{eq:bound_inv2} contradicts \eqref{eq:contradict}. 
This is enough to conclude.
\end{proof}

\begin{proof}[\textbf{Proof of Lemma~\ref{lem:continuity1}}]
From Equation \eqref{eq:fixedtheta}, we have $\forall \VEC z\in \mathbb{R}^p$, $\forall \nu \in [\nu_\textup{min},+\infty[$,
    $\frac{1}{r} \VEC z^\top F(\nu,r\MAT I_p)\VEC z = \frac{1}{nK}\sum_{k=1}^K\Psi\left(\nu,\frac{\tr(\MAT S_k)}{r}\right) \frac{\VEC z^\top \MAT S_k \VEC z}{\tr(\MAT S_k)}$. 
Since $\Psi(\nu,\cdot)$ is non-decreasing and $0 \leq \VEC z^\top \MAT S_k \VEC z\leq \tr(\MAT S_k)$, $ \underset{\nu \geq \nu_\textup{min}}{\sup}\underset{\|\VEC z\|_2=1}{\sup}\frac{1}{r} \VEC z^\top F(\nu,r\MAT I_p)\VEC z \leq \frac{1}{n}\ \underset{\nu\geq \nu_\textup{min}}{\sup}\Psi\Bigg(\nu,\frac{\underset{k \in [\![1,K]\!]}{\max}\tr(\MAT S_k)}{r}\Bigg).$
 As $\underset{\nu\geq \nu_\textup{min}}{\sup}\Psi(\nu,0)=0$, then $\underset{t\to 0^+}{\lim}\underset{\nu\geq \nu_\textup{min}}{\sup}\Psi(\nu,t)=0$.
 This leads to $\underset{r\to+\infty}{\lim} \ \underset{\nu\geq \nu_\textup{min}}{\sup}\Psi\left(\nu,\frac{\underset{k \in [\![1,K]\!]}{\max}\tr(\MAT S_k)}{r}\right)=0$. 
Therefore, we conclude that
$\underset{r\to+\infty}{\lim}\underset{\nu\geq \nu_\textup{min}}{\sup}\ \underset{\|\VEC z\|_2=1}{\sup}\frac{1}{r} \VEC z^\top F(\nu,r\MAT I_p)\VEC z =0 .$
Consequently, $\exists r_1>0$ (that does not depend on $\nu)$ such that $\forall r\geq r_1$, $\forall \nu\geq \nu_\textup{min}$, $\underset{\|\VEC z\|_2=1}{\sup}\VEC z^\top F(\nu,r\MAT I_p)\VEC z \leq r$. In particular, $\forall \nu\geq \nu_\textup{min}$, $ F(\nu,r_1\MAT I_p)\preceq r_1\MAT I_p.$ \\
We consider, for each $\nu\geq \nu_\textup{min}$, the sequence $(\MAT W_{\ell})_{\ell\in \mathbb{N}}$ such that $\MAT W_0= r_1 \MAT I_p$ and ${\MAT W}_{\ell+1} = F(\nu,{\MAT W}_{\ell})$. In Lemma 1 of \cite{spl}, we have already proved that ${\MAT W}_{\ell} \underset{\ell\to+\infty}{\longrightarrow} \widehat{\MAT\Sigma}_{K,\nu}$ and ${\MAT W}_{\ell+1} \preceq {\MAT W}_{\ell}$. Thus, $\|\widehat{\MAT\Sigma}_{K,\nu}\| \leq \|\MAT W_0\| = r_1$. This is enough to conclude
\end{proof}

\begin{proof}[\textbf{Proof of Proposition~\ref{prop:deriv1}}]
     Let $\Phi_K(\nu,\MAT W)= n\MAT W-\frac{1}{K} \sum_{k=1}^K u(\nu,\tr(\MAT W^{-1}\MAT S_k))\MAT S_k$. Since $\widehat{\MAT\Sigma}_{K,\nu}$ is the solution of Equation \eqref{eq:fixedtheta}, it
   verifies
   \begin{equation}
       \Phi_K(\nu,\rho_K(\nu))= \MAT 0,\quad \forall \nu.
   \end{equation}
 First, we compute the Jacobians of $\Phi_K$ with respect to $\MAT W$ and $\nu$. We recall that $\vvec(\D_{\MAT W} \Phi_K(\nu,\MAT W)[\MAT H])= \frac{\partial \Phi_K}{\partial \MAT W}(\nu,\MAT W) \vvec(\MAT H)$ where the differential is upon the function $\MAT W \mapsto \Phi_K(\nu,\MAT W)$. We have:
 \begin{multline}
     \D_{\MAT W} \Phi_K(\nu,\MAT W)[\MAT H] = n\MAT H \\
     +\frac{1}{K}\sum_{k=1}^K\frac{\partial u}{\partial t}(\nu,\tr(\MAT W^{-1}\MAT S_k))\tr(\MAT W^{-1}\MAT H \MAT W^{-1}\MAT S_k).
 \end{multline}
 Thus, by identification and vectorization, one gets:
 \begin{multline}
     \frac{\partial \Phi_K}{\partial \MAT W}(\nu,\MAT W) = n\MAT I_{p^2} + \frac{1}{K}\sum_{k=1}^K\frac{\partial u}{\partial t}(\nu,\tr(\MAT W^{-1}\MAT S_k))\\
     \vvec(\MAT S_k)\vvec(\MAT W^{-1}\MAT S_k\MAT W^{-1})^\top\\
     =n(\MAT W\otimes \MAT W)^{1/2} A_K(\MAT W) (\MAT W\otimes \MAT W)^{-1/2},
 \end{multline}
 \begin{multline}
     \text{where} \quad A_K(\MAT W)= \MAT I_{p^2}+ \frac{1}{nK} \sum_{k=1}^K \frac{\partial u}{\partial t}(\nu,\tr(\MAT W^{-1}\MAT S_k))\\ 
     \vvec(\MAT W^{\nicefrac{-1}{2}}\MAT S_k\MAT W^{\nicefrac{-1}{2}})\vvec(\MAT W^{\nicefrac{-1}{2}}\MAT S_k\MAT W^{\nicefrac{-1}{2}})^\top.
 \end{multline}
 Let us prove that $ \frac{\partial \Phi_K}{\partial \MAT W}(\nu,\rho_K(\nu)))$ is non-singular. Let $\VEC z \in \mathbb{R}^{p^2}$ different from $\VEC 0$ and let $\MAT Z \in \mathbb{R}^{p\times p}$ such that $\vvec(\MAT Z)=\VEC z$.  Notice that $ \VEC z^\top A_K(\rho_K(\nu))\VEC z =  \VEC z^\top \VEC z +\frac{1}{nK} \sum_{k=1}^K \frac{\partial u}{\partial t}(\nu,\tr(\widehat{\MAT\Sigma}_{K,\nu}^{-1}\MAT S_k))\left(\vvec(\widehat{\MAT\Sigma}_{K,\nu}^{\nicefrac{-1}{2}}\MAT S_k\widehat{\MAT\Sigma}_{K,\nu}^{\nicefrac{-1}{2}})^\top\VEC z\right)^2=\tr(\MAT Z\MAT Z^\top)+
          \frac{1}{nK} \sum_{k=1}^K\frac{\partial u}{\partial t}(\nu,\tr(\widehat{\MAT\Sigma}_{K,\nu}^{-1}\MAT S_k))z_k^2,$ where $z_k:=\tr(\widehat{\MAT\Sigma}_{K,\nu}^{\nicefrac{-1}{2}}\MAT S_k\widehat{\MAT\Sigma}_{K,\nu}^{\nicefrac{-1}{2}}\MAT Z)$.
 Using the fact that $\tr(\MAT A\MAT Z)^2\leq \tr(\MAT A)\tr(\MAT A \MAT Z\MAT Z^\top)$ for any $\MAT A\in \mathcal{S}_p^{++}$, we have $z_k^2\leq \tr(\widehat{\MAT\Sigma}_{K,\nu}^{-1}\MAT S_k)\tr(\widehat{\MAT\Sigma}_{K,\nu}^{\nicefrac{-1}{2}}\MAT S_k\widehat{\MAT\Sigma}_{K,\nu}^{\nicefrac{-1}{2}}\MAT Z\MAT Z^\top)$. Moreover, $\frac{\partial u}{\partial t}\leq 0$. Therefore,
 \begin{multline}
     \sum_{k=1}^K\frac{\partial u}{\partial t}(\nu, \tr(\widehat{\MAT\Sigma}_{K,\nu}^{-1}\MAT S_k))z_k^2 
     \geq \sum_{k=1}^K\frac{\partial u}{\partial t}(\nu,  \tr(\widehat{\MAT\Sigma}_{K,\nu}^{-1}\MAT S_k))\\
\times \tr(\widehat{\MAT\Sigma}_{K,\nu}^{-1}\MAT S_k)\tr(\widehat{\MAT\Sigma}_{K,\nu}^{\nicefrac{-1}{2}}\MAT S_k\widehat{\MAT\Sigma}_{K,\nu}^{\nicefrac{-1}{2}}\MAT Z\MAT Z^\top).
     \label{eq:contre1}
 \end{multline}
On the other hand, we deduce from Equation~\eqref{eq:fixedtheta} that 
 \begin{multline}
 \label{eq:contre2}
     \tr(\MAT Z \MAT Z^\top) \\
     =  \frac{1}{nK} \sum_{k=1}^K u(\nu,\tr(\widehat{\MAT\Sigma}_{K,\nu}^{-1}\MAT S_k))\tr(\widehat{\MAT\Sigma}_{K,\nu}^{\nicefrac{-1}{2}}\MAT S_k\widehat{\MAT\Sigma}_{K,\nu}^{\nicefrac{-1}{2}}\MAT Z \MAT Z^\top).
 \end{multline}
 From Equations \eqref{eq:contre1} and \eqref{eq:contre2}, we conclude that
 \begin{equation*}
 \begin{split}
     &\VEC z^\top A_K(\rho_K(\nu))\VEC z \geq  \frac{1}{nK} 
     \sum_{k=1}^K \Bigg[u(\nu,\tr(\widehat{\MAT\Sigma}_{K,\nu}^{-1}\MAT S_k))\\ 
     &+ \frac{\partial u}{\partial t}(\nu, \tr(\widehat{\MAT\Sigma}_{K,\nu}^{-1}\MAT S_k))\tr(\widehat{\MAT\Sigma}_{K,\nu}^{-1}\MAT S_k)\Bigg] \tr(\widehat{\MAT\Sigma}_{K,\nu}^{\nicefrac{-1}{2}}\MAT S_k\widehat{\MAT\Sigma}_{K,\nu}^{\nicefrac{-1}{2}}\MAT Z \MAT Z^\top).
 \end{split}
 \end{equation*}
Recall that $u(\nu,t)+ t \frac{\partial u}{\partial t}(\nu,t) = \frac{(\nu+np)\nu}{(\nu+t)^2}> 0$. From Assumption \ref{ass:a}, there exits at least one $k$ such that $\tr(\widehat{\MAT\Sigma}_{K,\nu}^{\nicefrac{-1}{2}}\MAT S_k\widehat{\MAT\Sigma}_{K,\nu}^{\nicefrac{-1}{2}}\MAT Z \MAT Z^\top)>0$. 
 Then, we get $\VEC z^\top A_K(\rho_K(\nu))\VEC z>0$. Thus, $A_K(\rho_K(\nu)) \in \mathcal{S}_p^{++}$, in particular, it is non-singular. Hence, $ \frac{\partial \Phi_K}{\partial \MAT W}(\nu,\rho_K(\nu))$ is non-singular.\\
 The other derivative is simply given by
     $\frac{\partial \Phi_K}{\partial \nu}(\nu,\MAT W) = \frac{1}{K} \sum_{k=1}^K \frac{\partial u}{\partial \nu}(\nu, \tr(\MAT W^{-1}\MAT S_k)) \MAT S_k$.
  Therefore, the Implicit Function
Theorem \cite[Theorem 1B.1]{dontchev2009implicit} yields:
        $\vvec(\rho_K'(\nu)) 
        =- \left[\frac{\partial \Phi_K}{\partial \MAT W}(\nu,\rho_K(\nu))\right]^{-1}\vvec\left(\frac{\partial \Phi_K}{\partial \nu}(\nu,\rho_K(\nu))\right)$.
This concludes the proof.
\end{proof}


\begin{proof}[\textbf{Proof of Proposition~\ref{prop:limit_ew}}]
    The proof is very close to the proof of the consistency of the center MLE computed with the true parameter, $\widehat{\MAT\Sigma}_{K,\nu_0}$, as established in \cite{ayadi2024ellipticalw}. 
Similarly to its demonstration, the almost sure convergence of $\widehat{\MAT\Sigma}_{K,\nu}$ relies on the function 
\begin{equation}
    \phi:(\MAT S,\MAT W)\in \mathcal{S}_p^+\times \mathcal{S}_p^{++} = n \MAT W - u(\nu,\tr(\MAT W^{-1}\MAT S))\MAT S.
    \label{eq:def_phi}
\end{equation}
As $\sum_{k=1}^K \phi(\MAT S_k,\widehat{\MAT\Sigma}_{K,\nu})=\MAT 0$ for each $K$, we can use \cite[Theorem 2]{huber1967behavior}, which requires conditions \textit{(B-1)}, \textit{(B-2')} and \textit{(B-3)} of \cite{huber1967behavior} along with the existence of a compact wherein $\widehat{\MAT\Sigma}_{K,\nu}$ stays almost surely in this compact for large $K$ (which stems directly from Lemmas \ref{lem:bound_norm} and \ref{lem:bound_inv_bis}).\\
The continuity of $\phi$ guarantees \underline{\textit{(B-1)} of \cite{huber1967behavior}}.\\
\underline{For \textit{(B-2')} of \cite{huber1967behavior}}, we must prove that for a given $\MAT W \in \mathcal{S}_p^{++}$:
\begin{equation}
    \underset{\delta\to 0}{\lim}E[T(\MAT S,\MAT W,\delta)]=0 .
    \label{eq:lim_expec}
\end{equation}
where 
\begin{equation}\label{eq:def_t}T(\MAT S,\MAT W,\delta):=\underset{\|\MAT W-{\MAT Z}\| <\delta}{\sup} \|\phi(\MAT S,\MAT W)-\phi(\MAT S,{\MAT Z})\|,\quad \delta>0.
\end{equation}
To demonstrate it, let $\delta\leq \frac{1}{2\|\MAT W^{-1}\|}$. For $\MAT Z \in \mathcal{S}_p^{++}$ such that $\|\MAT Z -\MAT W\|\leq \delta$, we notice that
   $ \|\phi(\MAT S,\MAT Z)-\phi(\MAT S,\MAT W)\|\leq n\delta + 
    |u(\tr(\MAT Z^{-1}\MAT S))-u(\tr(\MAT W^{-1}\MAT S))| \ \|\MAT S\|$. 
Furthermore, using the Cauchy-Schwartz inequality, we get:
\begin{equation}
\begin{split}
    | \tr(\MAT W^{-1}\MAT S)-\tr(\MAT Z^{-1}\MAT S)|
    &\leq  \|\MAT W^{-1}- \MAT Z^{-1}\| \|\MAT S\|,
    \end{split}
    \label{eq:b2_0}
\end{equation}
Besides, 
we can show for $\delta \leq \frac{1}{3\|\MAT W^{-1}\|}$ that
\begin{equation}
\label{eq:b2_1}
    \| \MAT W^{-1} -\MAT Z^{-1}\| \leq 2\|\MAT Z^{-1}\|^2\delta.
\end{equation}
Consequently, from Equation \eqref{eq:b2_0},
    $|\tr(\MAT W^{-1}\MAT S)-\tr(\MAT Z^{-1}\MAT S)| \leq 2\|\MAT W^{-1}\|^2  \|\MAT S\|\ \delta$.\\
Let $\epsilon >0$. Since $t\mapsto u(\nu,t)$ is continuous at $\tr(\MAT W^{-1}\MAT S)$, then $\exists \eta >0$ such that $\forall t>0$, $|\tr(\MAT W^{-1}\MAT S)-t|<\eta$ implies $|u(\nu,\tr(\MAT W^{-1}\MAT S))-u(\nu,t)|\leq \frac{\epsilon}{\|\MAT S\|}$. In particular, when $\delta \leq \delta_{\MAT S} :=\min\left(\frac{1}{2\|\MAT W^{-1}\|}, \frac{\eta}{2\|\MAT W^{-1}\|^2  \|\MAT S\|}\right),$
we have $|\tr(\MAT W^{-1}\MAT S)-\tr(\MAT Z^{-1}\MAT S)| \leq \eta$, and thus, 
\begin{equation}
    |u(\nu,\tr(\MAT W^{-1}\MAT S))-u(\nu,\tr(\MAT Z^{-1}\MAT S))| \|\MAT S\| \leq \epsilon. 
    \label{eq:ineq_u}
\end{equation}
Consequently,
\begin{equation}
    T(\MAT S,\MAT W,\delta) \leq n\delta +\epsilon,\quad \forall \delta \leq \delta_{\MAT S}.
    \label{eq:b2-3}
\end{equation}
Let $T_N(\MAT S,\MAT W,\delta) = T(\MAT S,\MAT W,\delta) \mathbbm{1}(\|\MAT S\| \leq N)$. The sequence $(T_N(\MAT S,\MAT W,\delta))_N$ is non-decreasing. Moreover, since $\mathbbm{1}(\|\MAT S\|\leq N) \overset{\textup{a.s.}}{\longrightarrow} 1$ when $N \to +\infty$, we have $T_N(\MAT S,\MAT W,\delta) \overset{\textup{a.s.}}{\longrightarrow} T(\MAT S,\MAT W,\delta)$ when $N\to +\infty$. The theorem of monotone convergence ensures that 
   $\underset{N \to +\infty}{\lim} E[T(\MAT S,\MAT W,\delta) \mathbbm{1}(\|\MAT S\| \leq N)] = E[T(\MAT S,\MAT W\delta) ]$. 
Thus, $\exists N_0$ such that 
$ E[T(\MAT S,\MAT W,\delta) ] \leq E[T(\MAT S,\MAT W,\delta) \mathbbm{1}(\|\MAT S\| \leq N_0)]+\epsilon,\quad \delta >0$.
In particular, this holds for $\delta < \delta_0 :=\min(\frac{1}{2\|\MAT W^{-1}\|}, \frac{h}{2N_0\|\MAT W^{-1}\|^2})$. 
Notice that whenever $\|\MAT S\|\leq N_0$, we have $\delta_{\MAT S}\geq \delta_0$. From \eqref{eq:b2-3}, we get $\forall \delta \leq \delta_0$, 
    $E[T(\MAT S,\MAT W,\delta) \mathbbm{1}(\|\MAT S\| \leq N_0)] \leq n\delta +\epsilon$.
Ultimately, one can write
\begin{equation}
    E[T(\MAT S,\MAT W,\delta) ] \leq n\delta +2\epsilon,\quad \forall\delta \leq \delta_0.
    \label{eq:expec_bound}
\end{equation}
This enables $\underset{\delta \to 0}{\lim} E[T(\MAT S,\MAT W,\delta) ] =0$, and so, \textit{(B-2')} of \cite{huber1967behavior} is fulfilled.\\
\underline{To verify \textit{(B-3)} of \cite{huber1967behavior}}, we first demonstrate that for $\MAT X\sim t_{p\times n}(\MAT 0,\MAT\Sigma,\nu_0)$ and $\MAT S=\MAT X\MAT X^\top$, $E[\phi(\MAT S,\MAT W)]$ is finite for any $\MAT W \in \mathcal{S}_p^{++}$, and second, establish the existence of a unique $\MAT\Sigma_\nu \in \mathcal{S}_p^{++}$ such that for $E[\phi(\MAT S,\MAT\Sigma_\nu)]=\MAT 0$. To do so, let $\lambda : \MAT W\mapsto E[\phi(\MAT S,\MAT W)] $.\\
Using the stochastic representation $\MAT S =\mathcal{Q}_0\MAT\Sigma^{1/2}\MAT U \MAT U^\top \MAT\Sigma^{1/2}$, we can write 
$\lambda(\MAT W) = n \MAT W 
    -  (\nu+np)\MAT\Sigma^{1/2}E\left[\frac{\mathcal{Q}_0}{\nu+\mathcal{Q}_0 t_{\MAT W}}\MAT U\MAT U^\top\right] \MAT\Sigma^{1/2}$, where $t_{\MAT W}= \tr(\MAT U \MAT U ^\top\MAT\Sigma^{1/2}\MAT W^{-1} \MAT\Sigma^{1/2})$.  Since $\frac{1}{\tr(\MAT \Sigma^{-1} \MAT W)}\leq t_{\MAT W}\leq \tr(\MAT \Sigma \MAT W^{-1})$ and $E[\MAT U \MAT U^\top]= \frac{1}{p}\MAT I_p$, then, $\frac{1}{p\tr(\MAT\Sigma\MAT W^{-1})}E\left[\frac{\mathcal{Q}_0}{\mathcal{Q}_0+\nu/\tr(\MAT\Sigma\MAT W^{-1})}\right] \MAT I_p\preceq E\left[\frac{\mathcal{Q}_0}{\nu+\mathcal{Q}_0 t_{\MAT W}}\MAT U\MAT U^\top\right]\preceq \frac{\tr(\MAT\Sigma^{-1}\MAT W)}p\MAT I_p $. As $\frac{\mathcal{Q}_0}{np}\sim \mathcal{F}(np,\nu_0)$, we have for  any $a>0$  $E\left[\frac{\mathcal{Q}_0}{\mathcal{Q}_0+a}\right]<+\infty$. Therefore, $\lambda(\MAT W)$ is finite.\\
For the second point, one gets $\forall \mu>0$, $\lambda(\mu\MAT\Sigma)= n\mu\Big(1- \frac{1}{np} E\left[\Psi\left(\nu,\frac{\mathcal{Q}_0}{\mu}\right) \right] \Big)\MAT\Sigma$. 
Let $s_\nu(\mu)= 1- \frac{1}{np}E\left[\Psi\left(\nu,\frac{\mathcal{Q}_0}{\mu}\right) \right] $.
Since $\Psi(\nu,\cdot)$ is continuous, $s_\nu$ is continuous. 
Moreover, $\lim_{0^{+}} s_\nu= - \frac{\nu}{np}<0$ and $\lim_{+\infty} s_\nu=1$.
 As $\lim_{0^{+}} s_\nu <0<1$, then 
 there exists $g(\nu)$ such that $s_\nu(g(\nu))=0$. 
We introduce $\MAT\Sigma_\nu = g(\nu) \MAT\Sigma$. We have $\lambda(\MAT\Sigma_\nu)=0$.\\ 
To prove the uniqueness of this zero, let $ \Omega(\MAT Y) =  \frac{1}{n}E\big[\mathcal{Q}_0u(\nu,\mathcal{Q}_0\tr(\MAT U\MAT U^\top\MAT Y^{-1} )) \MAT U\MAT U^\top\big]$. Let us demonstrate that $\forall \MAT Y \in \mathcal{S}_p^{++} \setminus \{g(\nu) \MAT I_p\}$, $\Omega(\MAT Y) \neq \MAT Y$. Let $y_1\geq \cdots\geq y_p$ the eigenvalues of $\MAT Y$ and $z_1\geq \cdots \geq z_p$ the eigenvalues of $\Omega(\MAT Y)$. It is sufficient to find $i \in [\![1,p]\!]$ such that $y_i \neq z_i$. In the case where $y_p < g(\nu)$: since $\MAT Y \succeq y_p \MAT I_p$ , then $\tr(\MAT Y^{-1} \MAT U\MAT U^\top) \leq \frac{\tr(\MAT U\MAT U^\top)}{y_p} = \frac{1}{y_p}$. Since $u(\nu,\cdot)$ is non-increasing, $u(\nu,\mathcal{Q}_0\tr(\MAT Y^{-1}\MAT V))\geq u(\nu,\mathcal{Q}/y_p) = \frac{y_p}{\mathcal{Q}_0} \Psi(\nu,\mathcal{Q}_0/y_p)$. Therefore, $\Omega(\MAT Y) \succeq \frac{y_p}{n}E\big[\Psi(\nu,\mathcal{Q}_0/y_p ) \MAT U\MAT U^\top\big] = \frac{y_p}{np}E\left[\Psi(\nu,\mathcal{Q}_0/y_p ) \right] \MAT I_p$. As $y_p< g(\nu)$ and $\Psi(\nu,\cdot)$ is strictly increasing, $E\left[\Psi(\nu,\mathcal{Q}_0/y_p ) \right]> E\left[\Psi(\nu,\mathcal{Q}_0/g(\nu) ) \right]= np$. Thus, $\Omega(\MAT Y) \succ y_p \MAT I_p$. In particular, $z_p>y_p$. Now, in the case $y_p\geq g(\nu)$, this implies that $y_1 > g(\nu)$ (because $\MAT Y \neq g(\nu) \MAT I_p)$. Similarly to the previous case, it is possible to show that $z_1<y_1$. Finally, both cases enable us to conclude that $\forall Y \in \mathcal{S}_p^{++}\setminus \{g(\nu)\MAT I_p\} $, $\Omega(\MAT Y)\neq \MAT Y$, or equivalently, $\forall \MAT W \in \mathcal{S}_p^{++}\setminus\{\MAT\Sigma_\nu\}$, $\lambda(\MAT W)\neq \MAT 0$. 
This concludes the proof.
\end{proof}

\begin{proof}[\textbf{Proof of Corollary~\ref{cor:error}}]
    The almost sure convergence of $\delta_{\nu_0}^2(\widehat{\MAT\Sigma}_{K,\nu} ,\MAT\Sigma)$ stems directly from Proposition~\ref{prop:limit_ew} and the application of the continuous mapping theorem since $\MAT W\mapsto \delta_{\nu_0}^2(\MAT W,\MAT\Sigma)$ is continuous. The convergence in mean (Equation~\eqref{eq:asymptotic_error_bis}) is deduced thanks to Proposition~\ref{lem:bound_norm} and the dominated convergence theorem. In fact,
$\delta_{\nu_0}^2(\widehat{\MAT\Sigma}_{K,\nu},\MAT\Sigma)\leq n(\log|\widehat{\MAT\Sigma}_{K,\nu}|^2+\log|\MAT\Sigma|^2)$,
and $\underset{K \to +\infty}{\lim\sup} \log|\widehat{\MAT\Sigma}_{K,\nu}|^2\leq \max\left(\log(A_\nu)^2,\log(B_\nu)^2\right)$ with probability one where $A_\nu$ and $B_\nu$ are the constants derived in Lemmas \ref{lem:bound_norm} and \ref{lem:bound_inv_bis}, respectively.
\end{proof} 

\begin{proof}[\textbf{Proof of Lemma~\ref{lem:equicontinu}}]
    Let us consider the function: 
    $$\phi: (\MAT S,\nu,\MAT W)\mapsto n\MAT W - u(\nu,\tr(\MAT W^{-1} \MAT S))\MAT S,$$
    $$\Tilde{\phi}:(\MAT S,\nu,\MAT W)\mapsto (\nu-\Tilde{\nu},\phi(\MAT S,\nu,\MAT W))\qquad \text{and,}$$
    $$T:(\MAT S,\delta,\nu,\MAT W) \mapsto  \underset{|\nu-\nu'|+\|\MAT W -\MAT Z\|\leq \delta}{\sup} \|\phi(\MAT S, \nu,\MAT W)-\phi(\MAT S,\nu',\MAT Z)\|.$$
    As $\sum_{k=1}^K \Tilde{\phi}(\MAT S_k, \nu_K,\widehat{\MAT\Sigma}_{K,\nu_K})\underset{K\to\infty}{\longrightarrow}(0,\MAT0) $, we suggest to use again \cite[Theorem 2]{huber1967behavior} to prove the result. To do so, we verify the following requirements:
     \begin{itemize}
     \item first, $[\nu_\textup{min},+\infty[\times\mathcal{S}_p^{++}$ is locally compact with a countable base.
     \item second, the conditions \textit{(B-1)}, \textit{(B-2')} and \textit{(B-3)} of \cite{huber1967behavior} hold.
     \item third, there exists a compact $\mathcal{C}\subseteq [\nu_\textup{min},+\infty[\times \mathcal{S}_p^{++}$ such that for large $K$, the couple $(\nu_K,\widehat{\MAT\Sigma}_{K,\nu_K})$ stays in $\mathcal{C}$ almost surely.
 \end{itemize} 
 The first point is evident as each one of $\nu$ and $\mathcal{S}_p^{++}$ is locally compact with a countable base.\\ 
 For the second point, \textit{(B-1)} of \cite{huber1967behavior} results from the continuity of $\phi$. The condition \textit{(B-3)} of \cite{huber1967behavior} is already verified as established in the Proposition~\ref{prop:limit_ew}'s proof \emph{i.e.}, $\lambda(\nu,\MAT W):=E[\Tilde{\phi}(\MAT S,\nu,\MAT W)]$ is finite for any $(\nu,\MAT W)\in [\nu_\textup{min},+\infty[\times \mathcal{S}_p^{++}$ and is equal to $(0,\MAT 0)$ only and only if $(\nu,\MAT W) = (\widetilde{\nu},g({\widetilde{\nu}})\MAT\Sigma)$. Verifying the  condition \textit{(B-2')} of \cite{huber1967behavior} is equivalent to prove that $\underset{\delta \to 0}{\lim} E[T(\MAT S,\delta,\nu,\MAT W)]=0$ for any $(\nu,\MAT W)\in [\nu_\textup{min},+\infty[\times \mathcal{S}_p^{++}$. Thanks to the continuity of $u$, we follow the lines of the Proposition~\ref{prop:limit_ew}'s proof. More precisely, for $\epsilon>0$,  $\exists \eta >0$ such that $\forall (t,\nu')\in ]0,+\infty[\times \nu$ satisfying $|\nu-\nu'|+|\tr(\MAT W^{-1}\MAT S)-t|\leq \eta$ implies $|u(\nu,\tr(\MAT W^{-1}\MAT S))-u(\nu',t)|\leq \frac{\epsilon}{\|\MAT S\|}$. In particular, when $\delta \leq \delta_{\MAT S} :=\min(\frac{1}{2\|\MAT W^{-1}\|}, \frac{\eta}{1+2\|\MAT W^{-1}\|^2  \|\MAT S\|})$,
then, similarly to Equation~\eqref{eq:ineq_u}, we obtain $\forall|\nu-\nu'|+\|\MAT W-\MAT Z\|\leq \delta$:
 \begin{equation*}
    |u(\nu,\tr(\MAT W^{-1}\MAT S))-u(\nu',\tr(\MAT Z^{-1}\MAT S))| \|\MAT S\| \leq \epsilon.
\end{equation*}
The remaining part is exactly the same as in the proof of Proposition~\ref{prop:limit_ew}. \\
 For the third point, as $\nu_K\overset{\textup{a.s.}}{\underset{K\to+\infty}{\longrightarrow}}\widetilde{\nu}$, there exits $K_0\in \mathbb{N}$ and $\delta_0>0$ such that $\forall K \geq K_0$, $|\nu_K-\widetilde{\nu}|\leq \delta_0$ almost surely. 
 On the other hand,
 for each $K\geq K_0$, the function $\nu \mapsto \widehat{\MAT\Sigma}_{K,\nu}$ is continuous (consequence of Proposition~\ref{prop:deriv1}), then
 $\sup_{|\nu-\widetilde{\nu}|\leq \delta} \|\widehat{\MAT\Sigma}_{K,\nu}-\widehat{\MAT\Sigma}_{K,\widetilde{\nu}}\|\underset{\delta\to 0}{\longrightarrow}0$. 
 In particular, $\exists\delta_1>0$ such that  $\sup_{|\nu-\widetilde{\nu}|\leq \delta_1} \|\widehat{\MAT\Sigma}_{K,\nu}\| \leq 2\|\widehat{\MAT\Sigma}_{K,\widetilde{\nu}}\|$. 
 Similarly, $\exists\delta_2>0$ satisfying $\sup_{|\nu-\widetilde{\nu}|\leq \delta_2} \|\widehat{\MAT\Sigma}_{K,\nu}^{-1}\| \leq 2\|\widehat{\MAT\Sigma}_{K,\widetilde{\nu}}^{-1}\|$. 
 From Lemmas~\ref{lem:bound_norm} and \ref{lem:bound_inv_bis}, $\exists K_1\geq K_0$ and $\mathcal{C}_{\widetilde{\nu}}$ compact of $\mathcal{S}_p^{++}$ such that $\forall K \geq K_1$, $\widehat{\MAT\Sigma}_{K,\widetilde{\nu}} \in \mathcal{C}_{\widetilde{\nu}}$ almost surely. 
 Therefore, by denoting $\delta=\min(\delta_0,\delta_1,\delta_2)$, there exists $\mathcal{C}_2$ a compact of $\mathcal{S}_p^{++}$, we have for $K\geq K_1$, $\forall {|\nu-\widetilde{\nu}|\leq \delta_2} $, $\widehat{\MAT\Sigma}_{K,\nu} \in \mathcal{C}_2$ almost surely. 
 In particular,for $K \geq K_1$, $\widehat{\MAT\Sigma}_{K,\nu_K} \in \mathcal{C}_2$ almost surely. We introduce $\mathcal{C}_1=\{\nu\in \nu| |\nu-\widetilde{\nu}|\leq \delta\}$, which is compact\footnote{if $\mathcal{E}$
 is a locally compact normed space, then every closed ball of $\mathcal{E}$ is compact.}. 
 Hence, for sufficiently large $K$, $(\nu_K,\widehat{\MAT\Sigma}_{K,\nu_K}) \in \mathcal{C}_1\times \mathcal{C}_2$. This shows the third point.\\
 Finally, \cite[Theorem 2]{huber1967behavior} enables us to conclude that $(\nu_K,\widehat{\MAT\Sigma}_{K,\nu_K}) \overset{\textup{a.s.}}{\underset{K\to \infty}{\longrightarrow}}(\widetilde{\nu},g({\widetilde{\nu}})\MAT\Sigma)$.
\end{proof}

\begin{proof}[\textbf{Proof of Proposition~\ref{prop:normal_}}]
    The proof follows exactly the lines of the proof of the asymptotic normality of $\widehat{\MAT\Sigma}_{K,\nu_0}$, the center MLE computed with the true parameter $\nu_0$, established in \cite{ayadi2024ellipticalw}. For the self-containment of this paper, we provide all the details in what follows. This makes the proof quite long.\\
    We use the corollary of \cite[Theorem 3]{huber1967behavior} and we follow the lines of the proof provided in \cite{maronna1976robust}. As in the proof of Proposition~\ref{prop:limit_ew}, we use $\phi(\MAT S,\MAT W)$ defined by \eqref{eq:def_phi} and $T(\MAT S,\MAT W ,\delta)$ defined by \eqref{eq:def_t}.
For $\MAT X\sim t_{p\times n}(\MAT 0,\MAT\Sigma,\nu_0$ and $\MAT S= \MAT X\MAT X^\top$, we denote $\lambda(\MAT W) = E[\phi(\MAT S,\MAT W)]$. We have already proved in the proof of Proposition~\ref{prop:limit_ew} that $\lambda(\MAT W)<+\infty$ and $\lambda(g(\nu)\MAT\Sigma)=0$.
To apply \cite[Theorem 3]{huber1967behavior}, we need to verify the following hypothesis:
    \begin{enumerate}
        \item $\exists a>0,b>0$ and $\delta_1>0$ such that for $\forall \MAT W\in \mathcal{S}_p^{++}$ and $\forall \delta>0$ verifying $\|\MAT W-\MAT\Sigma\|+\delta\leq \delta_1$, we have :
        \begin{equation*}
                 E[T(\MAT S,\MAT W,\delta)]\leq a\delta,\quad \mbox{and,}\quad
                  E[T(\MAT S,\MAT W,\delta)^2]\leq b\delta.
        \end{equation*}
        \item The Jacobian matrix of $\lambda$ at $g(\nu) \MAT\Sigma$, denoted as $\lambda'(g(\nu)\MAT\Sigma) \in \mathbb{R}^{p^2\times p^2}$, is non singular\footnote{ We recall that the Jacobian matrix of $\lambda$ at $\MAT\Sigma$ is given by: $\vvec(D\lambda(\MAT\Sigma)[\MAT H])=\lambda'(\MAT\Sigma)\vvec(\MAT H)$.}.
    \end{enumerate} 
    Thus, $\sqrt{K}\vvec\left(\widehat{\MAT\Sigma}_{K,\nu}-g(\nu)\MAT\Sigma\right) \overset{(d)}{\underset{K\to \infty}{\longrightarrow}} \mathcal{N}_{p^2}(\VEC 0, \MAT \Delta_\nu)$ where 
    $$\MAT\Delta_\nu = \lambda'(g(\nu)\MAT\Sigma)^{-1}\var[\psi(\MAT S,g(\nu)\MAT\Sigma)]\lambda'(g(\nu)\MAT\Sigma)^{-\top}.$$

    For the first point, given $0\leq \frac{\partial\Psi}{\partial t}(\nu,t)\leq 1+\frac{np}{\nu}$, one can write thanks to the Mean Value theorem:
    $|u(\nu,\tr(\MAT W^{-1}\MAT S)) - u(\nu,\tr(\MAT Z^{-1}\MAT S))|$
    $\leq$  $  \frac{ (1 + \frac{np}{\nu})+ u(\nu,\tr(\MAT Z^{-1}\MAT S))}{\tr(\MAT Z^{-1}\MAT S)}  |\tr(\MAT Z^{-1}\MAT S) - \tr(\MAT W^{-1}\MAT S)|$.\\
Using $\|\MAT A\| \leq \tr(\MAT A)\leq p\|\MAT A\|$ for $\MAT A \in \mathcal{S}_p^+$, we obtain $\tr(\MAT Z^{-1}\MAT S)\geq \frac{\tr(\MAT S)}{\tr(\MAT Z)} \geq \frac{\|\MAT S\|}{p\|\MAT W\|} \geq \frac{\|\MAT S\|}{p(\|\MAT W\| + \delta)}$ when $\|\MAT W-\MAT Z\|\leq \delta$.\\
Finally, 
using \eqref{eq:b2_0} and \eqref{eq:b2_1}, we deduce that $\forall \MAT W \in \mathcal{S}_p^{++}$, $\forall \delta \leq \frac{1}{2\|\MAT W^{-1}\|}$:
    $T(\MAT S,\MAT W,\delta)\leq a_{\MAT S,\MAT W}\delta$,
with $ a_{\MAT S,\MAT W} =n+2p\left(1+\frac{np}{\nu}+u(\nu,\tr(\MAT W^{-1}\MAT S))\right)(\|\MAT W\|+\delta)\|\MAT W^{-1}\|^2\|\MAT S\|$.
We denote $a_{\MAT W} =E[a_{\MAT S,\MAT W}]$ and $b_{\MAT W} = \frac{1}{2\|\MAT W^{-1}\|}E[a_{\MAT S,\MAT W}^2]$. We point out that $a_{\MAT W}$ and $b_{\MAT W}$ are finite. This stems from the fact that $E[u(\nu,\tr(\MAT W^{-1}\MAT S))^2\|S\|^2)]$ is finite. In fact, $E[u(\nu,\tr(\MAT W^{-1}\MAT S))^2\|S\|^2)]\leq$ $ E[u(\nu,\tr(\MAT W^{-1}\MAT S))^2\tr(\MAT S)^2)$ $\leq $ $\tr(\MAT W)^{2} E[\Psi(\nu,\tr(\MAT W^{-1}\MAT S))^2]$ $\leq (\nu+np)^2$.  \\
Thus, $\forall \MAT W \in \mathcal{S}_p^{++}$, $\forall \delta < \frac{1}{2\|\MAT W^{-1}\|}$:
\begin{equation*}
E[T(\MAT S,\MAT W,\delta)]\leq a_{\MAT W}\delta,\quad\mbox{and}\quad E[T(\MAT S,\MAT W,\delta)^2]\leq b_{\MAT W}\delta.
\end{equation*}
There exists $\delta_1>0$ such that $\mathcal{C}_{\delta_1}:=\{(\MAT W,\delta)| \ \|\MAT W-\MAT\Sigma\|+\delta\leq \delta_1\} $ is included in $\{(\MAT W,\delta)| \ \delta\leq \frac{1}{2\|\MAT W^{-1}\|} \}$. It is obvious that $\mathcal{C}_{\delta_1}$ is compact. Moreover, $\MAT W \mapsto a_{\MAT W}$ and $\MAT W \mapsto b_{\MAT W}$ are continuous on the compact $\Pi(\mathcal{C}_{\delta_1})$ with \footnote{The projection $\Pi$ is continuous and we know that the image of a compact by a continuous function is compact} $\Pi: (\MAT W,\delta)\mapsto \MAT W$. Thus, $\exists a,b>0$ such that $a_{\MAT W}\leq a$ and $b_{\MAT W}\leq b$ for any $\MAT W \in \Pi(\mathcal{C}_{\delta_1})$. Finally, we obtain for $(\MAT W,\delta)\in \mathcal{C}_{\delta_1}$:
\begin{equation*}
     E[T(\MAT S,\MAT W,\delta)]\leq a\delta\quad \mbox{ and,}\qquad
          E[T(\MAT S,\MAT W,\delta)^2]\leq b\delta. 
\end{equation*}
For the second requirement, we start by computing the directional derivative of $\phi(\MAT S,\cdot)$ at $\MAT W \in \mathcal{S}_p^{++}$ in the direction of $\MAT H \in \mathcal{S}_p$:
        $D\phi(\MAT S,\MAT W)[\MAT H] = n\MAT H  
        +\frac{\partial u}{\partial t}(\nu,\tr(\MAT W^{-1}\MAT S))\tr(\MAT W^{-1}\MAT S\MAT W^{-1}\MAT H)\MAT S$.
Using the stochastic representation $\MAT S=\MAT X\MAT X^\top$, we have:
      \begin{equation}
      \begin{split}
       E[D\phi&(\MAT S,g(\nu)\MAT \Sigma)[\MAT H]] = n \MAT H 
       \\
       &+\zeta \MAT\Sigma^{1/2}E[\tr(\MAT \Sigma^{-1/2}\MAT H\MAT \Sigma^{-1/2}\MAT U\MAT U^\top)\MAT  U\MAT U^\top]\MAT\Sigma^{1/2}. 
       \label{eq:derivative}
       \end{split}
   \end{equation}
   where $\zeta=E\left[\left(\frac{\mathcal{Q}_0}{g(\nu)}\right)^2\frac{\partial u}{\partial t}\left(\nu,\frac{\mathcal{Q}_0}{g(\nu)}\right)\right]$. 
   Notice that for any $\MAT A \in \mathbb{R}^{p\times p}$, $\vvec(E[\tr(\MAT A \MAT U\MAT U^\top)\MAT U\MAT U^\top]) $  $=E[\tr(\MAT A \MAT U\MAT U^\top)\vvec(\MAT U\MAT U^\top)]$
           $=$ $E[\vvec(\MAT U\MAT U^\top)\vvec(\MAT U\MAT U^\top)^\top]\vvec(\MAT A^\top)$
          $ =$ $ \frac{1}{np(np+2)} 
           \left(n (\MAT I_{p^2}+\MAT K_{pp})\vvec(\MAT A^\top)+n^2 \tr(\MAT A)\vvec(\MAT I_p)\right)$,
   where we used the expression of the second moment of Normalized Wishart derived in \cite{ayadi2024elliptical}. 
   We have applied this for $\MAT A=\MAT\Sigma^{-1/2}\MAT H\MAT\Sigma^{-1/2}$ in Equation \eqref{eq:derivative}. Therefore, using $\vvec(\MAT D \MAT B \MAT C ) =(\MAT C^\top \otimes \MAT D)\vvec(\MAT B)$,
         \begin{multline}
       \vvec(E[D\phi(\MAT S,g(\nu)\MAT \Sigma)[\MAT H]])
       = n \vvec(\MAT H) +\frac{\zeta}{np(np+2)}\\
      \left[n (\MAT I_{p^2}+\MAT K_{pp})\right.
      \left. +n^2 \vvec(\MAT \Sigma)\vvec(\MAT \Sigma^{-1})^\top\right] \vvec(\MAT H).
       \label{eq:derivative_expec}
   \end{multline}
    By the Dominated Convergence Theorem, $D\lambda(g(\nu)\MAT\Sigma)[\MAT H] = E[D\psi(\MAT S,g(\nu)\MAT\Sigma)[\MAT H]]$. The Jacobian matrix of $\lambda$ at $g(\nu)\MAT\Sigma$ is  $\lambda'(g(\nu)\MAT\Sigma) = \left(\MAT\Sigma^{1/2}\otimes\MAT\Sigma^{1/2}\right)\MAT G\left(\MAT\Sigma^{-1/2}\otimes\MAT\Sigma^{-1/2}\right)$,
   where $\MAT G := $ $n\MAT I_{p^2}$        $+\frac{E\left[\left(\frac{\mathcal{Q}_0}{g(\nu)}\right)^2\frac{\partial u}{\partial t}(\nu,\frac{\mathcal{Q}_0}{g(\nu)})\right]}{np(np+2)} $ $\left(n(\MAT I_{p^2}+\MAT K_{pp}) +n^2\vvec(\MAT I_p)\vvec(\MAT I_p)^\top\right)$.\\
   Now, let us show that $\lambda'(g(\nu)\MAT\Sigma)$ is non-singular and compute its inverse as it will be useful to derive the asymptotic covariance matrix $\MAT \Delta_\nu$. First, we introduce $\MAT P \in \mathbb{R}^{p^2 \times p^2}$ such that the fist column of $\MAT P$ is $\frac{1}{\sqrt{p}}\vvec(\MAT I_p)$, the columns of $\MAT P$ from the second column to the $p^\textup{th}$ one are $\vvec(\MAT E_{ii})$ for $1\leq i < p$, the columns of $\MAT P$ form $^\textup{th}$ to $\frac{p(p+1)}{2}^\textup{th} $ are $\frac{\vvec(\MAT E_{ij})+\vvec(\MAT E_{ji})}{\sqrt{2}}$ for $1\leq i <j\leq  p$ and the rest of the $\MAT P$'s columns are $\frac{\vvec(\MAT E_{ij})-\vvec(\MAT E_{ji})}{\sqrt{2}}$ for $1\leq i<j\leq p$. We can verify that $\MAT P$ is orthogonal and, $\MAT K_{pp} = \MAT P \diag(1,\dots,1,-1,\dots,-1) \MAT P^\top$ (where the number of $1$'s is $p(p+1)/2$) and $\vvec(\MAT I_p)\vvec(\MAT I_p)^\top = \MAT P \diag(p,0,\dots,0)\MAT P^\top$. Thus, $\MAT G = \MAT P \MAT D_0 \MAT P^\top$ where
       $\lambda'(g(\nu)\MAT\Sigma) = \left(\MAT\Sigma^{1/2}\otimes\MAT\Sigma^{1/2}\right)\MAT P \MAT D_0 \MAT P^\top\left(\MAT\Sigma^{-1/2}\otimes\MAT\Sigma^{-1/2}\right)$,
   \begin{multline*}
      \mbox{and}\quad \MAT D_0= \diag\Big(n+\frac{\zeta}{p},\underbrace{n+\frac{2\zeta}{p(np+2)},\dots 
        }_{p(p+1)/2-1 \mbox{ times}},n,\dots,n\Big) .
       \label{eq:diagonal_}
   \end{multline*}
   As $\frac{\partial u}{\partial t}\leq 0$, notice that the smallest eigenvalue of $ \MAT D_0$ is $n+\frac{1}{p}\zeta= n-\frac{\nu+np}{p}E\left[\frac{\mathcal{Q}_0^2}{(\nu g(\nu)+\mathcal{Q}_0)^2}\right] $. 
   Recall that $E\left[\frac{\mathcal{Q}_0^2}{(\nu g(\nu)+\mathcal{Q}_0)^2}\right] = E\left[\frac{\mathcal{Q}_0(\mathcal{Q}_0+\nu g(\nu))-\nu g(\nu) \mathcal{Q}_0}{(\nu g(\nu)+\mathcal{Q}_0)^2}\right] = \frac{np}{\nu+np}- \nu g(\nu) E\left[\frac{\mathcal{Q}_0}{(\nu g(\nu)+\mathcal{Q}_0)^2}\right]$.
Since $E\left[\frac{\mathcal{Q}_0}{(\nu g(\nu)+\mathcal{Q}_0)^2}\right]>0$, then, $\lambda'(g(\nu)\MAT\Sigma)$ is non singular, and
   \begin{equation*}
       \lambda'(g(\nu)\MAT\Sigma)^{-1} = \left(\MAT\Sigma^{1/2}\otimes\MAT\Sigma^{1/2}\right)\MAT P \MAT D_0^{-1} \MAT P^\top\left(\MAT\Sigma^{-1/2}\otimes\MAT\Sigma^{-1/2}\right).
   \end{equation*}
   Now, we compute the variance of $\phi(\MAT S,g(\nu)\MAT\Sigma)$:
\begin{equation*}
\begin{split}
       &\var[\phi(\MAT S,g(\nu)\MAT\Sigma)] =
\left(\MAT\Sigma^{1/2}\otimes\MAT\Sigma^{1/2}\right)\\
       &\times\Bigg[ \frac{E[\mathcal{Q}_0^2u(\nu,\frac{\mathcal{Q}_0}{g(\nu)})^2]}{np(np+2)} (n(\MAT I_{p^2}+\MAT K_{pp})+n^2\vvec(\MAT I_p)\vvec(\MAT I_p)^\top)\\
       &-\frac{E[\mathcal{Q}_0u(\nu,\frac{\mathcal{Q}_0}{g(\nu)})]^2 }{p^2} \vvec(\MAT I_p)\vvec(\MAT I_p)^\top \Bigg]\left(\MAT\Sigma^{1/2}\otimes\MAT\Sigma^{1/2}\right).
       \end{split}
\end{equation*}
Notice that $E[\mathcal{Q}_0u(\nu,\frac{\mathcal{Q}_0}{g(\nu)})] = g(\nu) E[\Psi(\nu,\frac{\mathcal{Q}_0}{g(\nu)})]=npg(\nu),$ and $E[\mathcal{Q}_0^2u(\nu,\frac{\mathcal{Q}_0}{g(\nu)})^2] = g(\nu)^2 E[\Psi(\nu,\frac{\mathcal{Q}_0}{g(\nu)})^2]$. It follows
     $\var[\phi(\MAT S,g(\nu)\MAT\Sigma)]=\Big(\MAT\Sigma^{1/2}\otimes\MAT\Sigma^{1/2}\Big)\MAT P {\MAT D}_1 \MAT P^\top \Big(\MAT\Sigma^{1/2}\otimes\MAT\Sigma^{1/2}\Big),$
   \begin{multline*}
      \text{where}  \quad\MAT D_1= g(\nu)^2\diag\Big(\frac{\xi}{p} - n^2p,\\\underbrace{\frac{2\xi}{p(np+2)},\dots, \frac{2\xi}{p(np+2)}}_{p(p+1)/2-1 \mbox{ times}}, 0,\dots,0\Big). 
   \end{multline*}
   and $\xi=E[\Psi(\nu,\frac{\mathcal{Q}_0}{g(\nu)})^2]$. We deduce that $\MAT\Delta_\nu =\Big(\MAT\Sigma^{1/2}\otimes\MAT\Sigma^{1/2}\Big)\MAT P \Big(\MAT D_0^{-1}\MAT D_1\MAT D_0^{-1}\Big)\MAT P^T \Big(\MAT\Sigma^{1/2}\otimes\MAT\Sigma^{1/2}\Big).$
This concludes the proof.
\end{proof}



\begin{proof}[\textbf{Proof of Proposition~\ref{prop:equadiff}}]
From Proposition~\ref{prop:deriv1}, one gets:
  \begin{multline}
      \vvec(\rho_K'(\nu)) = (\widehat{\MAT\Sigma}_{K,\nu}\otimes \widehat{\MAT\Sigma}_{K,\nu})^{1/2}
\left[\MAT I_{p^2} - \frac{\nu+np}{nK} \right. \\
\left. \sum_{k=1}^K \frac{\vvec(\widehat{\MAT\Sigma}_{K,\nu}^{-1/2}\MAT S_k \widehat{\MAT\Sigma}_{K,\nu}^{-1/2})\vvec(\widehat{\MAT\Sigma}_{K,\nu}^{-1/2}\MAT S_k \widehat{\MAT\Sigma}_{K,\nu}^{-1/2})^\top}{(\nu+\tr(\widehat{\MAT\Sigma}_{K,\nu}^{-1}\MAT S_k))^2}\right]^{-1} \\(\widehat{\MAT\Sigma}_{K,\nu}\otimes \widehat{\MAT\Sigma}_{K,\nu})^{-1/2}
\frac{1}{nK} \sum_{k=1}^K \frac{\tr(\widehat{\MAT\Sigma}_{K,\nu}^{-1}\MAT S_k)-np}{(\nu+\tr(\widehat{\MAT\Sigma}_{K,\nu}^{-1}\MAT S_k))^2}\vvec(\MAT S_k).
\label{eq:fixed_deriv}
    \end{multline}
    Let $A_K:W \mapsto \MAT I_{p^2} - \frac{\nu+np}{nK} \sum_{k=1}^K \frac{\vvec(\MAT W^{-1/2}\MAT S_k \MAT W^{-1/2})\vvec(\MAT W^{-1/2}\MAT S_k \MAT W^{-1/2})^\top}{(\nu+\tr(\MAT W^{-1}\MAT S_k))^2} $. 
    We also introduce ${f}_k:\MAT W \mapsto \frac{\vvec(\MAT W^{-1/2}\MAT S_k \MAT W^{-1/2})\vvec(\MAT W^{-1/2}\MAT S_k \MAT W^{-1/2})^\top}{(\nu+\tr(\MAT W^{-1}\MAT S_k))^2}$ so that $A_K(\MAT W) = \MAT I_{p^2} -\frac{\nu+np}{nK}\sum_{k=1}^Kf_k(\MAT W)$. Notice that $f_k$ is continuous and bounded by $1$. Moreover, the ${f}_k(\MAT W)$'s are IID.
Using the strong version of the uniform large number law\cite{newey1994large}\footnote{In \cite{newey1994large}, only the weak version of the uniform large number is given. However, if, in addition, the second moment of the dominating function is finite (only the first moment must be finite in the weak version), the strong version holds. }, for each compact $\mathcal{C} \subseteq \mathcal{S}_p^{++}$, $\underset{\MAT W\in \mathcal{C}}{\sup}\|A_K(\MAT W)-A(\MAT W)\| \overset{\textup{a.s.}}{\underset{K\to+ \infty}{\longrightarrow}} 0$ where 
\begin{multline*}
    A: \MAT W \mapsto \MAT I_{p^2} - \frac{\nu+np}{n} \\
    E\left[\frac{\vvec(\MAT W^{-1/2}\MAT S_1 \MAT W^{-1/2})\vvec(\MAT W^{-1/2}\MAT S_1 \MAT W^{-1/2})^\top}{(\nu+\tr(\MAT W^{-1}\MAT S_1))^2}\right].
\end{multline*}
From Proposition~\ref{prop:uniform_conv}, $\underset{\nu \in [a,b]}{\sup}\|\widehat{\MAT\Sigma}_{K,\nu} -  g(\nu) \MAT\Sigma\|\overset{\textup{a.s.}}{\underset{K\to+ \infty}{\longrightarrow}}0$. Since the composition of two continuous uniformly convergent sequences of functions over compacts is also uniformly convergent over compacts, then $$\underset{\nu \in [a,b]}{\sup} \|A_K(\widehat{\MAT\Sigma}_{K,\nu} ) - A( g(\nu)\MAT\Sigma)\|\overset{\textup{a.s.}}{\underset{K\to+ \infty}{\longrightarrow}} 0 .$$ Now, let us prove that $A( g(\nu)\MAT\Sigma)$ is non-singular. Using the stochastic representation $\MAT S_1 = \mathcal{Q}_0 \MAT\Sigma^{1/2}\MAT U\MAT U^\top \MAT\Sigma^{1/2}$ (where $\frac{\mathcal{Q}_0}{np}\sim \mathcal{F}(np,\nu_0)$), we have $A( g(\nu)\MAT\Sigma) = \MAT I_{p^2} - \frac{\nu+np}{n} E\left[\frac{\mathcal{Q}_0^2\vvec(\MAT U\MAT U^\top)\vvec(\MAT U\MAT U^\top)^\top}{(\nu  g(\nu)+\mathcal{Q}_0)^2}\right]= \MAT I_{p^2} - \frac{\nu+np}{np(np+2)} E\left[\frac{\mathcal{Q}_0^2}{(\nu  g(\nu)+\mathcal{Q}_0)^2}\right]\left[\MAT I_{p^2}+\MAT K_{pp} + n \vvec(\MAT I_p)\vvec(\MAT I_p)^\top\right].$\\
The smallest eigenvalue of $A( g(\nu)\MAT\Sigma)$ is $1-\frac{\nu+np}{np} E\left[\frac{\mathcal{Q}_0^2}{(\nu  g(\nu)+\mathcal{Q}_0)^2}\right]$. 
Thus, $A( g(\nu) \MAT\Sigma)\succ 0$. \\
Moreover, $\|A_K(\widehat{\MAT\Sigma}_{K,\nu})^{-1}-A( g(\nu) \MAT\Sigma)^{-1}\| \leq \|A_K(\widehat{\MAT\Sigma}_{K,\nu})\| \|A( g(\nu) \MAT\Sigma)\|\|A_K(\widehat{\MAT\Sigma}_{K,\nu})-A( g(\nu) \MAT\Sigma)\|$. Therefore, we deduce that $$\underset{\nu\in [a,b]}{\sup}\|A_K(\widehat{\MAT\Sigma}_{K,\nu})^{-1}-A( g(\nu) \MAT\Sigma)^{-1}\|\overset{\textup{a.s.}}{\underset{K\to+ \infty}{\longrightarrow}}0.$$\\
Similarly, we introduce $B_K(\MAT W)= \frac{1}{nK} \sum_{k=1}^K \frac{\tr(\MAT W^{-1}\MAT S_k)-np}{(\nu+\tr(\MAT W^{-1}\MAT S_k))^2}\MAT S_k$ and $B(\MAT W)=E\Big[\frac{\tr(\MAT W^{-1}\MAT S_1)-np}{n(\nu+\tr(\MAT W^{-1}\MAT S_1))^2}\MAT S_1\Big]$. Then, we show that $$\underset{\nu\in [a,b]}{\sup}\|B_K(\widehat{\MAT\Sigma}_{K,\nu})- B( g(\nu) \MAT\Sigma)\|\overset{\textup{a.s.}}{\underset{K\to+ \infty}{\longrightarrow}}0,$$ where $B( g(\nu) \MAT\Sigma)=\frac{ g(\nu)}{np} E\left[\frac{\mathcal{Q}_0(\mathcal{Q}_0-np g(\nu)) }{(\nu g(\nu)+\mathcal{Q}_0)^2}\right]\MAT\Sigma .$\\
We know that the product of continuous uniformly convergent sequences of functions over compacts is uniformly convergent over compacts. Therefore, from Equation~\eqref{eq:fixed_deriv}
, we conclude that $\underset{\nu\in[a,b]}{\sup}\|\rho_K'(\nu))-l(\nu)\|\overset{\textup{a.s.}}{\underset{K\to+ \infty}{\longrightarrow}}0$ such that $\vvec(l(\nu)) = (\MAT\Sigma\otimes \MAT\Sigma)^{1/2} A( g(\nu)\MAT\Sigma)^{-1}(\MAT\Sigma\otimes \MAT\Sigma)^{-1/2}\vvec(B( g(\nu)\MAT\Sigma))$. 
Elementary manipulations lead to $l(\nu) =\frac{\frac{ g(\nu)}{np} E\big[\frac{\mathcal{Q}_0(\mathcal{Q}_0-np g(\nu)) }{(\nu g(\nu)+\mathcal{Q}_0)^2}\big]}{1 - \frac{\nu+np}{np} E\big[\frac{\mathcal{Q}_0^2}{(\nu  g(\nu)+\mathcal{Q}_0)^2}\big]}\MAT\Sigma= \frac{1}{\nu}  \Big(\frac{ \frac{np}{(\nu+np)^2}}{E\big[\frac{\mathcal{Q}_0}{(\nu g(\nu)+\mathcal{Q}_0)^2}\big]} - g(\nu)\Big) \MAT\Sigma$.\\
On the other hand, we proved in Proposition~\ref{prop:limit_ew} that $\rho_K(\nu) \overset{\textup{a.s.}}{\underset{K\to \infty}{\longrightarrow}} \rho(\nu)=  g(\nu) \MAT\Sigma$. Using the theorem of differentiation of a sequence of functions, $\rho$ is differentiable over $[a,b]$ and $\forall \nu\in [a,b]$, $\rho'(\nu)=l(\nu)$, which leads to Equation~\eqref{eq:eqdiff}. 
This differential equation is valid for any $a$ and $b$, thus over $]0,+\infty[$. 

\end{proof}

\begin{proof}[\textbf{Proof of Corollary~\ref{cor:behavior}}] Let us start with the proof of the first point.
We proved that $ g(\nu)$ is a solution of the first-order differential system:
\begin{equation*}
   (E):\quad  y' = f(\nu,y(\nu)),\qquad y(\nu_0)=1,
\end{equation*}
where $f(\nu,y)= \frac{1}{\nu}  \left(\frac{ \frac{np}{(\nu+np)^2}}{E\left[\frac{\mathcal{Q}_0}{(\nu y+\mathcal{Q}_0)^2}\right]} -y \right)$. Since $f$ is continuously differentiable, it is locally Lipschitz w.r.t the second variable. Thus,
Cauchy-Lipschitz theorem ensures that $(E)$ admits a unique maximal solution, which is $ g(\nu)$. Now, we aim to demonstrate that $\forall \nu, \quad f(\nu, g(\nu))>0$.\\
Second, let us prove that $f(\nu_0,g({\nu_0}))>0$. Recall that $g({\nu_0})=1$. Since $\frac{\mathcal{Q}_0}{np}\sim \mathcal{F}(np,\nu_0)$, one gets:
\begin{equation*}
\begin{split}
    E&\left[\frac{\mathcal{Q}_0}{(\nu_0+\mathcal{Q}_0)^2}\right] = \frac{1}{\nu_0\beta(\frac{np}2,\frac{\nu_0}2)} \int_0^{+\infty} x^{\frac{np}2} (1+x)^{-\frac{\nu_0+np}2-2}dx \\
    &\qquad = \frac{\beta(\frac{np}2+1,\frac{\nu_0}2+1)}{\nu_0\beta(\frac{np}2,\frac{\nu_0}2)} = \frac{np}{(\nu_0+np)(\nu_0+np+2)}.
\end{split}
\end{equation*}
Thus, $f(\nu_0,1) = \frac{1}{\nu_0}\left( \frac{\nu_0+np+2}{\nu_0+np} -1\right)>0$.\\
Let us suppose by absurd that $\exists \nu_1$ such that $f(\nu_1,g({\nu_1}))\leq  0$. In the case $f(\nu_1,g({\nu_1}))=0$, then the constant function $\nu \mapsto g({\nu_1})$ would be the solution of 
\begin{equation*}
    (E'):\quad y'=f(\nu,y(\nu)),\qquad y(\nu_1) = g({\nu_1}).
\end{equation*}
Notice that $\nu \mapsto  g(\nu)$ satisfies also $(E')$. By uniqueness of the solution to $(E')$, $ g(\nu)$ is constant and equal to $g({\nu_1})$. In particular, $f(\nu_0,g({\nu_0}))=0$. This contradicts the fact that $f(\nu_0,g({\nu_0}))>0$. In the case $f(\nu_1,g({\nu_1}))<0$ (\emph{i.e.} $g'({\nu_1})<0$), thanks to the Intermediate Value Theorem applied on $\nu\mapsto g'({\nu})$, there would be $\nu_2 $ between $\nu_0$ and $\nu_1$ such that $g'({\nu_2})=0$ , \emph{i.e.}, $f(\nu_2,g({\nu_2}))=0$, leading to the previous contradiction. Finally, we deduce that $\forall \nu$, $f(\nu, g(\nu))>0$ or equivalently, $\nu\mapsto  g(\nu)$ is strictly increasing.\\
For the second point, since $\nu \mapsto  g(\nu)$ is strictly increasing, there exists $L\in ]0,+\infty]$ (eventually infinite) such that $\underset{\nu\to\infty}{\lim}{ g(\nu)}=L$. From Equation~\eqref{eq:gfix}, we get $E\left[\frac{\mathcal{Q}_0}{L}\right] = np$, leading to
    $L = \frac{\nu_0}{\nu_0-2}$. Another way to find this limit is to leverage Proposition~\ref{prop:continu} and the almost sure uniform convergence of $(\rho_K)_K$ stated by Proposition~\ref{prop:uniform_conv}(which enables to exchange the order of the limits $\nu\to+\infty$ and $K\to +\infty$).
\end{proof}

\begin{proof}[\textbf{Proof of Proposition~\ref{prop:convergence}}]
We organize the proof in 4 steps: \\
 \underline{Step 1}: It can be shown that $\exists A,B>0$ constants that do not depend neither on $\nu$ neither on $K$
 such that for $\exists K_0\in \mathbb{N}$ verifying $\forall K\geq K_0$, $\forall \nu>1$, $\|\rho_K(\nu)\|\leq A$, $\|\rho_{[k]}(\nu)\|\leq A$, $\|\rho_K(\nu)^{-1}\|\leq B$ and $\|\rho_{[k]}(\nu)\|\leq B$. In fact, $A$ is deduced from Lemma~\ref{lem:bound_norm} wherein we proved that $\forall K\geq K_0$, $\|\rho_K(\nu)\|\leq \frac{1}{n}E[\sup_{t}u(\nu,t)\|\MAT S_1\|]$. Since $u(\nu,\cdot)\leq \frac{\nu+np}{\nu} \leq 1+np$ and $E[\|\MAT S_1\|]\leq p \frac{\nu_0}{\nu_0-2}\|\MAT\Sigma\|$, we can choose $A= \frac{1+np}{n} \frac{\nu_0}{\nu_0-2}p\|\MAT\Sigma\|$. The constant $B$ is the bound given by Lemma~\ref{lem:bound_inv_bis}.\\
  \underline{Step 2}: let us show that $\exists \tau^{(i)*}$ such that for sufficiently large $K$, $G_K^{(i)}(\tau^{(i)*})\leq \tau^{(i)*}$. First, one has from the strong large numbers law that $\widehat{\MAT\Sigma}_K^\mathcal{N}\overset{\textup{a.s.}}{\underset{K\to\infty}{\longrightarrow}} \frac{\nu_0}{\nu_0-2}\MAT\Sigma $. 
 Consequently, $\exists K_1\geq K_0$ such 
 that $\forall K \geq K_1$,
 $\| \widehat{\MAT\Sigma}_K^{\mathcal{N}}\| \leq \frac{2\nu_0}{\nu_0-2}\|\MAT\Sigma\|$. 
 If we combine this with the uniform bounds on $\rho_K$ and $\rho_{[k]}$ (and thus on $\widetilde{\rho_K}$ and $\widetilde{\rho}_{[k]}$), we deduce the existence of a constant $C>0$ 
 such that $\forall K\geq K_1$, $\forall \tau>1$, $G_K^{(i)}(\tau)\leq C$. Hence, $\underset{\tau \to+\infty}{\lim}\underset{K\geq K_1}{\sup}\frac{G_K^{(i)}(\tau)}{\tau}=0$. 
 As a consequence, $\exists \tau^{(i)*} >\widehat{\tau}^{(i)}_{K,0}$ such that $\forall K\geq K_1$,  $\frac{G_K^{(i)}(\tau^{(i)*})}{\tau^{(i)*}} \leq 1$.\\
 \underline{Step 3}: From Proposition~\ref{prop:deriv2}, $\exists K_2\geq K_1$ such that $\forall K\geq K_2$, $\widetilde{\rho}_K$ and $\widetilde{\rho}_{[k]}$ are strictly decreasing over $[1,\tau^{(i)*}]$ (here, we extend by continuity their definition at $1$). Consequently, $\forall K\geq K_2$, $G_K^{(i)}$ is strictly increasing over $[1,\tau^{(i)*}]$. Thus, by fixing $K\geq K_2$, one gets for any $\tau \in [1,\tau^{(i)*}]$, $G_K^{(i)}(\tau) \leq G_K^{(i)}(\tau^{(i)*})\leq \tau^{(i)*}$. Since the initialization $,\widehat{\tau}^{(i)}_{K,0} \in ]1,\tau^{(i)*}]$, then a simple recursion ensures that $\forall t>0$, $\widehat{\tau}^{(i)}_{K,t} \leq \tau^{(i)*}$.\\
  \underline{Step 4}: Finally, let us demonstrate that $(\widehat{\tau}^{(i)}_{K,t})_{t\in\mathbb{N}}$ is strictly increasing by recursion. Suppose that for a given $t \in \mathbb{N}^*$, $\widehat{\tau}^{(i)}_{K,t-1} < \widehat{\tau}^{(i)}_{K,t}$. Since $G_K^{(i)}$ is strictly increasing over $[1,\tau^{(i)*}]$, then $G_K^{(i)}(\widehat{\tau}^{(i)}_{K,t-1}) <G_K^{(i)}(\widehat{\tau}^{(i)}_{K,t})$, yielding $\widehat{\tau}^{(i)}_{K,t} <\widehat{\tau}^{(i)}_{K,t+1}$.\\
 \underline{Conclusion:} At the end of these four steps, we show that for $K\geq K_2$, the sequence $(\widehat{\tau}^{(i)}_{K,t})_{t\in\mathbb{N}}$ is strictly increasing. As it is also bounded, it converges to $\widehat{\tau}^{(i)}_K$. By uniqueness of the limit, we conclude the uniqueness of the found fixed point $\widehat{\tau}^{(i)}_K$.
\end{proof}


\begin{proof}[\textbf{Proof of Proposition~\ref{prop:consist}}]
From Proposition~\ref{prop:uniform_conv}, $(\rho_K)_K$ and $(\rho_{[k]})_K$ converge almost surely uniformly over each compact of $]2,+\infty[$ to $\rho$. Since $\tau\in ]1,+\infty[\mapsto \frac{2\tau}{\tau-1}$ is continuous, then, $(\widetilde{\rho}_K)_K$ and $(\widetilde{\rho}_{[k]})_K$ converge almost surely uniformly over each compact of $]1,+\infty[$ to $\widetilde{\rho}$ where $\widetilde{\rho}(\tau)= g({\frac{2\tau}{\tau-1}})\MAT\Sigma$. Furthermore, using the strong version of the large numbers law, one has $\widehat{\MAT\Sigma}_K^\mathcal{N} \overset{\textup{a.s.}}{\underset{K+\infty}{\longrightarrow}} \tau_0 \MAT\Sigma $. Therefore, we conclude that $G_K^{(1)}$ converges almost surely uniformly on each compact of $]1,+\infty[$ to $G$, where 
\begin{equation}
\label{eq:fixed_fct_}
    \begin{split}
        G(\tau) &= \frac{\tau_0}{g({\frac{2\tau}{\tau-1}})}.    \end{split}
\end{equation}
For $i=2$, we introduce $\psi_k:\MAT W \mapsto \frac{1}{np}\tr(\MAT W^{-1}\MAT S_k)$. The $\psi_k$'s are IID such that for any compact $\mathcal{C}$ of $\mathcal{S}_p^{++}$, $E[\underset{\MAT W\in \mathcal{C}}{\sup}\psi_k(\MAT W)^2]\leq \underset{\MAT W\in \mathcal{C}}{\sup}\tr(\MAT\Sigma\MAT W^{-1})^2 \frac{np+2}{np} \frac{\nu_0^2}{(\nu_0-4)(\nu_0-2)}<+\infty$. The strong version of the uniform large numbers law ensures then that $\underset{\MAT W \in \mathcal{C}}{\sup}\| \frac{1}{K}\sum_{k=1}^K \psi_k(\MAT W)-\frac{\tau_0}{p}\tr(\MAT W^{-1}\MAT\Sigma) \| \overset{\textup{a.s.}}{\underset{K+\infty}{\longrightarrow}} 0 $ for any compact $\mathcal{C}$ of $\mathcal{S}_p^{++}$. Since $(\widetilde{\rho}_{[k]})_K$ is a sequence of continuous which is uniformly convergent to $\widetilde{\rho}$ on each compact, then, $G_K^{(2)}$ converges almost surely uniformly on each compact of $]1,+\infty[$ to $G$.\\
Since $\nu\mapsto  g(\nu)$ is strictly increasing over $]2,+\infty[$ and continuous, $G$ is strictly increasing and continuous. Then, $\tau_0$ is the unique fixed point of $G$  over $]1,+\infty[$.\\
For $\epsilon>0$, we introduce  $\omega(\epsilon) = \underset{|\tau-\tau_0|>\delta}{\inf}|G(\tau)-\tau|$. Using the continuity of $G$, one has $\forall \epsilon>0$, $\omega(\epsilon)>0$. Suppose by absurd that $(\widehat{\tau}_K^{(i)})_K$ does not converge almost surely to $\tau_0$. This means the existence of $\mathcal{A}$ such that $P(\mathcal{A})>0$ and under $\mathcal{A}$, $\underset{K\to+\infty}{\lim} \widehat{\tau}_K^{(i)}\neq \tau_0$. Thus, $\exists \epsilon>0, \forall K_0\in \mathbb{N}, \exists K\geq K_0$, $|\widehat{\tau}_K^{(i)}-\tau_0|>\epsilon$. Then, $|G(\widehat{\tau}_K^{(i)})-\widehat{\tau}_K^{(i)}|\geq \omega(\epsilon)$. On the other hand, $|G(\widehat{\tau}_K^{(i)})- \widehat{\tau}_K^{(i)}| \leq |G(\widehat{\tau}_K^{(i)})-G_K^{(i)}(\widehat{\tau}_K^{(i)})|+|G_K^{(i)}(\widehat{\tau}_K^{(i)})-\widehat{\tau}_K^{(i)}| = |G(\widehat{\tau}_K^{(i)})-G_K^{(i)}(\widehat{\tau}_K^{(i)})| \leq \underset{\widehat{\tau}_{K,0}^{(i)}\leq \tau\leq \tau^{(i)*}}{\sup}|G_K(\tau)-G(\tau)|$ where $\tau^{(i)*}$ is the constant derived in \underline{Step 2} of Proposition~\ref{prop:convergence}'s proof and $\widehat{\tau}_{K,0}^{(i)}$ is the initialization. Thanks to the almost sure uniform convergence of $(G_K^{(i)})_K$ to $G$ over $[\widehat{\tau}_{K,0}^{(i)},\tau^{(i)*}]$, then we can choose $K_0$ such that $\underset{\widehat{\tau}_{K,0}^{(i)}\leq \tau\leq \tau^{(i)*}}{\sup}|G_K(\tau)-G(\tau)| \leq \frac{1}{2}\omega(\epsilon)$. finally, one gets $\omega(\epsilon)\leq \frac{1}{2}\omega(\epsilon)$, leading to a contradiction with $\omega(\epsilon)>0$. Thus, $P(\mathcal{A})=0$, which is impossible. 
This is enough to conclude.
\end{proof}